\documentclass[letterpaper]{article}
\usepackage{amsmath}
\usepackage{aaai2027}%
\usepackage[hyphens]{url}%
\usepackage{graphicx}%
\usepackage{natbib}%
\usepackage{caption}%
\usepackage{algorithm}
\usepackage{algorithmic}
\makeatletter
\def\copyright@text{Accepted at the 41st AAAI Conference on Artificial Intelligence (AAAI-27).}
\makeatother

\usepackage{newfloat}
\usepackage{amsfonts}
\usepackage{amsmath}
\usepackage{listings}
\DeclareCaptionStyle{ruled}{labelfont=normalfont,labelsep=colon,strut=off}%
\floatstyle{ruled}
\newfloat{listing}{tb}{lst}{}
\floatname{listing}{Listing}

\usepackage{booktabs}

\title{HOP-CAT: Higher-Order Profile-Constrained Adaptive Testing for Efficient Multidomain LLM Evaluation}
\author{
    Chengyuan Yao,
    Weixuan Xiao,
    Renzhe Yu
}
\affiliations{
    Columbia University\\
    New York, NY, USA\\
    \{cy2706, wx2299, renzheyu\}@tc.columbia.edu
}

\begin{document}

\maketitle

\begin{abstract}
Evaluating large language models (LLMs) on modern benchmarks often requires answering a large number of questions (items), making evaluation costly. Existing efficient evaluation methods typically reduce this burden by selecting small subsets of items to estimate overall benchmark scores or preserve model rankings. However, multidomain benchmarks are also used to assess performance in individual domains. Accurate overall score estimates can coexist with large domain-level errors, and some domains may remain entirely untested. We argue that efficient evaluation should preserve the information needed for the intended uses of benchmark scores. Accordingly, we formulate efficient multidomain evaluation as estimating a model's full-benchmark scores across all domains (its domain profile) under a fixed item budget while ensuring that every domain is directly tested. Drawing on content-constrained adaptive testing in psychometrics, we introduce HOP-CAT (Higher-Order Profile-Constrained Adaptive Testing), which combines a higher-order latent-trait model that shares information across domains, adaptive item selection that reduces uncertainty in domain score estimates, and a minimum-coverage constraint. Across six benchmarks, five item budgets, and 12,150 evaluation runs, HOP-CAT achieves the lowest domain profile estimation error among all compared methods in 22 of 30 benchmark--budget combinations while ensuring complete domain coverage. Averaged across benchmarks, HOP-CAT achieves significantly lower domain profile estimation error than all baseline methods at every budget of 50 or more items. More broadly, this work highlights the importance of considering the validity of score interpretations and uses when designing efficient LLM evaluations.

\end{abstract}

\begin{links}
    \link{Code and extended version}{https://github.com/ycy2619/AAAI27_HOP-CAT}
\end{links}

\section{Introduction}

Evaluating large language models (LLMs) at scale is increasingly expensive. Modern benchmarks often contain thousands of items and are repeatedly administered across model families, checkpoints, prompting strategies, and deployment configurations. MMLU, for example, contains more than 14,000 items spanning 57 domains \citep{hendrycks2021mmlu}. To reduce evaluation costs, existing methods estimate full-benchmark performance from a limited number of model responses. These methods either select a fixed subset of items in advance \citep{maiapolo2024tinybenchmarks,vivek-etal-2024-anchor,saranathan2025sublime} or adaptively select items based on the target model's responses to previously administered items \citep{li2025activeevaluation,truong2025reliable,hofmann2025fluid,li2025atlas,krumdick2026wild}.

We argue that what an efficient evaluation should preserve depends on how benchmark scores are intended to be interpreted and used. This perspective is consistent with the emphasis on intended score interpretations and uses in psychometric validity theory \citep{kane2013validating} and recent calls for validity-centered LLM evaluation \citep{wallach2025position,bean2025measuring}. Multidomain benchmarks, for example, are used both to compare models overall and to characterize their strengths and weaknesses across individual domains. An accurate estimate of the overall score, however, does not necessarily translate into accurate estimates for individual domains, as domain-level errors can offset one another in the aggregate. Moreover, when items are selected primarily for their informativeness about overall performance, some domains may be sparsely sampled or remain entirely untested. For untested domains, estimates rely entirely on indirect evidence, such as the target model's performance in other domains and cross-domain relationships learned from previously evaluated models.

We therefore formulate efficient multidomain evaluation as estimating a model's full-benchmark scores across all domains (its domain profile) under a fixed item budget while ensuring that every domain is directly tested. Empirical studies suggest that LLM performance across tasks exhibits a shared low-dimensional structure \citep{burnell2023revealing,ruan2024observational,ILIC2024101858,zeng2026you}. This structure offers an opportunity to improve evaluation efficiency, as a response to an item in one domain may provide information about performance in other domains as well. However, selecting items solely for their statistical informativeness does not guarantee that every domain is adequately represented. In psychometrics, content-constrained computerized adaptive testing (CAT) provides a framework for selecting informative items while maintaining coverage of predefined content areas \citep{kingsbury1989procedures,stocking1993method,luecht1996multidimensional,van1998model}. Building on these two lines of work, we introduce \textbf{HOP-CAT} (\textbf{Higher-Order Profile-Constrained Adaptive Testing}). HOP-CAT uses a higher-order latent-trait model \citep{de2009simultaneous} to share information across domains while accounting for domain-specific variation. At each step, it selects the item expected to reduce uncertainty about the domain profile the most, subject to a minimum-coverage constraint that requires at least a specified number of items from each domain. Such coverage does not by itself establish content validity, but it ensures that no reported domain score is estimated entirely from performance in other domains.

In this paper, we first empirically compare HOP-CAT with existing efficient evaluation methods at both the aggregate and domain levels across six multidomain benchmarks. We then use controlled simulations to examine the conditions under which HOP-CAT is effective. Finally, we conduct matched comparisons to disentangle the contributions of profile estimation and item selection to HOP-CAT's performance.

We expect this paper to contribute to the literature on efficient LLM evaluation in two ways. First, drawing on psychometric validity theory, we argue that efficient LLM evaluation should preserve the information needed for the intended interpretations and uses of benchmark scores. For multidomain benchmarks, we formalize this objective as domain profile estimation under a fixed item budget with explicit minimum-coverage constraints. Second, we introduce HOP-CAT, which combines higher-order latent-trait modeling with content-constrained adaptive testing to improve domain profile estimation while ensuring that every domain is directly tested.

\section{Related Work}

\subsection{Efficient LLM Evaluation and Cross-Domain Information Sharing}

Efficient LLM evaluation methods often use responses from previously evaluated models to reduce the number of items administered to a target model. Some methods select a fixed subset of representative items \citep{vivek-etal-2024-anchor,maiapolo2024tinybenchmarks,saranathan2025sublime}, sometimes tailored to the target model \citep{yuan2025tailoredbench}. Others draw on item response theory (IRT) and computerized adaptive testing (CAT) to select items sequentially and estimate the target model's latent ability \citep{truong2025reliable,hofmann2025fluid,li2025atlas}. Adaptive approaches have also been developed to learn an item-selection policy together with a model that predicts responses to unselected items \citep{li2025activeevaluation} and to obtain confidence intervals for model accuracy through factor modeling and active querying \citep{wu2026efficient}. These methods primarily aim to recover aggregate benchmark scores, preserve model rankings, or estimate overall model ability.

The low-dimensional structure of LLM performance across tasks \citep{burnell2023revealing,ruan2024observational} has also motivated approaches that share information across benchmarks and tasks. For example, metabench selects a small set of items from multiple benchmarks to reconstruct each benchmark's score and the total score \citep{kipnis2025metabench}, while low-rank models use performance on observed benchmarks to predict scores on unobserved ones \citep{zeng2026you}. Multidimensional IRT has also been used to calibrate new benchmarks to an existing item bank \citep{habba2026growing} and, in combination with optimal experimental design, to predict performance on held-out tasks \citep{krumdick2026wild}.

In psychometrics, cross-domain information sharing has long been used to improve the estimation of domain-specific scores when relatively few items are administered within each domain. Augmented subscores incorporate information from related subscales to improve the precision of individual subscore estimates \citep{wainer2001augmented}. Higher-order IRT models account for correlations among domain-specific abilities through a shared general factor \citep{de2009simultaneous}. Higher-order models have also been incorporated into CAT \citep{huang2012computerized}, where adaptive item selection based on these models improves measurement precision relative to treating each domain separately, especially for short tests and highly correlated domains \citep{wang2014improving}.

Building on these two lines of research, we examine whether cross-domain information sharing can improve the estimation of LLM domain profiles under a fixed item budget. Concurrent work on DiagAnchor \citep{liu2026diagnostic} shares a similar objective of recovering performance profiles across predefined capability groups. DiagAnchor allocates queries across groups and selects representative items based on the response patterns of previously evaluated models. HOP-CAT, by contrast, models the relationships among domain-specific abilities using higher-order IRT and adaptively selects items to reduce uncertainty in the estimated domain profile.

\subsection{Validity, Intended Score Uses, and Content Representation}

In educational and psychological measurement, validity concerns the interpretations and uses of test scores \citep{kane2013validating}. Recent work has emphasized the relevance of measurement theory and psychometric practice to LLM evaluation \citep{wallach2025position,zhuang2025position,yao2026leaderboards} and examined threats to construct validity in existing LLM benchmarks \citep{bean2025measuring}. In efficient evaluation, a related question is whether the evidence collected from a subset of items is sufficient to support the intended interpretations and uses of the original benchmark scores. For multidomain benchmarks, a subset of items may provide little or no direct evidence of performance in some domains, even when the full benchmark is designed to assess performance across all of them.

A similar concern has long been recognized in psychometric CAT, where selecting items solely to maximize statistical information can lead to inadequate content representation. Content-balancing procedures \citep{kingsbury1989procedures}, weighted-deviation methods \citep{stocking1993method}, and shadow testing \citep{van1998model} have been developed to incorporate prespecified content requirements into adaptive item selection, with extensions to multidimensional CAT \citep{luecht1996multidimensional,veldkamp2002multidimensional}. HOP-CAT draws on this work by requiring a minimum number of items from each predefined domain, ensuring that every reported domain score is supported by direct evidence from the target model.

\section{Problem Formulation}
\label{sec:problem}

We formulate efficient multidomain evaluation as estimating a model's accuracy in every domain of a benchmark from a fixed number of administered items, subject to a minimum-coverage constraint.

Let $\mathcal I$ denote a multidomain benchmark whose items are partitioned into $K$ nonempty, non-overlapping domains $D_1,\ldots,D_K$, where $D_k$ denotes the set of items in domain $k$ and $N_k=|D_k|$ denotes the number of items in that domain. For a target model $m$, let $Y_{m,i}\in\{0,1\}$ indicate whether $m$ answers item $i$ correctly. We define the domain profile of model $m$ as $\mathbf A_m=(A_{m,1},\ldots,A_{m,K})^\top$, where
\begin{equation}
  A_{m,k}
  =
  \frac{1}{N_k}
  \sum_{i\in D_k}Y_{m,i},
  \qquad
  k=1,\ldots,K.
  \label{eq:true-profile}
\end{equation}
The overall benchmark score is the item-weighted average
$\bar A_m=\sum_{k=1}^{K}(N_k/|\mathcal I|)\,A_{m,k}$, where $|\mathcal I|=\sum_{k=1}^{K}N_k$ is the total number of items.

We assume access to the complete item responses of a set of reference models $\mathcal M_{\mathrm{ref}}$. These responses are collected in advance and used for calibration without counting toward the target model's evaluation budget. Given an item budget $B<|\mathcal I|$, the evaluator administers $B$ items to the target model. Let $\mathcal S_{m,B}\subseteq\mathcal I$, with $|\mathcal S_{m,B}|=B$, denote the set of administered items.

The administered item set must satisfy the minimum-coverage constraint
\begin{equation}
  |\mathcal S_{m,B}\cap D_k|\geq c_k,
  \qquad
  k=1,\ldots,K,
  \label{eq:coverage}
\end{equation}
where $c_k\geq1$ is the minimum number of items administered from domain $k$. In practice, $c_k$ can be specified according to the benchmark's blueprint. The constraint is feasible when $\sum_{k=1}^{K}c_k\leq B$ and $c_k\leq N_k$ for all $k$.

Let $\widehat{\mathbf A}_m=(\widehat A_{m,1},\ldots,\widehat A_{m,K})^\top$ denote the estimated domain profile. We assess estimation accuracy using the mean absolute error (MAE) and root mean squared error (RMSE) across domains, weighting all domains equally:
\begin{align}
  \text{Profile MAE}_m
  &=
  \frac{1}{K}\sum_{k=1}^{K}\bigl|\widehat A_{m,k}-A_{m,k}\bigr|,
  \notag\\
  \text{Profile RMSE}_m
  &=
  \Bigl(\frac{1}{K}\sum_{k=1}^{K}\bigl(\widehat A_{m,k}-A_{m,k}\bigr)^2\Bigr)^{1/2}.
  \label{eq:profile-error}
\end{align}
 
\section{HOP-CAT}
\label{sec:method}

HOP-CAT first calibrates a higher-order item response model using the complete responses of the reference models. During evaluation, it updates the target model's ability estimates after each response and selects the next item to reduce uncertainty in the estimated domain profile, subject to the minimum-coverage constraint in Equation~\eqref{eq:coverage}. Once the item budget is exhausted, HOP-CAT combines the observed responses with predictions for the remaining items to estimate the full-benchmark domain profile.

\subsection{Higher-Order Item Response Model}
\label{sec:hopcat-model}

HOP-CAT models the ability in each domain as a function of a shared general ability and a domain-specific deviation. For model $m$, the latent ability in domain $k$ is given by
\begin{equation}
  \begin{aligned}
    \theta_{m,k}
    &=
    \lambda_k\theta_{G,m}+\varepsilon_{m,k},\\
    \theta_{G,m}
    &\sim \mathcal N(0,\tau_G^2),
    \qquad
    \varepsilon_{m,k}
    \sim \mathcal N(0,\tau_k^2).
  \end{aligned}
  \label{eq:higher-order}
\end{equation}
Here, $\theta_{G,m}$ denotes the general ability of model $m$, $\lambda_k$ is the loading of domain $k$ on the general factor, and $\varepsilon_{m,k}$ represents the deviation of domain $k$ from the ability predicted by the general factor; $\tau_G$ and $\tau_k$ are the standard deviations of $\theta_{G,m}$ and $\varepsilon_{m,k}$, respectively. These deviations are mutually independent and independent of $\theta_{G,m}$. We set $\tau_G=1$ to fix the scale of the general factor.

Each item $i$ belongs to a single domain $k(i)$. Conditional on the latent abilities, item responses are assumed to be independent and follow a two-parameter logistic (2PL) model:
\begin{equation}
  \Pr\!\left(Y_{m,i}=1 \mid \theta_{m,k(i)}\right)
  =
  \sigma\!\left(a_i\theta_{m,k(i)}+d_i\right),
  \label{eq:item-response-model}
\end{equation}
where $a_i$ and $d_i$ denote item discrimination and intercept, respectively, and $\sigma(u)=(1+\exp(-u))^{-1}$. Because all domain abilities share $\theta_{G,m}$, responses in one domain inform ability estimates in other domains, while the domain-specific deviations capture variation unique to each domain.

Prior to evaluating a target model, we estimate the item parameters $(a_i,d_i)$ and the higher-order parameters $(\lambda_k,\tau_k)$ from the complete responses of the reference models using a calibration heuristic based on singular value decomposition (SVD), item--domain correlations, and empirical item accuracies (Appendix~A).\footnote{This is the extended version of our AAAI-27 paper; the appendices follow the references.} These parameters remain fixed during target-model evaluation, and we omit the hats on their estimates for notational simplicity.

During evaluation, HOP-CAT infers the target model's latent vector $x_m=(\theta_{G,m},\varepsilon_{m,1},\ldots,\varepsilon_{m,K})^\top\in\mathbb R^{K+1}$. With $b_k=(\lambda_k,\mathbf e_k^\top)^\top$, where $\mathbf e_k$ is the $k$th standard basis vector of $\mathbb R^K$, the ability in domain $k$ can be expressed as $\theta_{m,k}=b_k^\top x_m$. After $t$ items have been administered, let $\mathcal S_{m,t}=\{i_1,\ldots,i_t\}$ denote the administered item set. HOP-CAT computes the joint maximum a posteriori (MAP) estimate $\widehat x_{m,t}$ from the responses to these items using the prior in Equation~\eqref{eq:higher-order} and the likelihood in Equation~\eqref{eq:item-response-model}. It uses a Laplace approximation to represent the posterior distribution of $x_m$ as a multivariate normal distribution centered at $\widehat x_{m,t}$, with covariance $\Sigma_{x,t}$ given by the inverse Hessian of the negative log-posterior evaluated at $\widehat x_{m,t}$.

\subsection{Adaptive Item Selection under Coverage Constraints}
\label{sec:hopcat-selection}

\paragraph{Domain profile uncertainty.}
Because the evaluation target is a vector of domain accuracies, HOP-CAT evaluates candidate items based on the estimated reduction in uncertainty on the accuracy scale. For a given latent vector $x$, we define the model-implied accuracy in domain $k$ as the mean predicted probability of a correct response across all items in that domain:
\begin{equation}
  \mu_k(x)
  :=
  \frac{1}{N_k}
  \sum_{j\in D_k}
  \sigma(a_jb_k^\top x+d_j).
  \label{eq:domain-profile-function}
\end{equation}
For each domain $\ell$, let $J_{t,\ell}:=\nabla_x\mu_\ell(\widehat x_{m,t})^\top$ denote the row gradient of $\mu_\ell$ evaluated at the current MAP estimate. Using the first-order delta method, we approximate the average posterior variance of the model-implied domain accuracies as
\begin{equation}
  V_t
  :=
  \frac{1}{K}
  \sum_{\ell=1}^{K}
  J_{t,\ell}\Sigma_{x,t}J_{t,\ell}^{\top}.
  \label{eq:profile-variance}
\end{equation}
Each domain receives equal weight in $V_t$, consistent with the weighting in Equation~\eqref{eq:profile-error}.

\paragraph{Item selection criterion.}
To evaluate a candidate item, we use its Fisher information at the current MAP estimate to approximate the resulting change in posterior covariance. For an unadministered item $i$ in domain $k=k(i)$, let $p_{t,i}:=\sigma(a_ib_k^\top\widehat x_{m,t}+d_i)$ and $q_{t,i}:=a_i^2p_{t,i}(1-p_{t,i})$. The local Fisher information matrix of item $i$ for $x_m$ is $q_{t,i}b_kb_k^\top$. Holding the MAP estimate fixed, we approximate the posterior covariance after administering item $i$ as
\begin{equation}
  \begin{aligned}
    \widetilde{\Sigma}_{x,t}^{(i)}
    &:=
    \left(
      \Sigma_{x,t}^{-1}+q_{t,i}b_kb_k^\top
    \right)^{-1}\\
    &=
    \Sigma_{x,t}
    -\rho_{t,i}\Sigma_{x,t}b_kb_k^\top\Sigma_{x,t},
  \end{aligned}
  \label{eq:covariance-update}
\end{equation}
where the second equality follows from the Sherman--Morrison identity, with $\rho_{t,i}:=q_{t,i}/(1+q_{t,i}b_k^\top\Sigma_{x,t}b_k)$.

Replacing $\Sigma_{x,t}$ in Equation~\eqref{eq:profile-variance} with $\widetilde{\Sigma}_{x,t}^{(i)}$ and subtracting the resulting variance from $V_t$ gives the approximate reduction in profile uncertainty:
\begin{equation}
  U_{t,i}
  :=
  \frac{\rho_{t,i}}{K}
  \sum_{\ell=1}^{K}
  \left(
    J_{t,\ell}\Sigma_{x,t}b_k
  \right)^2.
  \label{eq:hopcat-utility}
\end{equation}
Here, $J_{t,\ell}\Sigma_{x,t}b_k$ approximates the posterior covariance between the model-implied accuracy in domain $\ell$ and the ability $\theta_{m,k}$. Through the shared general factor, this covariance can be nonzero for $\ell\neq k$, allowing an item in one domain to reduce uncertainty in the estimated accuracies of other domains.

This criterion corresponds to local A-optimality on the domain accuracy scale, which targets the average variance of the estimated domain accuracies. All candidate items are evaluated at the current MAP estimate, avoiding the need to recompute the posterior for each possible response. The MAP estimate, posterior covariance, and profile gradients are updated after each observed response.

\paragraph{Minimum-coverage constraint.}
To satisfy the coverage requirement in Equation~\eqref{eq:coverage}, HOP-CAT restricts item selection to feasible candidates. An unadministered item $i$ is feasible at step $t$ if, after its selection, the remaining $B-t-1$ slots are sufficient to satisfy the minimum-coverage requirements across all domains. Appendix~A provides the formal definition of feasibility. Let $\mathcal E_t$ denote the set of feasible items. HOP-CAT selects the feasible item with the highest utility:
\begin{equation}
  i_{t+1}
  =
  \operatorname*{arg\,max}_{i\in\mathcal E_t}
  U_{t,i}.
  \label{eq:constrained-selection}
\end{equation}
HOP-CAT may select consecutive items from the same domain until doing so would prevent it from meeting the minimum-coverage requirements in other domains. The feasibility check is related to shadow testing \citep{van1998model}, although the disjoint domain structure allows HOP-CAT to verify feasibility without assembling a complete constrained test at each step.

\subsection{Domain Profile Estimation}
\label{sec:hopcat-estimation}

HOP-CAT uses the model-implied domain accuracies in Equation~\eqref{eq:domain-profile-function} to guide item selection. For the final domain profile, responses to administered items are directly observed and need not be predicted. HOP-CAT therefore combines the observed responses with the predicted probabilities of correct responses for the unadministered items:
\begin{equation}
  \begin{aligned}
    \widehat A_{m,k}
    =
    \frac{1}{N_k}
    \Bigl(
      &\sum_{i\in D_k\cap\mathcal S_{m,B}}Y_{m,i}\\
      &+
      \sum_{i\in D_k\setminus\mathcal S_{m,B}}
      \sigma(a_ib_k^\top\widehat x_{m,B}+d_i)
    \Bigr).
  \end{aligned}
  \label{eq:profile-estimate}
\end{equation}
When all items in domain $k$ are administered, $\widehat A_{m,k}$ equals the full-benchmark domain accuracy $A_{m,k}$.

Appendix~A describes the calibration procedure, details the MAP and Laplace updates, derives the item selection criterion, and provides the complete HOP-CAT algorithm.

\section{Experiments}
\label{sec:experiments}

\subsection{Setup}
\label{sec:experiment_setup}

\paragraph{Benchmarks.}
We evaluate HOP-CAT on six benchmarks from the WILD collection
\citep{krumdick2026wild}: Finance, the Finance Fundamentals subset of BizBench \citep{krumdick2024bizbench}; ChemBench \citep{mirza2025chembench}; MATH \citep{hendrycks2021math}; BBEH \citep{kazemi2025bbeh}; BBH \citep{suzgun2023challenging}; and MMLU-Pro \citep{wang2024mmlu}. We select these benchmarks because they are
publicly available, multidomain, and provide aligned item-level
responses from 65 large language models. The benchmarks vary substantially in scale and
domain structure, ranging from 6 to 25 domains and from 600 to 11,807
items (Table~\ref{tab:benchmarks}).

\begin{table}[b]
\centering
\small
\begin{tabular}{lrrr}
\toprule
Benchmark & Domains & Items & Items/domain \\
\midrule
Finance   & 6  & 600     & 100 \\
ChemBench & 8  & 1{,}757 & 220 \\
MATH      & 7  & 5{,}000 & 714 \\
BBEH      & 23 & 4{,}513 & 196 \\
BBH       & 25 & 5{,}580 & 223 \\
MMLU-Pro  & 14 & 11{,}807 & 843 \\
\bottomrule
\end{tabular}
\caption{
Statistics of the six evaluation benchmarks; Items/domain is the mean number of items per domain. MMLU-Pro has 11,807
items in the released data; two items with incomplete responses are
excluded, leaving 11,805 analyzed items.
}
\label{tab:benchmarks}
\end{table}

\paragraph{Baselines.}
We compare HOP-CAT with eight baselines: Fluid Benchmarking \citep{hofmann2025fluid}, Anchor Points \citep{vivek-etal-2024-anchor}, ATLAS \citep{li2025atlas}, tinyBenchmarks \citep{maiapolo2024tinybenchmarks}, two variants of WILD \citep{krumdick2026wild}, and random and stratified sampling. The two WILD variants use V-optimal item selection without (WILD) and with (WILD-Cost) token-cost weighting. For ATLAS, we use a regularized 2PL adaptation to improve calibration stability with 50 reference models. For both WILD variants, we follow the original fitting protocol with a maximum of 1,000 L-BFGS-B iterations.

We retain the original scoring rules where applicable. Fluid and the WILD variants originally estimate a scalar ability and predict task-level performance, respectively. To obtain domain-level estimates for these methods, we average the predicted probabilities of correct responses across items within each domain. Appendix~B provides implementation details for all methods, examines the sensitivity of WILD to additional optimization iterations, and reports the results for random and stratified sampling.

\paragraph{Evaluation protocol.}
Using a fixed random seed, we partition the 65 models into 50 reference models and 15 held-out target models. We use the same split for all methods and evaluate five item budgets, $B\in\{25,50,100,200,500\}$. We set $c_k=1$ for all $k$, the largest minimum-coverage requirement feasible across all benchmarks and budgets, since BBH contains 25 domains and the smallest budget is 25 items. For each combination of benchmark, budget, and target model, we run each method with three item-selection seeds. Across nine methods, six benchmarks, five budgets, 15 target models, and three seeds, this yields 12,150 evaluation runs.

We first average results across seeds for each target model and treat target models as the units of analysis. We quantify uncertainty using a paired bootstrap over target models with 10,000 resamples, preserving the pairing across methods and all six benchmarks. We report individual 95\% percentile confidence intervals without adjustment for multiple comparisons. To assess robustness to the choice of reference and target models, we repeat the full comparison on five additional random splits and five splits that hold out entire model families, identified by model name (Appendix~B).

\paragraph{Evaluation metrics.}
Our primary evaluation metrics are Profile MAE and Profile RMSE, defined in Equation~\eqref{eq:profile-error}. To assess the accuracy of overall score estimates, we also report aggregate-score MAE, based on the absolute error $|\widehat{\bar A}_m-\bar A_m|$, where $\widehat{\bar A}_m=\sum_{k=1}^{K}(N_k/|\mathcal I|)\,\widehat A_{m,k}$. For each target model, we compute worst-domain MAE by first averaging the absolute estimation error within each domain across seeds and then taking the maximum across domains. To assess domain coverage, we record the number of domains with no administered items, $Z_m=\sum_{k=1}^{K}\mathbf 1\{|\mathcal S_{m,B}\cap D_k|=0\}$. All metrics are averaged across the 15 target models, with equal weighting across budgets and benchmarks when applicable.

\paragraph{Controlled simulation.}
To examine how the underlying ability structure, the number of reference models, and the item budget affect the performance of efficient evaluation methods, we conduct a controlled simulation study using a 36-condition factorial design. We evaluate all methods except WILD-Cost, for which item-specific cost weights are undefined in the synthetic setting. The design crosses three data-generating processes (unidimensional, higher-order, and independent), three numbers of reference models $N_{\mathrm{ref}}\in\{20,50,100\}$, and four item budgets $B\in\{20,50,100,200\}$, with $K=10$ domains in all conditions. We conduct 50 Monte Carlo replications per condition, each with 15 target models. The primary outcome is Profile MAE.

In the simulations, HOP-CAT estimates domain accuracies using the full-bank predictions $\mu_k(\widehat x_{m,B})$ in Equation~\eqref{eq:domain-profile-function} rather than the observed-plus-imputed estimator in Equation~\eqref{eq:profile-estimate}, while each baseline retains its original scoring rule. Additional simulations examine the individual contributions of item selection and profile estimation, as well as the sensitivity of HOP-CAT to specific design choices. Appendix~C provides details of the data-generating processes, scoring procedures, and experimental conditions.

\begin{figure*}[t]
    \centering
    \includegraphics[width=1\linewidth]{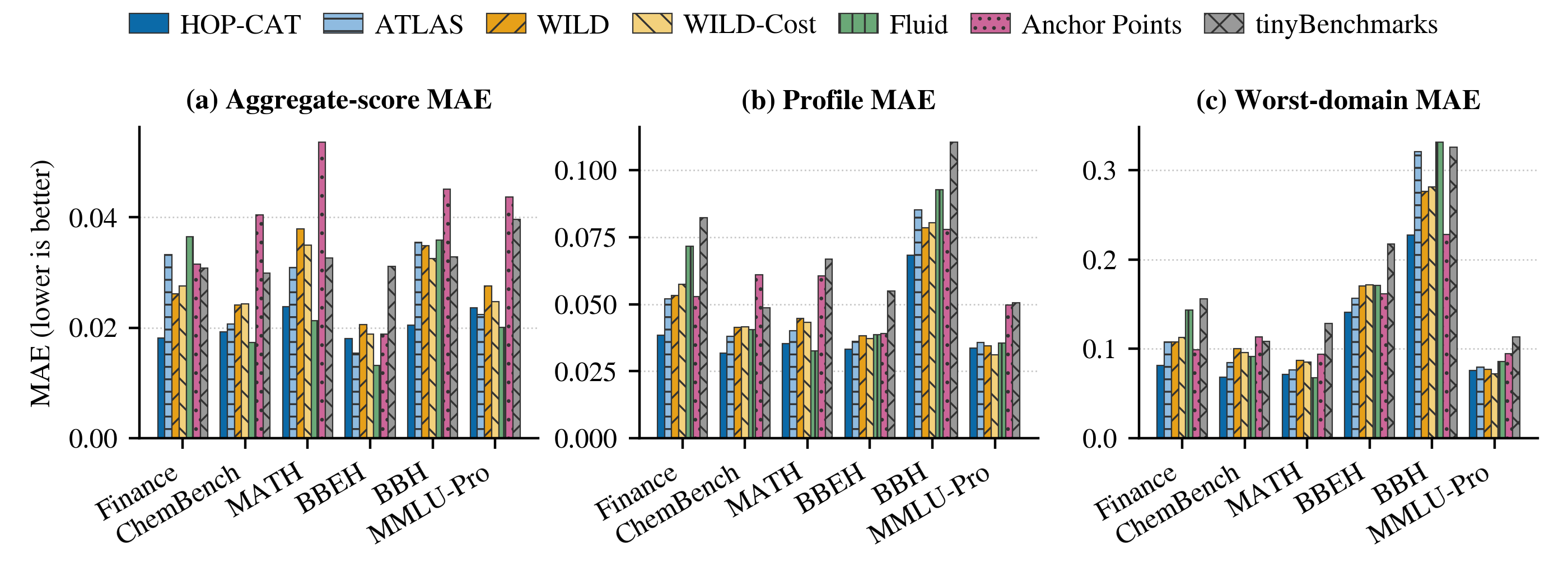}
    \caption{
Aggregate-score, profile, and worst-domain MAE on six benchmarks, averaged over five item budgets and 15 target models. Lower is better.
}
    \label{fig:Main}
\end{figure*}

\begin{table}[t]
\centering
\small
\setlength{\tabcolsep}{4pt}
\begin{tabular}{@{}lccccc@{}}
\toprule
& \multicolumn{5}{c}{Item budget $B$} \\
\cmidrule(l){2-6}
Method & 25 & 50 & 100 & 200 & 500 \\
\midrule
HOP-CAT & \textbf{0.053} & \textbf{0.046} & \textbf{0.040} & \textbf{0.034} & \textbf{0.026} \\
ATLAS & 0.060 & 0.054 & 0.049 & 0.044 & 0.033 \\
WILD & 0.058$^{\dagger}$ & 0.051 & 0.047 & 0.044 & 0.042 \\
WILD-Cost & 0.059 & 0.051 & 0.046 & 0.044 & 0.042 \\
Fluid & 0.058$^{\dagger}$ & 0.053 & 0.051 & 0.049 & 0.048 \\
Anchor Points & 0.069 & 0.064 & 0.059 & 0.053 & 0.040 \\
tinyBenchmarks & 0.100 & 0.082 & 0.067 & 0.057 & 0.038 \\
\bottomrule
\end{tabular}
\caption{
Profile MAE averaged over the six benchmarks at each item budget. $^{\dagger}$ marks baselines whose difference from HOP-CAT has a 95\% paired bootstrap interval that includes zero; all other baselines have significantly higher error than HOP-CAT.
}
\label{tab:profile-mae-by-budget}
\end{table}

\begin{figure}[t]
    \centering
    \includegraphics[width=0.99\linewidth]{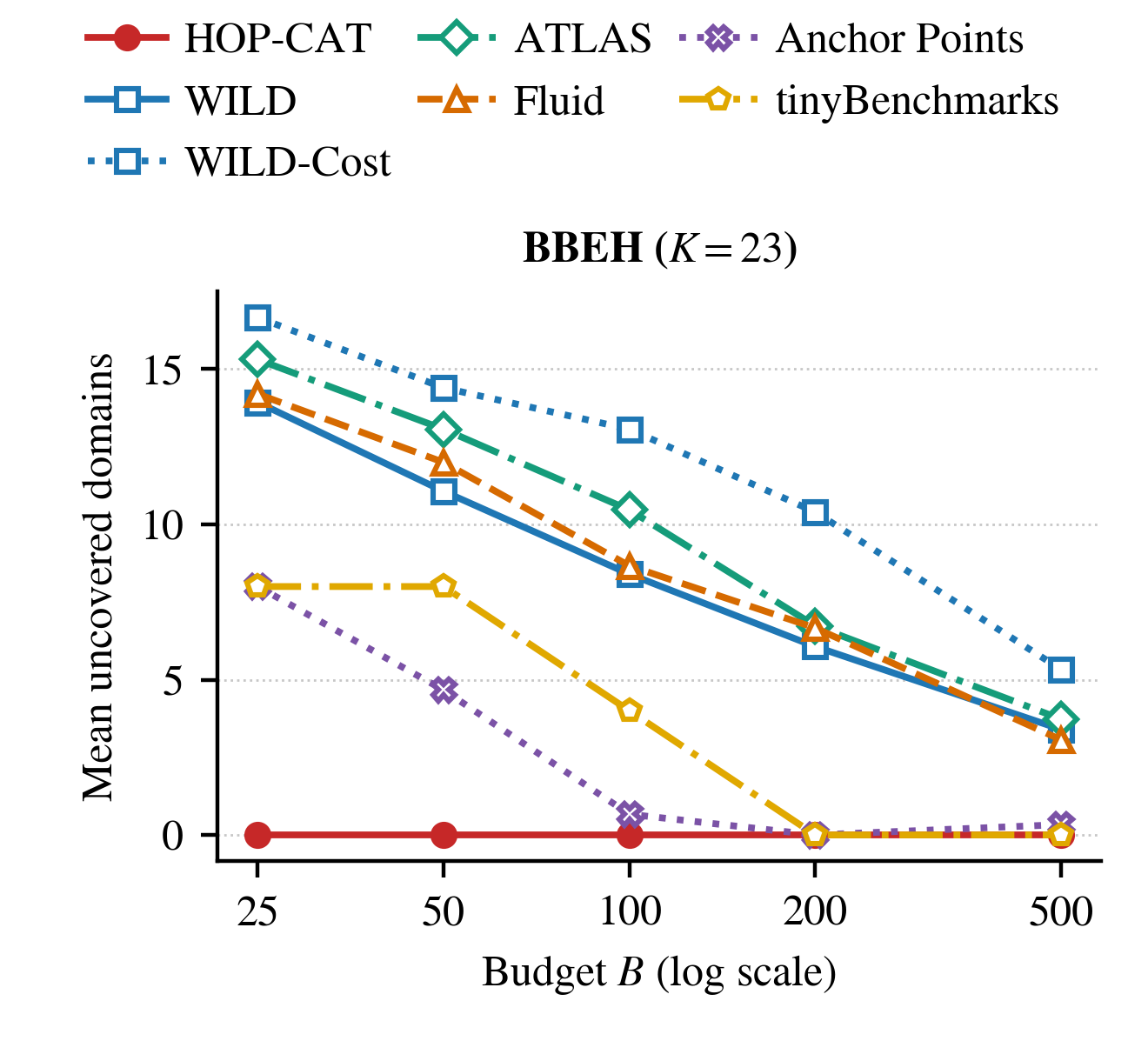}
    \caption{
Domain coverage on BBEH across item budgets: the mean number of domains with no administered items (lower is better), averaged over seeds within each target model and then over the 15 target models.
}
    \label{fig:BBEH}
\end{figure}

\subsection{Results}
\label{sec:experiment_results}

\paragraph{Finding 1: Accurate aggregate scores do not guarantee accurate domain profiles, and existing adaptive methods can leave domains untested.}
On BBH (Figure~\ref{fig:Main}), tinyBenchmarks achieves one of the lowest aggregate-score MAEs ($0.033$) but the highest Profile MAE ($0.110$). Conversely, Anchor Points has the highest aggregate-score MAE ($0.045$) but one of the lowest Profile MAEs ($0.078$). HOP-CAT achieves the lowest MAE at both the aggregate ($0.020$) and profile ($0.068$) levels.

Existing adaptive methods also leave some domains entirely untested. On BBEH (Figure~\ref{fig:BBEH}), with a budget of 100 items, WILD, WILD-Cost, ATLAS, and Fluid leave an average of $8.4$, $13.1$, $10.5$, and $8.7$ of the 23 domains untested, respectively. HOP-CAT ensures complete domain coverage at every budget by construction. Although an untested domain may still be estimated accurately, its estimate relies entirely on the target model's responses in other domains and on relationships learned from the reference models.

\paragraph{Finding 2: HOP-CAT achieves the lowest domain profile estimation error in most settings across different model splits.}
Among the nine methods, HOP-CAT achieves the lowest Profile MAE in 22 of the 30 benchmark--budget combinations. When averaged across budgets, HOP-CAT ranks first on four of the six benchmarks in both Profile MAE (Figure~\ref{fig:Main}) and Profile RMSE (Appendix~B). Fluid performs best on MATH and WILD-Cost on MMLU-Pro. HOP-CAT also achieves the lowest worst-domain MAE on the same four benchmarks and remains competitive in aggregate-score MAE.

When averaged across benchmarks, HOP-CAT achieves the lowest Profile MAE at every item budget (Table~\ref{tab:profile-mae-by-budget}). At budgets of 50 or more items, its Profile MAE is significantly lower than that of every baseline.

These results are consistent across alternative model splits. On the five additional random splits and on the five family-held-out splits, HOP-CAT achieves the lowest Profile MAE in 22 and 23 of the 30 benchmark--budget combinations, respectively. For both sets of splits, its advantage over each baseline, averaged across benchmarks, is statistically significant at every budget. Because WILD, WILD-Cost, and Fluid score administered items by their predicted probabilities rather than the observed responses, we also rescore them with the estimator in Equation~\eqref{eq:profile-estimate}. This narrows the differences at larger budgets, but HOP-CAT retains a statistically significant advantage over each of these methods at every budget on both sets of splits (Appendix~B).

\begin{table}[t]
\centering
\setlength{\tabcolsep}{3.4pt}
\begin{tabular}{@{}lrrr@{}}
\toprule
& \multicolumn{2}{c}{Profile MAE} & \\
\cmidrule(lr){2-3}
Regime & HOP-CAT & Best baseline & Reduction (\%) \\
\midrule
\multicolumn{4}{@{}l}{\textit{Data-generating process}} \\
Unidimensional & \textbf{0.0422} & 0.0457 & 7.8 \\
Higher-order & \textbf{0.0511} & 0.0576 & 11.3 \\
Independent & \textbf{0.0771} & 0.1078 & 28.5 \\
\addlinespace
\multicolumn{4}{@{}l}{\textit{Item budget $B$}} \\
20 & \textbf{0.0764} & 0.0943 & 19.0 \\
50 & \textbf{0.0600} & 0.0841 & 28.6 \\
100 & \textbf{0.0499} & 0.0758 & 34.1 \\
200 & \textbf{0.0407} & 0.0647 & 37.1 \\
\addlinespace
\multicolumn{4}{@{}l}{\textit{Number of reference models $N_{\mathrm{ref}}$}} \\
20 & \textbf{0.0628} & 0.0866 & 27.5 \\
50 & \textbf{0.0550} & 0.0785 & 29.9 \\
100 & \textbf{0.0525} & 0.0749 & 29.9 \\
\bottomrule
\end{tabular}
\caption{Profile MAE of complete pipelines in the controlled simulations. The design has 36 conditions (3 data-generating processes $\times$ 3 numbers of reference models $\times$ 4 budgets) with $K=10$ domains. Each row is an equal-weight average over the remaining factors, and the best baseline is selected separately within each row.}
\label{tab:complete_pipeline_operating_regimes_latest}
\end{table}

\paragraph{Finding 3: In controlled simulations, HOP-CAT's advantage holds across data-generating processes, numbers of reference models, and budgets.}
In controlled simulations, HOP-CAT achieves the lowest Profile MAE in 32 of the 36 experimental conditions, with all four exceptions occurring under the unidimensional data-generating process. It also achieves the lowest Profile MAE at every level of each experimental factor when averaged over the other two factors (Table~\ref{tab:complete_pipeline_operating_regimes_latest}).

Relative to the best-performing baseline under each data-generating process, HOP-CAT reduces Profile MAE by 7.8\%, 11.3\%, and 28.5\% under the unidimensional, higher-order, and independent processes, respectively. The improvement is smallest under the unidimensional process, for which the single-factor baselines are correctly specified. The largest improvement occurs when domain abilities are independent. Under this condition, calibration attributes little of the variation in domain abilities to the general factor, allowing HOP-CAT to rely primarily on domain-specific information.

\paragraph{Finding 4: Higher-order profile estimation consistently improves accuracy, and adaptive selection improves on stratified sampling.}
We separately isolate the contributions of profile estimation and item selection. In the simulations, when the administered items and responses are held fixed, the higher-order joint MAP estimator has the lowest Profile MAE in all 18 conditions (Appendix~C); averaged within each data-generating process, it reduces Profile MAE by 13.9\%, 15.0\%, and 27.0\% relative to the best alternative, MAP estimation under WILD's multidimensional model (MIRT MAP). When calibration, posterior updating, and scoring are held fixed and only the item-selection rule is changed, HOP-CAT's selection improves on stratified sampling in all 12 conditions, whereas differences among adaptive rules are small: HOP-CAT's relative advantage over the best competing rule ranges from $-1.9\%$ to $+2.3\%$, and its rule is better in 6 of 12 conditions (Appendix~C). On the real benchmarks, replacing HOP-CAT's item selection with proportional stratified sampling, while keeping its calibration and profile estimator, increases Profile MAE by 19--27\% at budgets of up to 200 items and by 11\% at $B=500$ (Appendix~B).

\section{Conclusion}
\label{sec:conclusion}

Drawing on psychometric validity theory, we argue that efficient LLM evaluation should preserve the information needed for the intended interpretations and uses of benchmark scores. For multidomain benchmarks, this includes the information needed to characterize a model's relative strengths and weaknesses across domains. Our empirical evaluation across six multidomain benchmarks shows that methods that accurately recover overall scores can still produce substantial errors in individual domain scores and leave some domains entirely untested. To support domain-level interpretations, we propose HOP-CAT, which combines higher-order latent-trait modeling with content-constrained adaptive testing to estimate a model's domain profile under a fixed item budget. HOP-CAT achieves the lowest domain profile estimation error in 22 of 30 benchmark--budget combinations while ensuring that every domain is directly tested.

Our component analyses show that the higher-order profile estimator, which jointly models general and domain-specific abilities, consistently improves estimation accuracy in controlled simulations, and that adaptive item selection improves on stratified sampling in both simulations and real benchmarks. The benefits of information sharing, however, depend in part on how well the cross-domain relationships observed among reference models generalize to the target model. When a target model performs substantially better or worse in a particular domain than would be expected from its performance in other domains, borrowing information across domains may attenuate these differences. Direct observations within each domain may help mitigate this dependence on cross-domain relationships learned from the reference models.

Our study has several limitations. First, our experiments include six benchmarks and 65 models from a single collection. Although holding out entire model families reduces the dependence between reference and target models, further research is needed to examine how well HOP-CAT generalizes to broader model populations, particularly when cross-domain relationships differ from those observed during calibration. Second, HOP-CAT requires complete response data from reference models and treats estimated item parameters as fixed. Future work could explore calibration methods that accommodate incomplete response matrices or require fewer reference models. Finally, our study focuses on benchmarks with predefined, mutually exclusive domains and objectively scored items. Future research could examine how HOP-CAT might be adapted to accommodate items that assess multiple domains or require more complex scoring procedures, such as those used in open-ended generation tasks.

More broadly, our findings suggest that different uses of benchmark scores may call for different approaches to efficient evaluation. A method that accurately preserves model rankings may be well suited to leaderboard comparisons but provide insufficient evidence for identifying a model's strengths and weaknesses across domains. This consideration extends beyond evaluation efficiency to the design of LLM evaluations more generally. As LLMs are evaluated for increasingly diverse purposes, greater attention should be given to the conclusions that benchmark scores are intended to support and the evidence required to justify them. We hope that this work encourages further consideration of the validity of score interpretations and uses throughout the design and assessment of LLM evaluations.

\bibliography{aaai2027}

\clearpage
\onecolumn
\raggedbottom
\renewcommand{\topfraction}{0.9}
\renewcommand{\bottomfraction}{0.8}
\renewcommand{\textfraction}{0.1}
\renewcommand{\floatpagefraction}{0.8}
\makeatletter
\setlength{\@fptop}{0pt}
\setlength{\@fpbot}{0pt plus 1fil}
\makeatother
\appendix
\setcounter{secnumdepth}{2}
\numberwithin{equation}{section}
\numberwithin{table}{section}
\setlength{\parindent}{0pt}
\setlength{\parskip}{3.5pt plus 0.8pt}
{\centering\LARGE\bfseries Appendix\par}
\vspace{1.5em}
\section{HOP-CAT Method Details}
\label{app:method-details}

Section~\ref{app:hopcat-calibration} describes the reference calibration, and
Sections~\ref{app:hopcat-prior} and~\ref{app:hopcat-inference} present the
response model and the MAP and Laplace updates.
Section~\ref{app:hopcat-selection} derives the item-selection criterion, and
Sections~\ref{app:hopcat-coverage} and~\ref{app:hopcat-ties} define
feasibility and tie-breaking. Finally, Section~\ref{app:hopcat-scoring} presents
the observed-plus-imputed domain profile, and Section~\ref{app:hopcat-algorithm}
states the complete algorithm.

\subsection{Reference Calibration}
\label{app:hopcat-calibration}

For each split, we estimate the item parameters and the higher-order
parameters from the complete responses of the $M=|\mathcal M_{\mathrm{ref}}|$
reference models, using a singular value decomposition (SVD) of domain
accuracies, item--domain correlations, and empirical item accuracies.
These parameters remain fixed during target-model evaluation, so all
posterior uncertainties are conditional on them.

\paragraph{General factor.}
To estimate the general ability of the reference models, we apply SVD to
their domain accuracy matrix. Let $P_{r,k}$ denote the accuracy of reference
model $r$ in domain $k$. We center each column of the $M\times K$ matrix $P$, whose rows correspond to
reference models and whose columns correspond to domains, to remove
differences in mean accuracy across domains and decompose the
centered matrix $P^c$ as follows:
\begin{equation}
\begin{aligned}
  P_{r,k} &= \frac{1}{N_k}\sum_{i\in D_k}Y_{r,i},
  & \bar P_k &= \frac{1}{M}\sum_{r\in\mathcal M_{\mathrm{ref}}}P_{r,k},\\
  P^c_{r,k} &= P_{r,k}-\bar P_k,
  & P^c &= Q\operatorname{diag}(s)W^\top .
\end{aligned}
\label{eq:app-calibration-svd}
\end{equation}
Here, $Q$ and $W$ contain the left and right singular vectors, respectively,
and $s$ contains the singular values in descending order. We obtain the raw
general factor scores from the leading singular component as
$g^{\mathrm{raw}}=\sqrt{s_1}\,Q_{\cdot,1}$. We standardize these scores to
have mean zero and unit variance if their population standard deviation
exceeds $\delta=10^{-9}$ and otherwise retain the raw scores. Because the
sign of a singular vector is arbitrary, we reverse the direction of the
scores if their correlation with each reference model's average accuracy
across domains, $K^{-1}\sum_k P_{\cdot,k}$, is negative. We denote the
resulting vector of general factor scores by $g$.

\paragraph{Domain loadings and residual scales.}
Given the general factor scores $g$, we estimate the loading $\lambda_k$ and the standard deviation $\tau_k$ of the domain-specific deviations for each domain $k$. To place domain scores on a common scale, we standardize the accuracies within each domain across reference models. For domains with population standard deviation $\operatorname{sd}_p(P_{\cdot,k})\geq\delta$, we compute
\begin{equation}
\begin{aligned}
  h_k &= \frac{P^c_{\cdot,k}}{\operatorname{sd}_p(P_{\cdot,k})},\\
  \lambda_k &= \frac{\operatorname{Cov}_s(h_k,g)}
                    {\operatorname{Var}_p(g)+\delta},\\
  \tau_k &= \max\!\left\{\operatorname{sd}_p(h_k-\lambda_k g),10^{-6}\right\}.
\end{aligned}
\label{eq:app-loadings}
\end{equation}
Here, $h_k$ denotes the vector of standardized accuracies in domain $k$, and $h_k-\lambda_k g$ represents the domain-specific deviations from the scores predicted by the general factor. We impose a lower bound of $10^{-6}$ on $\tau_k$ for numerical stability. The population standard deviation $\operatorname{sd}_p$ and variance $\operatorname{Var}_p$ use divisor $M$, whereas the sample covariance $\operatorname{Cov}_s$ uses $M-1$.

For domains with $\operatorname{sd}_p(P_{\cdot,k})<\delta$, the reference models exhibit insufficient variation to estimate the domain loading reliably. In these cases, we set $h_k=\mathbf 0$, $\lambda_k=0$, and $\tau_k=1$.

\paragraph{Item intercepts and discriminations.}
We estimate item intercepts from empirical item accuracies and discriminations from the correlations between item responses and standardized domain scores across reference models. For item $i\in D_k$, let $\bar Y_i=M^{-1}\sum_{r\in\mathcal M_{\mathrm{ref}}}Y_{r,i}$ denote its empirical accuracy. To ensure a finite intercept, we clip $\bar Y_i$ to $u_i=\min\{0.999,\max\{0.001,\bar Y_i\}\}$. We then compute
\begin{equation}
  d_i=\log\frac{u_i}{1-u_i},
  \qquad
  a_i=\frac{4\,\operatorname{Corr}(Y_{\cdot,i},h_k)}
              {\operatorname{sd}_p(h_k)+\delta}.
  \label{eq:app-item-parameters}
\end{equation}
The scaling factor $4=1/\sigma'(0)$ is motivated by the slope of the logistic function at its midpoint. We compute the item--domain correlation using the full domain score, including item $i$ itself. If either $\operatorname{sd}_p(Y_{\cdot,i})$ or $\operatorname{sd}_p(h_k)$ is at most $\delta$, we set $a_i=1$. Otherwise, we retain the sign of the correlation, allowing the probability of a correct response to decrease with domain ability for items with negative discriminations.

\subsection{Higher-Order Prior and Response Model}
\label{app:hopcat-prior}

Under the higher-order model in Equation~\eqref{eq:higher-order},
the general ability and domain-specific deviations are mutually
independent. With $\tau_G=1$, the joint prior distribution of the
latent vector
$x_m=(\theta_{G,m},\varepsilon_{m,1},\ldots,\varepsilon_{m,K})^\top$
is
\begin{equation}
  x_m\sim\mathcal N(\mathbf 0,\Sigma_{x,0}),
  \qquad
  \Sigma_{x,0}=\operatorname{diag}(1,\tau_1^2,\ldots,\tau_K^2).
  \label{eq:app-prior}
\end{equation}
Let $b_k=(\lambda_k,\mathbf e_k^\top)^\top$, where $\mathbf e_k$
is the $k$th standard basis vector in $\mathbb R^K$. The latent
ability in domain $k$ is then $\theta_{m,k}=b_k^\top x_m$.
For item $i\in D_k$, Equation~\eqref{eq:item-response-model}
gives the conditional probability of a correct response as
\begin{equation}
  p_i(x)=\Pr(Y_{m,i}=1\mid x_m=x)
  =\sigma(a_i b_k^\top x+d_i).
  \label{eq:app-response}
\end{equation}

Because the general factor is the only component shared across
domains, the prior covariance between abilities in two distinct
domains is
\begin{equation}
  \operatorname{Cov}(\theta_{m,k},\theta_{m,\ell})
  =b_k^\top\Sigma_{x,0} b_\ell
  =\lambda_k\lambda_\ell,
  \qquad k\neq\ell.
  \label{eq:app-domain-covariance}
\end{equation}
This dependence allows responses in one domain to inform
ability estimates in other domains.

\subsection{Joint MAP Estimation and Laplace Covariance}
\label{app:hopcat-inference}

After $t$ items have been administered, let
$\mathcal S_{m,t}=\{i_1,\ldots,i_t\}$ denote the administered item set
and $\mathcal Y_{m,t}=\{(i,Y_{m,i}):i\in\mathcal S_{m,t}\}$
the observed item--response pairs. HOP-CAT selects each item
deterministically from the calibrated parameters, the item budget, the
coverage requirements, and the previously observed responses. Because
each selection depends on $x_m$ only through these observed responses,
the selection terms in the joint probability of the administered
sequence do not depend on $x_m$. The likelihood for $x_m$ is therefore
proportional to the product of the conditional response probabilities.

\paragraph{Posterior in whitened coordinates.}
We reparameterize the latent vector as $x=Tz$, where
$T=\operatorname{diag}(1,\tau_1,\ldots,\tau_K)$, so that the prior
distribution of $z$ is $\mathcal N(\mathbf 0,I_{K+1})$. Substituting
$x=Tz$ into Equation~\eqref{eq:app-response} gives the linear predictor
$\eta_i(z)=v_i^\top z+d_i$, where $v_i=a_iT^\top b_{k(i)}$.
For a binary response $y$, the item log-likelihood can be written as
\[
  y\log p_i(Tz)+(1-y)\log(1-p_i(Tz))
  =y\eta_i(z)-\log(1+e^{\eta_i(z)}).
\]
Combining the response likelihood with the standard normal prior gives
the following negative log-posterior, up to an additive constant:
\begin{equation}
  \mathcal L_{m,t}(z)=\tfrac12 z^\top z+
  \sum_{i\in\mathcal S_{m,t}}\left[
    \log(1+e^{\eta_i(z)})-Y_{m,i}\eta_i(z)\right].
  \label{eq:app-objective}
\end{equation}
For brevity, let $p_i=p_i(Tz)$. Using
$\nabla_z\eta_i=v_i$ and $\nabla_z p_i=p_i(1-p_i)v_i$,
we obtain the gradient and Hessian of the negative log-posterior:
\begin{equation}
\begin{aligned}
  \nabla\mathcal L_{m,t}(z)
    &= z+\sum_{i\in\mathcal S_{m,t}}(p_i-Y_{m,i})v_i,\\
  H_t(z)
    &= I_{K+1}+\sum_{i\in\mathcal S_{m,t}}p_i(1-p_i)v_iv_i^\top .
\end{aligned}
\label{eq:app-derivatives}
\end{equation}
Since each item contributes a positive semidefinite matrix to the
Hessian, $H_t(z)\succeq I_{K+1}$. The negative log-posterior is therefore
strongly convex, even when no items have been administered in some
domains. Consequently, the MAP estimate
$\widehat z_{m,t}=\arg\min_z\mathcal L_{m,t}(z)$ is unique.

\paragraph{Numerical solution.}
After each response, we compute the MAP estimate using Newton's
method, initialized at the previous MAP estimate $\widehat z_{m,t-1}$,
with $\widehat z_{m,0}=\mathbf 0$. At each Newton iteration,
we obtain the search direction $\Delta$ by solving
$H_t(z)\Delta=-\nabla\mathcal L_{m,t}(z)$ using Cholesky
factorization.

Let $\mathcal L=\mathcal L_{m,t}$. We use an Armijo backtracking
line search with candidate step sizes
$\alpha=1,1/2,\ldots,2^{-30}$, accepting the first step that
satisfies
\[
  \mathcal L(z+\alpha\Delta)
  \leq
  \mathcal L(z)
  +10^{-4}\alpha\nabla\mathcal L(z)^\top\Delta.
\]
To account for floating-point rounding errors near the optimum, we
also accept a step if it strictly decreases the infinity norm of the
gradient and increases the objective by no more than eight units in
the last place (ULPs) of
$\max\{1,|\mathcal L(z)|,|\mathcal L(z+\alpha\Delta)|\}$.

We terminate the iterations when
\[
  \|\nabla\mathcal L(z)\|_\infty
  \leq 10^{-6}(1+\|z\|_\infty).
\]
We report an error if the line search fails or the convergence
criterion is not satisfied within 60 Newton iterations.

\paragraph{Laplace approximation on the original scale.}
Since the gradient vanishes at the MAP estimate, the second-order
Taylor expansion of the negative log-posterior around
$\widehat z_{m,t}$ reduces to
\[
  \mathcal L_{m,t}(\widehat z_{m,t}+u)
  \simeq \mathcal L_{m,t}(\widehat z_{m,t})+
    \tfrac12 u^\top H_t(\widehat z_{m,t})u .
\]
The resulting Laplace approximation is a multivariate normal
distribution centered at $\widehat z_{m,t}$ with precision matrix
$H_t(\widehat z_{m,t})$. Transforming back to the original scale
gives the MAP estimate and approximate posterior covariance
\begin{equation}
  \widehat x_{m,t}=T\widehat z_{m,t},
  \qquad
  \Sigma_{x,t}=T H_t(\widehat z_{m,t})^{-1}T^\top .
  \label{eq:app-laplace}
\end{equation}
We retain all posterior cross-covariances, including those between
the general factor and the domain-specific deviations. At $t=0$,
the sums in Equation~\eqref{eq:app-derivatives} are empty, yielding
$\widehat x_{m,0}=\mathbf 0$ and $\Sigma_{x,0}=TT^\top$, the prior
covariance in Equation~\eqref{eq:app-prior}.

\subsection{Derivation of the Item-Selection Criterion}
\label{app:hopcat-selection}

HOP-CAT ranks feasible items according to their estimated reduction
in the average posterior variance of the model-implied domain
accuracies. To evaluate candidate items before observing their
responses, we linearize the domain profile at the current MAP
estimate $\widehat x_{m,t}$ and evaluate all candidates at this
same point. For notational simplicity, let $\Sigma=\Sigma_{x,t}$
denote the current Laplace covariance.

\paragraph{Domain profile uncertainty.}
Recall from Equation~\eqref{eq:domain-profile-function} that the
model-implied accuracy in domain $\ell$ is
$\mu_\ell(x)=N_\ell^{-1}\sum_{j\in D_\ell}p_j(x)$.
Let $p_{t,j}=p_j(\widehat x_{m,t})$ and let $J_{t,\ell}$ denote
the row gradient of $\mu_\ell$ evaluated at $\widehat x_{m,t}$.
Since the logit of item $j\in D_\ell$ is $a_jb_\ell^\top x+d_j$,
differentiating the logistic response function gives
\begin{equation}
\begin{aligned}
 J_{t,\ell}
   &= \frac{1}{N_\ell}\sum_{j\in D_\ell}
       \bigl[\nabla_x p_j(\widehat x_{m,t})\bigr]^\top \\
   &= \underbrace{\left(\frac{1}{N_\ell}\sum_{j\in D_\ell}
       a_j p_{t,j}(1-p_{t,j})\right)}_{\gamma_{t,\ell}} b_\ell^\top .
\end{aligned}
\label{eq:app-jacobian}
\end{equation}
Here, $\gamma_{t,\ell}$ represents the local sensitivity of the
model-implied domain accuracy to changes in the corresponding
domain ability. Because the discrimination parameters enter this
expression with their original signs, items with positive and
negative discriminations may offset one another in the derivative.

Substituting Equation~\eqref{eq:app-jacobian} into the first-order
delta-method approximation in Equation~\eqref{eq:profile-variance},
the average posterior variance of the model-implied domain accuracies
becomes
\[
  V_t=\frac{1}{K}\sum_{\ell=1}^K J_{t,\ell}\Sigma J_{t,\ell}^{\top}
     =\frac{1}{K}\sum_{\ell=1}^K \gamma_{t,\ell}^{\,2}\,
       b_\ell^\top\Sigma b_\ell .
\]

\paragraph{Fisher information and covariance update.}
Let $L_i(x;y)$ denote the negative log-likelihood of a binary
response $y\in\{0,1\}$ to a candidate item $i\in D_k$.
Since $\nabla_x L_i(x;y)=(p_i(x)-y)a_i b_k$, differentiating
again and evaluating the Hessian at the current MAP estimate gives
\[
  \nabla_x^2 L_i(\widehat x_{m,t};y)
    = p_{t,i}(1-p_{t,i})(a_i b_k)(a_i b_k)^\top
    = \underbrace{a_i^2 p_{t,i}(1-p_{t,i})}_{q_{t,i}}\,b_k b_k^\top .
\]
The Hessian is independent of the observed response and therefore
equals the local Fisher information matrix. Since the discrimination
parameter enters quadratically, $q_{t,i}$ is nonnegative regardless
of the sign of $a_i$.

Holding the MAP estimate fixed, we approximate the posterior covariance
after administering item $i$ by adding its Fisher information to the
current posterior precision matrix. Applying the Sherman--Morrison
identity gives the covariance update in
Equation~\eqref{eq:covariance-update}:
\begin{equation}
\begin{aligned}
 \widetilde{\Sigma}_{x,t}^{(i)}
    &= \bigl(\Sigma^{-1}+q_{t,i}b_k b_k^\top\bigr)^{-1} \\
    &= \Sigma-\rho_{t,i}\,\Sigma b_k b_k^\top\Sigma,
\end{aligned}
\label{eq:app-rank-one}
\end{equation}
where
$\rho_{t,i}=q_{t,i}/(1+q_{t,i}b_k^\top\Sigma b_k)$.

\paragraph{Reduction in profile variance.}
Let $\widetilde V_t^{(i)}$ denote the average posterior variance
of the linearized profile obtained by replacing $\Sigma$ with
$\widetilde{\Sigma}_{x,t}^{(i)}$ in
Equation~\eqref{eq:profile-variance}. Using the symmetry of $\Sigma$
and the expression for $J_{t,\ell}$ in
Equation~\eqref{eq:app-jacobian}, we obtain the local A-optimal
selection criterion in Equation~\eqref{eq:hopcat-utility}:
\begin{equation}
\begin{aligned}
 U_{t,i}
   &= V_t-\widetilde V_t^{(i)}\\
   &= \frac{1}{K}\sum_{\ell=1}^{K}
       J_{t,\ell}(\Sigma-\widetilde{\Sigma}_{x,t}^{(i)})J_{t,\ell}^\top\\
   &= \frac{\rho_{t,i}}{K}\sum_{\ell=1}^{K}
       (J_{t,\ell}\Sigma b_k)^2\\
   &= \frac{\rho_{t,i}}{K}\sum_{\ell=1}^{K}
       \gamma_{t,\ell}^{\,2}(b_\ell^\top\Sigma b_k)^2 .
\end{aligned}
\label{eq:app-utility}
\end{equation}
The contribution of domain $\ell$ to the utility of item $i$
depends on the local sensitivity of its accuracy to changes in
ability, $\gamma_{t,\ell}$, and the posterior covariance between
abilities in domains $\ell$ and $k$, $b_\ell^\top\Sigma b_k$.
If either quantity is zero, there is no local reduction in
uncertainty for domain $\ell$. At $t=0$, $\Sigma=\Sigma_{x,0}$, so
$b_\ell^\top\Sigma b_k=\lambda_\ell\lambda_k$ for $\ell\neq k$ by
Equation~\eqref{eq:app-domain-covariance}, and even the first response
can inform ability estimates in other domains through the shared
general factor.

Equation~\eqref{eq:app-utility} gives the exact reduction in
profile variance under the assumed local linearization and
curvature update. After each observed response, HOP-CAT recomputes
the MAP estimate and the full posterior covariance under the
Laplace approximation. However, the local selection criterion does not
guarantee a reduction in the realized estimation error of the
final domain profile in Equation~\eqref{eq:profile-estimate}.

\subsection{Minimum Domain Coverage}
\label{app:hopcat-coverage}

We formalize the minimum-coverage constraint in
Equation~\eqref{eq:coverage}, where $c_k$ denotes the minimum number of
administered items in domain $k$, with $1\leq c_k\leq N_k$ and
$\sum_{k=1}^K c_k\leq B<|\mathcal I|$.

An unadministered item $i$ is \emph{feasible} at step $t$ if
$\mathcal S_{m,t}\cup\{i\}$ can be extended to a set of $B$ items
satisfying Equation~\eqref{eq:coverage}.
Let $R_t(i)$ denote the total remaining coverage deficit after
selecting item $i$. We define
\begin{equation}
\begin{aligned}
  R_t(i)
  &= \sum_{k=1}^K\max\!\left\{0,\,
    c_k-\left|(\mathcal S_{m,t}\cup\{i\})\cap D_k\right|\right\},\\
  \mathcal E_t
  &= \{i\in\mathcal I\setminus\mathcal S_{m,t}:
      R_t(i)\leq B-t-1\}.
\end{aligned}
\label{eq:app-feasible}
\end{equation}

\paragraph{Proposition.}
An item $i\notin\mathcal S_{m,t}$ is feasible if and only if
$R_t(i)\leq B-t-1$. Moreover, selecting an item from
$\mathcal E_t$ at each step guarantees that $\mathcal E_t$ is
nonempty for all $0\leq t<B$ and that the final administered
item set satisfies Equation~\eqref{eq:coverage}.

\paragraph{Proof.}
Since the domains are disjoint, each additional item can reduce
the total coverage deficit by at most one. Therefore, at least
$R_t(i)$ additional items are required after selecting item $i$,
establishing the necessity of $R_t(i)\leq B-t-1$.
For sufficiency, suppose that $R_t(i)\leq B-t-1$.
Because $c_k\leq N_k$ for every domain, each domain's remaining
deficit can be filled with unadministered items from that domain.
This requires exactly $R_t(i)$ items. Any remaining slots can
be filled with arbitrary unadministered items since
$B<|\mathcal I|$. Thus, $\mathcal E_t$ is precisely the set
of feasible candidates.

The assumptions $c_k\leq N_k$, $\sum_{k=1}^K c_k\leq B$, and
$B<|\mathcal I|$ ensure that a feasible set of $B$ items exists
initially, so $\mathcal E_0\neq\emptyset$. If $i_{t+1}\in\mathcal E_t$,
then $\mathcal S_{m,t+1}$ admits a valid completion by definition.
Whenever $t+1<B$, any remaining item in such a completion belongs
to $\mathcal E_{t+1}$. By induction, the feasible set remains
nonempty until the budget is exhausted. At $t=B$, the remaining
coverage deficit is zero, and all domain coverage requirements
are satisfied.

\paragraph{Special case of one item per domain.}
With $c_k=1$ for all $k$, as in all experiments except the
minimum-coverage analysis in Section~\ref{app:floor},
the remaining coverage deficit equals the number of untested
domains. HOP-CAT may continue selecting items from previously
tested domains as long as the remaining budget exceeds this
number. Once the remaining budget equals the number of untested
domains, each subsequent item must come from an untested domain.
Consequently, the number of untested domains at the end of
the evaluation is
\[
  Z_m=\sum_{k=1}^K
  \mathbf 1\{|\mathcal S_{m,B}\cap D_k|=0\}=0.
\]

\subsection{Deterministic Item Selection and Scoring}
\label{app:hopcat-ties}

HOP-CAT breaks ties among feasible items with the highest utility
$U_{t,i}$ by selecting the item with the smallest index. Given a fixed
item ordering, calibrated parameters, target-model responses, and
numerical environment, the selection path and estimated domain profile
therefore do not depend on the item-selection seed, and all three
item-selection seeds yield identical results. For the primary split, we
rerun HOP-CAT once for each benchmark, item budget, and target model.
These reruns reproduce the saved seed-0 full-bank predictions in all
450 runs, with a maximum absolute difference of $2.2\times10^{-16}$,
and we compute all reported HOP-CAT results from them, including those
in Table~\ref{tab:profile-mae-by-budget}, Figure~\ref{fig:Main}, and
Appendix~\ref{app:implementation-real}.

\subsection{Properties of the Domain Profile Estimator}
\label{app:hopcat-scoring}

Let $S=\mathcal S_{m,B}$ denote the final set of administered items
and $p_{B,i}=p_i(\widehat x_{m,B})$ the predicted probability of a
correct response to item $i$. The domain profile estimator in
Equation~\eqref{eq:profile-estimate} can be expressed as the
model-implied accuracy across the full domain plus a correction
based on the prediction residuals of the administered items:
\begin{equation}
\begin{aligned}
  \widehat A_{m,k}
    &= \underbrace{\frac{1}{N_k}\sum_{i\in D_k\cap S}Y_{m,i}}_{\text{observed}}
       +\underbrace{\frac{1}{N_k}\sum_{i\in D_k\setminus S}p_{B,i}}_{\text{imputed}}\\
    &= \mu_k(\widehat x_{m,B})
       +\frac{1}{N_k}\sum_{i\in D_k\cap S}(Y_{m,i}-p_{B,i}).
\end{aligned}
\label{eq:app-observed}
\end{equation}

Subtracting the full-benchmark domain accuracy $A_{m,k}$ gives
\begin{equation}
  \widehat A_{m,k}-A_{m,k}
  =
  \frac{1}{N_k}
  \sum_{i\in D_k\setminus S}(p_{B,i}-Y_{m,i}).
  \label{eq:app-profile-error}
\end{equation}
Thus, only prediction errors on unadministered items contribute
to the estimation error. When all items in a domain have been
administered, the estimated domain accuracy equals the observed
accuracy regardless of the estimated latent abilities. This
identity does not imply that the estimator is unbiased when
only a subset of items is administered.

The item-selection criterion in
Section~\ref{app:hopcat-selection} uses the gradient of the
model-implied domain accuracy $\mu_\ell$ throughout the adaptive
evaluation. Consequently, changing the final scoring rule does
not affect the sequence of selected items. In the simulation
study, HOP-CAT reports the model-implied domain accuracy
$\mu_k(\widehat x_{m,B})$ without the residual correction
(Section~\ref{app:sim-score}).

\subsection{Complete HOP-CAT Algorithm}
\label{app:hopcat-algorithm}

Algorithm~\ref{alg:hopcat-appendix} summarizes the HOP-CAT procedure
for a single target model in the real-benchmark experiments.
Calibration is performed once for a given set of reference models,
and the calibrated parameters are shared across target models.
The scoring procedure used in the simulation study is described
in Section~\ref{app:sim-score}.

\begin{algorithm}[!htbp]
\caption{HOP-CAT for a target model $m$ with item budget $B$}
\label{alg:hopcat-appendix}
\renewcommand{\algorithmicrequire}{\textbf{Input:}}
\renewcommand{\algorithmicensure}{\textbf{Output:}}
\begin{algorithmic}[1]
  \REQUIRE Ordered item set $\mathcal I$ partitioned into
    domains $D_1,\ldots,D_K$, coverage minima $c_1,\ldots,c_K$,
    reference-model responses, item budget $B$, and target model $m$
  \ENSURE Estimated domain profile $\widehat{\mathbf A}_m$

  \STATE Verify that $1\leq c_k\leq N_k$ for all $k$
    and $\sum_{k=1}^{K}c_k\leq B<|\mathcal I|$.
  \STATE Calibrate $(a,d,\lambda,\tau)$ using the reference-model
    responses (Section~\ref{app:hopcat-calibration}).
  \STATE Construct $T$ and $b_1,\ldots,b_K$.
  \STATE Initialize
    $\mathcal S_{m,0}\gets\emptyset$,
    $\mathcal Y_{m,0}\gets\emptyset$.
  \STATE Set $\widehat x_{m,0}\gets\mathbf 0$
    and $\Sigma_{x,0}\gets TT^\top$.

  \FOR{$t=0,\ldots,B-1$}
    \STATE Determine the feasible candidate set $\mathcal E_t$
      using Equation~\eqref{eq:app-feasible}.
    \STATE Compute the profile gradients $J_{t,\ell}$ for
      $\ell=1,\ldots,K$ using Equation~\eqref{eq:app-jacobian}.
    \STATE Compute $U_{t,i}$ for each $i\in\mathcal E_t$
      using Equation~\eqref{eq:app-utility}.
    \STATE $i_{t+1}\gets
      \min\bigl(\operatorname*{arg\,max}_{i\in\mathcal E_t}
      U_{t,i}\bigr)$.
    \STATE Administer item $i_{t+1}$ to model $m$ and
      observe $Y_{m,i_{t+1}}$.
    \STATE $\mathcal S_{m,t+1}\gets
      \mathcal S_{m,t}\cup\{i_{t+1}\}$.
    \STATE $\mathcal Y_{m,t+1}\gets
      \mathcal Y_{m,t}\cup\{(i_{t+1},Y_{m,i_{t+1}})\}$.
    \STATE Initialize Newton's method at $\widehat z_{m,t}$.
    \STATE Obtain $\widehat z_{m,t+1}$ by minimizing
      $\mathcal L_{m,t+1}(z)$ in Equation~\eqref{eq:app-objective}.
    \STATE Update $\widehat x_{m,t+1}$ and $\Sigma_{x,t+1}$
      using Equation~\eqref{eq:app-laplace}.
  \ENDFOR

  \STATE Compute $\widehat A_{m,k}$ for $k=1,\ldots,K$
    using Equation~\eqref{eq:app-observed}.
  \STATE \textbf{return}
    $\widehat{\mathbf A}_m=
    (\widehat A_{m,1},\ldots,\widehat A_{m,K})^\top$.
\end{algorithmic}
\end{algorithm}

\setlength{\belowcaptionskip}{4pt}
\section{Real-Benchmark Experiments}
\label{app:implementation-real}

\subsection{Response Processing and MMLU-Pro Item Count}
\label{app:bank}
We use the benchmark versions in the WILD collection. Finance corresponds
to the Finance Fundamentals subset of BizBench. ChemBench includes 8 of
its 9 topics, MATH the full 5,000-item test set, BBEH all 23 tasks,
BBH 25 of its 27 subtasks, and MMLU-Pro all 14 categories.

Before splitting models, we collapse duplicate model--item responses, letting the
majority determine the score when binary responses conflict and counting ties
as correct. We then drop items missing any of the 65 responses. On MMLU-Pro,
there were 12,805 duplicate model--item groups, including 3,993 with
conflicting responses, and two of the 11,807 items were incomplete, leaving
11,805 for all reported budgets and splits. The other five benchmarks required no
item removals for missingness.

\subsection{Evaluation Design and Implementations}
\label{app:baselines}

We evaluate all methods using the same binary response matrices.
The primary split, generated with a random seed of 1000, assigns
50 of the 65 models to the reference set and the remaining 15 to
the target set. For each benchmark, we administer $B$ distinct
items to each target model, with $B\in\{25,50,100,200,500\}$.
The experimental design comprises
$6\times9\times5\times15\times3=12{,}150$ combinations of
benchmarks, methods, item budgets, target models, and
item-selection seeds. Repeated runs of deterministic methods are
included in this count but provide no additional independent
observations.

For all methods, the estimation target is the domain profile
computed over all retained items in each benchmark, including
those administered during evaluation. In the primary comparison,
we evaluate each method's item-selection rule together with its
corresponding scoring procedure.

For methods that predict item responses, we distinguish two ways of
estimating domain accuracy. The plug-in estimator averages the predicted
probabilities of a correct response over all items in the domain; for
HOP-CAT, this is the full-bank prediction $\mu_k(\widehat x_{m,B})$. The
observed-plus-imputed estimator replaces the predictions for administered
items with the target model's observed responses.

\paragraph{HOP-CAT.}
We implement HOP-CAT as described in
Algorithm~\ref{alg:hopcat-appendix}, using joint MAP estimation
with the full Laplace covariance matrix. We set $c_k=1$ for all
domains, the largest common minimum-coverage requirement feasible
across all benchmarks and budgets, since BBH contains 25 domains
and the smallest item budget is 25. Unless otherwise specified,
we estimate domain scores using the observed-plus-imputed
estimator in Equation~\eqref{eq:app-observed}.

\paragraph{Random and stratified sampling.}
Random sampling selects items uniformly without replacement.
Stratified sampling allocates the item budget in proportion to
domain size. Each domain $k$ is initially allocated
$\lfloor BN_k/|\mathcal I|\rfloor$ items, and the remaining
slots are assigned in descending order of the fractional
remainders. Items are then sampled uniformly without replacement
within each domain.

Both methods estimate domain accuracy using the sample mean
of the administered items within that domain. For domains with
no administered items, we use the mean accuracy across all
administered items. Section~\ref{app:allocation} examines the
contributions of the allocation and scoring rules separately.

\paragraph{ATLAS.}
The original ATLAS method calibrates a three-parameter logistic
(3PL) model. When we performed this calibration in item batches
on a single Finance split, one batch failed to converge within
100,000 expectation--maximization (EM) iterations, so no valid 3PL
calibration was available. We therefore adopted a regularized
two-parameter logistic (2PL) MAP--EM calibration with lower and
upper asymptotes fixed at zero and one, respectively, across
all benchmarks. We did not evaluate the original 3PL calibration
on additional splits or benchmarks.

The first item is sampled uniformly from items with difficulty
$|b|<0.5$. If no such item is available, we select the item
with difficulty closest to zero. At each subsequent step, we
randomly select an item from the five most informative items
according to Fisher information at the current ability estimate,
including all items tied at the cutoff. Ability is updated using
the posterior mean under a standard normal prior. Domain scores
combine observed responses with predicted probabilities for
unadministered items. Items with constant responses across
reference models are excluded from item selection and assigned
the corresponding reference-model majority response.

\paragraph{WILD and WILD-Cost.}
We fit a nested multidimensional item response model with one
general factor and two learned factors, using a nesting weight
of 1 and an $\ell_1$ penalty of 0.01 on the factor loadings.
Both variants update the target model's abilities using MAP
estimation under an empirical prior estimated from the reference
models. WILD selects items according to the V-optimality
criterion. WILD-Cost adjusts the selection criterion by dividing
each item's expected gain by its mean total input and output
token count across reference models.

Both variants estimate domain accuracy by averaging the fitted
probabilities of correct responses across all items within each
domain. The learned factors need not correspond to the predefined
benchmark domains.

\paragraph{Fluid.}
Using the Fluid implementation, we fit a hierarchical
unidimensional 2PL model for 1,000 epochs. We initialize the
target model's ability at the mean ability of the reference
models. At each step, Fluid selects items based on Fisher
information and updates the ability estimate by MAP under a
standard normal prior with the logistic scaling constant set
to one. To obtain domain-level estimates from the scalar
ability estimate, we average the final predicted probabilities
of correct responses across all items within each domain.

\paragraph{Anchor Points.}
We select anchor items as medoids using the distance $1-|r|$,
where $r$ is the correlation between the responses to two items
across reference models. Items with constant responses are
excluded from the correlation calculations but may be used
to fill the remaining item budget.

Pairwise regressions fitted to the reference models' responses
predict the target model's responses to unadministered items
from its responses to the anchor items. We combine these
predictions with the observed anchor responses and compute
the mean within each domain.

\paragraph{tinyBenchmarks.}
We reserve every fifth reference model in index order for
validation, yielding 10 validation models and 40 calibration
models. We estimate item parameters using the calibration
models and select representative items by weighted $k$-means
clustering of the estimated item parameters. The target
model's ability is then estimated from its responses to the
selected items.

The domain-level gpIRT estimator combines two estimates of
domain accuracy. The first weights the observed anchor responses
by their corresponding cluster masses. The second combines
observed responses with predictions for unadministered items.
The mixing weight is determined using the validation models.

\subsection{Paired Intervals for Real-Benchmark Comparisons}
\label{app:intervals}
We resample distinct target models in the paired bootstrap. The repeated
random splits and family holdouts used below are described in
Section~\ref{app:splits}. We first
average each method's errors across its seeds within a model--split
appearance. For benchmark $j$, identity $m$, and split $r$, let $d_{jmr}$
denote the paired error difference in the direction specified in the table,
so that for the observed set of appearances $\mathcal A_j$ we compute
\begin{equation}
  \widehat\Delta(w)=\frac{1}{6}\sum_{j=1}^6
    \frac{\sum_{(m,r)\in\mathcal A_j}w_m d_{jmr}}
         {\sum_{(m,r)\in\mathcal A_j}w_m}.
\end{equation}
Unit weights give the reported estimate. For each of 10,000 resamples, we draw as many
models as there are distinct target models, with replacement, and apply each identity's
multiplicity $w_m$ to all six benchmarks and to every appearance of that
model in the design. This procedure retains the pairing across methods, the
dependence across benchmarks, and the observed frequencies of target models
across splits. Table~\ref{tab:resampling} lists the units.

\begin{table}[!htbp]
\centering
\caption{Resampling units for the primary and robustness comparisons.
Appearances count model--split pairs once per benchmark. An identity
receives one shared multiplicity regardless of its number of appearances.}
\label{tab:resampling}
\small
\renewcommand{\arraystretch}{1.2}
\begin{tabular*}{\linewidth}{@{\extracolsep{\fill}}lrrrrr@{}}
\toprule
Design & Splits & Reference models per split & Target models per split & Appearances & Identities\\
\midrule
Primary & 1 & 50 & 15 & 15 & 15\\
Repeated random & 5 & 50 & 15 & 75 & 53\\
Family holdout & 5 & 48 or 50 & 17 or 15 & 77 & 52\\
\bottomrule
\end{tabular*}
\end{table}

For example, if a target model occurs in three random splits and is drawn
twice, each of its three differences receives weight two in every benchmark,
whereas drawing identities independently for each benchmark would break this
pairing. In the comparison with ten reference models in
Table~\ref{tab:sizeci}, we average over the five subsets of reference models
before resampling the 15 target models.

We report the 2.5th and 97.5th percentiles for each contrast separately,
without a multiplicity adjustment or a simultaneous coverage guarantee. The
comparison conditions on the calibrated item parameters, the benchmark collection, and the
split definitions. Distinct model names act as exchangeable clusters, which
leaves possible dependence between related models. The intervals do not
establish generalization to unseen model lineages, and the reference
resampling in Section~\ref{app:bootstrap-calibration} addresses a different
source of variation.

\subsection{Complete Primary Results}
\label{app:primary}
Let $e_{mks}=\widehat A_{m,k,s}-A_{m,k}$ be the error for
target model $m$, domain $k$, and item-selection seed $s$ at a given budget
and benchmark, so that for each run we compute
\begin{equation}
  \mathrm{Profile\ MAE}=\frac1K\sum_k|e_{mks}|,\qquad
  \mathrm{Profile\ RMSE}=\sqrt{\frac1K\sum_k e_{mks}^2},\qquad
  \mathrm{Aggregate\ AE}=\left|\frac{\sum_kN_ke_{mks}}{\sum_kN_k}\right|.
\end{equation}
Averaging over seeds within target models and then over target models gives
Profile MAE, Profile RMSE, and aggregate-score MAE (Aggregate MAE in the
tables), where the square root precedes averaging. For worst-domain MAE, we
average each domain's absolute error over seeds \emph{before} taking its
maximum,
\begin{equation}
 \mathrm{Worst\text{-}domain\ MAE}=\frac1{15}\sum_m\max_k
       \left(\frac13\sum_{s=0}^2 |e_{mks}|\right).
\end{equation}
Errors are in accuracy units unless explicitly expressed in percentage
points. We report macro errors, that is, errors averaged equally across the
six benchmarks, and budget-averaged results weight all five budgets equally.

Tables~\ref{tab:primary-finance-fundamentals}--\ref{tab:primary-mmlu-pro}
report all 270 combinations of nine methods, six benchmarks, and five
budgets. Based on unrounded means, HOP-CAT achieves the lowest Profile MAE in
22 of 30 benchmark--budget cells, with Fluid leading in five of the other
cells and WILD-Cost in three. It also achieves the lowest Profile RMSE in 22
of 30 cells, while the remaining minima are split among Fluid (four),
WILD-Cost (three), and WILD (one).

\begin{table}[!htbp]
\centering
\caption{Finance. Errors by item budget. Bold indicates the unrounded minimum in each column.}
\label{tab:primary-finance-fundamentals}
\small
\setlength{\tabcolsep}{2pt}
\renewcommand{\arraystretch}{1}
\begin{tabular*}{\linewidth}{@{\extracolsep{\fill}}lrrrrrrrrrr@{}}
\toprule
 & \multicolumn{5}{c}{Profile MAE} & \multicolumn{5}{c}{Profile RMSE} \\
\cmidrule(lr){2-6}\cmidrule(lr){7-11}
Method & 25 & 50 & 100 & 200 & 500 & 25 & 50 & 100 & 200 & 500 \\
\midrule
HOP-CAT & \textbf{0.0603} & \textbf{0.0519} & \textbf{0.0417} & \textbf{0.0279} & \textbf{0.0106} & \textbf{0.0721} & \textbf{0.0629} & \textbf{0.0497} & \textbf{0.0332} & \textbf{0.0138} \\
ATLAS & 0.0746 & 0.0691 & 0.0593 & 0.0440 & 0.0128 & 0.0878 & 0.0817 & 0.0726 & 0.0565 & 0.0162 \\
WILD & 0.0605 & 0.0553 & 0.0550 & 0.0482 & 0.0467 & 0.0738 & 0.0669 & 0.0658 & 0.0578 & 0.0563 \\
WILD-Cost & 0.0713 & 0.0633 & 0.0548 & 0.0511 & 0.0465 & 0.0822 & 0.0755 & 0.0676 & 0.0620 & 0.0561 \\
Fluid & 0.0760 & 0.0758 & 0.0718 & 0.0683 & 0.0663 & 0.0899 & 0.0909 & 0.0876 & 0.0819 & 0.0777 \\
Anchor Points & 0.0711 & 0.0700 & 0.0618 & 0.0489 & 0.0118 & 0.0818 & 0.0796 & 0.0703 & 0.0564 & 0.0155 \\
tinyBenchmarks & 0.1386 & 0.1141 & 0.0826 & 0.0594 & 0.0161 & 0.1604 & 0.1318 & 0.0986 & 0.0711 & 0.0193 \\
Random & 0.1813 & 0.1271 & 0.0832 & 0.0546 & 0.0168 & 0.2137 & 0.1538 & 0.1058 & 0.0688 & 0.0214 \\
Stratified & 0.1652 & 0.1122 & 0.0794 & 0.0552 & 0.0154 & 0.1949 & 0.1352 & 0.0973 & 0.0681 & 0.0185 \\
\midrule
 & \multicolumn{5}{c}{Aggregate-score MAE} & \multicolumn{5}{c}{Worst-domain MAE} \\
\cmidrule(lr){2-6}\cmidrule(lr){7-11}
Method & 25 & 50 & 100 & 200 & 500 & 25 & 50 & 100 & 200 & 500 \\
\midrule
HOP-CAT & \textbf{0.0253} & \textbf{0.0248} & \textbf{0.0233} & \textbf{0.0114} & 0.0058 & \textbf{0.1235} & \textbf{0.1110} & \textbf{0.0896} & \textbf{0.0583} & 0.0266 \\
ATLAS & 0.0477 & 0.0430 & 0.0378 & 0.0323 & 0.0055 & 0.1457 & 0.1367 & 0.1260 & 0.1004 & 0.0314 \\
WILD & 0.0364 & 0.0254 & 0.0305 & 0.0213 & 0.0173 & 0.1267 & 0.1154 & 0.1087 & 0.0950 & 0.0930 \\
WILD-Cost & 0.0314 & 0.0329 & 0.0309 & 0.0254 & 0.0172 & 0.1350 & 0.1208 & 0.1128 & 0.1017 & 0.0926 \\
Fluid & 0.0454 & 0.0466 & 0.0415 & 0.0325 & 0.0163 & 0.1484 & 0.1539 & 0.1506 & 0.1377 & 0.1284 \\
Anchor Points & 0.0443 & 0.0426 & 0.0350 & 0.0289 & 0.0066 & 0.1329 & 0.1306 & 0.1123 & 0.0905 & 0.0283 \\
tinyBenchmarks & 0.0552 & 0.0358 & 0.0301 & 0.0276 & \textbf{0.0054} & 0.2531 & 0.2073 & 0.1672 & 0.1198 & 0.0326 \\
Random & 0.0882 & 0.0471 & 0.0275 & 0.0189 & 0.0076 & 0.2792 & 0.2057 & 0.1572 & 0.1070 & 0.0306 \\
Stratified & 0.0660 & 0.0477 & 0.0308 & 0.0173 & 0.0059 & 0.2628 & 0.1797 & 0.1448 & 0.0954 & \textbf{0.0242} \\
\bottomrule
\end{tabular*}
\end{table}
\begin{table}[!htbp]
\centering
\caption{ChemBench. Errors by item budget. Bold indicates the unrounded minimum in each column.}
\label{tab:primary-chembench}
\small
\setlength{\tabcolsep}{2pt}
\renewcommand{\arraystretch}{1}
\begin{tabular*}{\linewidth}{@{\extracolsep{\fill}}lrrrrrrrrrr@{}}
\toprule
 & \multicolumn{5}{c}{Profile MAE} & \multicolumn{5}{c}{Profile RMSE} \\
\cmidrule(lr){2-6}\cmidrule(lr){7-11}
Method & 25 & 50 & 100 & 200 & 500 & 25 & 50 & 100 & 200 & 500 \\
\midrule
HOP-CAT & \textbf{0.0452} & \textbf{0.0362} & \textbf{0.0329} & \textbf{0.0248} & \textbf{0.0197} & \textbf{0.0529} & \textbf{0.0436} & \textbf{0.0394} & \textbf{0.0295} & \textbf{0.0232} \\
ATLAS & 0.0525 & 0.0423 & 0.0377 & 0.0326 & 0.0247 & 0.0610 & 0.0501 & 0.0458 & 0.0401 & 0.0304 \\
WILD & 0.0526 & 0.0441 & 0.0369 & 0.0374 & 0.0358 & 0.0636 & 0.0547 & 0.0466 & 0.0466 & 0.0450 \\
WILD-Cost & 0.0502 & 0.0447 & 0.0393 & 0.0379 & 0.0359 & 0.0601 & 0.0538 & 0.0485 & 0.0471 & 0.0449 \\
Fluid & 0.0475 & 0.0398 & 0.0392 & 0.0384 & 0.0378 & 0.0584 & 0.0491 & 0.0478 & 0.0466 & 0.0462 \\
Anchor Points & 0.0724 & 0.0670 & 0.0654 & 0.0566 & 0.0434 & 0.0825 & 0.0771 & 0.0746 & 0.0655 & 0.0514 \\
tinyBenchmarks & 0.0726 & 0.0606 & 0.0426 & 0.0406 & 0.0269 & 0.0856 & 0.0719 & 0.0551 & 0.0492 & 0.0334 \\
Random & 0.2197 & 0.1682 & 0.1526 & 0.1001 & 0.0504 & 0.2737 & 0.2167 & 0.2129 & 0.1457 & 0.0666 \\
Stratified & 0.2880 & 0.2023 & 0.1184 & 0.0846 & 0.0475 & 0.3498 & 0.2578 & 0.1533 & 0.1088 & 0.0603 \\
\midrule
 & \multicolumn{5}{c}{Aggregate-score MAE} & \multicolumn{5}{c}{Worst-domain MAE} \\
\cmidrule(lr){2-6}\cmidrule(lr){7-11}
Method & 25 & 50 & 100 & 200 & 500 & 25 & 50 & 100 & 200 & 500 \\
\midrule
HOP-CAT & 0.0271 & 0.0202 & \textbf{0.0170} & 0.0175 & 0.0144 & \textbf{0.0925} & \textbf{0.0812} & \textbf{0.0734} & \textbf{0.0524} & \textbf{0.0415} \\
ATLAS & 0.0339 & 0.0219 & 0.0194 & 0.0163 & 0.0119 & 0.1058 & 0.0917 & 0.0867 & 0.0800 & 0.0583 \\
WILD & 0.0381 & 0.0302 & 0.0186 & 0.0182 & 0.0155 & 0.1204 & 0.1082 & 0.0914 & 0.0905 & 0.0902 \\
WILD-Cost & 0.0356 & 0.0277 & 0.0221 & 0.0208 & 0.0154 & 0.1092 & 0.0992 & 0.0914 & 0.0910 & 0.0880 \\
Fluid & \textbf{0.0239} & \textbf{0.0180} & 0.0170 & 0.0153 & 0.0126 & 0.1073 & 0.0895 & 0.0883 & 0.0857 & 0.0859 \\
Anchor Points & 0.0531 & 0.0443 & 0.0422 & 0.0371 & 0.0255 & 0.1283 & 0.1227 & 0.1242 & 0.1069 & 0.0867 \\
tinyBenchmarks & 0.0529 & 0.0462 & 0.0263 & \textbf{0.0123} & \textbf{0.0119} & 0.1547 & 0.1277 & 0.1136 & 0.0853 & 0.0623 \\
Random & 0.0725 & 0.0731 & 0.0337 & 0.0284 & 0.0121 & 0.4212 & 0.3214 & 0.4327 & 0.3117 & 0.1214 \\
Stratified & 0.0741 & 0.0360 & 0.0273 & 0.0223 & 0.0159 & 0.5321 & 0.4521 & 0.2710 & 0.1882 & 0.1082 \\
\bottomrule
\end{tabular*}
\end{table}
\begin{table}[!htbp]
\centering
\caption{MATH. Errors by item budget. Bold indicates the unrounded minimum in each column.}
\label{tab:primary-math}
\small
\setlength{\tabcolsep}{2pt}
\renewcommand{\arraystretch}{1}
\begin{tabular*}{\linewidth}{@{\extracolsep{\fill}}lrrrrrrrrrr@{}}
\toprule
 & \multicolumn{5}{c}{Profile MAE} & \multicolumn{5}{c}{Profile RMSE} \\
\cmidrule(lr){2-6}\cmidrule(lr){7-11}
Method & 25 & 50 & 100 & 200 & 500 & 25 & 50 & 100 & 200 & 500 \\
\midrule
HOP-CAT & 0.0474 & 0.0407 & 0.0344 & 0.0293 & \textbf{0.0242} & 0.0547 & 0.0480 & 0.0412 & 0.0344 & \textbf{0.0276} \\
ATLAS & 0.0576 & 0.0438 & 0.0370 & 0.0348 & 0.0278 & 0.0641 & 0.0499 & 0.0432 & 0.0404 & 0.0322 \\
WILD & 0.0620 & 0.0469 & 0.0416 & 0.0389 & 0.0338 & 0.0696 & 0.0535 & 0.0483 & 0.0452 & 0.0399 \\
WILD-Cost & 0.0567 & 0.0488 & 0.0405 & 0.0368 & 0.0336 & 0.0639 & 0.0556 & 0.0471 & 0.0432 & 0.0397 \\
Fluid & \textbf{0.0453} & \textbf{0.0339} & \textbf{0.0307} & \textbf{0.0278} & 0.0256 & \textbf{0.0516} & \textbf{0.0400} & \textbf{0.0359} & \textbf{0.0339} & 0.0311 \\
Anchor Points & 0.0705 & 0.0649 & 0.0637 & 0.0556 & 0.0485 & 0.0759 & 0.0695 & 0.0684 & 0.0602 & 0.0525 \\
tinyBenchmarks & 0.0960 & 0.0869 & 0.0684 & 0.0501 & 0.0324 & 0.1101 & 0.1014 & 0.0801 & 0.0603 & 0.0402 \\
Random & 0.1810 & 0.1313 & 0.0820 & 0.0673 & 0.0398 & 0.2169 & 0.1675 & 0.1020 & 0.0821 & 0.0507 \\
Stratified & 0.1962 & 0.1481 & 0.0933 & 0.0624 & 0.0420 & 0.2401 & 0.1840 & 0.1149 & 0.0766 & 0.0528 \\
\midrule
 & \multicolumn{5}{c}{Aggregate-score MAE} & \multicolumn{5}{c}{Worst-domain MAE} \\
\cmidrule(lr){2-6}\cmidrule(lr){7-11}
Method & 25 & 50 & 100 & 200 & 500 & 25 & 50 & 100 & 200 & 500 \\
\midrule
HOP-CAT & \textbf{0.0337} & 0.0258 & 0.0224 & 0.0204 & 0.0169 & 0.0943 & 0.0836 & 0.0746 & \textbf{0.0597} & \textbf{0.0453} \\
ATLAS & 0.0497 & 0.0351 & 0.0271 & 0.0252 & 0.0173 & 0.1023 & 0.0837 & 0.0741 & 0.0687 & 0.0547 \\
WILD & 0.0573 & 0.0405 & 0.0352 & 0.0319 & 0.0247 & 0.1138 & 0.0897 & 0.0827 & 0.0780 & 0.0701 \\
WILD-Cost & 0.0490 & 0.0408 & 0.0328 & 0.0287 & 0.0237 & 0.1062 & 0.0939 & 0.0815 & 0.0751 & 0.0696 \\
Fluid & 0.0365 & \textbf{0.0237} & \textbf{0.0174} & \textbf{0.0166} & 0.0122 & \textbf{0.0885} & \textbf{0.0699} & \textbf{0.0619} & 0.0618 & 0.0571 \\
Anchor Points & 0.0631 & 0.0580 & 0.0561 & 0.0485 & 0.0423 & 0.1067 & 0.1013 & 0.0981 & 0.0879 & 0.0774 \\
tinyBenchmarks & 0.0564 & 0.0464 & 0.0300 & 0.0190 & \textbf{0.0115} & 0.1694 & 0.1621 & 0.1321 & 0.1066 & 0.0725 \\
Random & 0.0541 & 0.0425 & 0.0332 & 0.0301 & 0.0133 & 0.3349 & 0.2530 & 0.1457 & 0.1254 & 0.0811 \\
Stratified & 0.0534 & 0.0425 & 0.0299 & 0.0286 & 0.0131 & 0.3516 & 0.2843 & 0.1542 & 0.1102 & 0.0757 \\
\bottomrule
\end{tabular*}
\end{table}
\begin{table}[!htbp]
\centering
\caption{BBEH. Errors by item budget. Bold indicates the unrounded minimum in each column.}
\label{tab:primary-bbeh}
\small
\setlength{\tabcolsep}{2pt}
\renewcommand{\arraystretch}{1}
\begin{tabular*}{\linewidth}{@{\extracolsep{\fill}}lrrrrrrrrrr@{}}
\toprule
 & \multicolumn{5}{c}{Profile MAE} & \multicolumn{5}{c}{Profile RMSE} \\
\cmidrule(lr){2-6}\cmidrule(lr){7-11}
Method & 25 & 50 & 100 & 200 & 500 & 25 & 50 & 100 & 200 & 500 \\
\midrule
HOP-CAT & 0.0419 & \textbf{0.0372} & \textbf{0.0327} & \textbf{0.0290} & \textbf{0.0249} & 0.0614 & \textbf{0.0548} & \textbf{0.0475} & \textbf{0.0406} & \textbf{0.0350} \\
ATLAS & 0.0409 & 0.0390 & 0.0368 & 0.0344 & 0.0291 & 0.0609 & 0.0580 & 0.0549 & 0.0509 & 0.0419 \\
WILD & 0.0408 & 0.0393 & 0.0386 & 0.0376 & 0.0349 & \textbf{0.0609} & 0.0588 & 0.0575 & 0.0561 & 0.0524 \\
WILD-Cost & 0.0411 & 0.0375 & 0.0363 & 0.0358 & 0.0347 & 0.0624 & 0.0561 & 0.0542 & 0.0542 & 0.0520 \\
Fluid & \textbf{0.0400} & 0.0392 & 0.0383 & 0.0376 & 0.0377 & 0.0611 & 0.0599 & 0.0576 & 0.0562 & 0.0556 \\
Anchor Points & 0.0440 & 0.0420 & 0.0383 & 0.0369 & 0.0341 & 0.0651 & 0.0628 & 0.0556 & 0.0540 & 0.0491 \\
tinyBenchmarks & 0.0765 & 0.0602 & 0.0495 & 0.0480 & 0.0399 & 0.1072 & 0.0835 & 0.0702 & 0.0683 & 0.0569 \\
Random & 0.1669 & 0.1311 & 0.1057 & 0.0718 & 0.0445 & 0.2444 & 0.2020 & 0.1614 & 0.1039 & 0.0637 \\
Stratified & 0.1727 & 0.1463 & 0.0951 & 0.0666 & 0.0421 & 0.2737 & 0.2190 & 0.1393 & 0.0960 & 0.0593 \\
\midrule
 & \multicolumn{5}{c}{Aggregate-score MAE} & \multicolumn{5}{c}{Worst-domain MAE} \\
\cmidrule(lr){2-6}\cmidrule(lr){7-11}
Method & 25 & 50 & 100 & 200 & 500 & 25 & 50 & 100 & 200 & 500 \\
\midrule
HOP-CAT & 0.0231 & 0.0213 & 0.0172 & 0.0155 & 0.0128 & 0.1810 & \textbf{0.1620} & \textbf{0.1426} & \textbf{0.1159} & \textbf{0.1023} \\
ATLAS & 0.0210 & 0.0182 & 0.0150 & 0.0129 & 0.0100 & \textbf{0.1769} & 0.1697 & 0.1621 & 0.1502 & 0.1246 \\
WILD & 0.0246 & 0.0232 & 0.0216 & 0.0192 & 0.0143 & 0.1787 & 0.1748 & 0.1720 & 0.1679 & 0.1595 \\
WILD-Cost & 0.0248 & 0.0195 & 0.0184 & 0.0174 & 0.0140 & 0.1929 & 0.1758 & 0.1644 & 0.1650 & 0.1593 \\
Fluid & \textbf{0.0183} & \textbf{0.0166} & \textbf{0.0129} & \textbf{0.0102} & \textbf{0.0080} & 0.1830 & 0.1767 & 0.1687 & 0.1650 & 0.1623 \\
Anchor Points & 0.0251 & 0.0201 & 0.0168 & 0.0176 & 0.0144 & 0.1858 & 0.1828 & 0.1542 & 0.1498 & 0.1370 \\
tinyBenchmarks & 0.0483 & 0.0406 & 0.0254 & 0.0213 & 0.0198 & 0.2938 & 0.2345 & 0.1962 & 0.1988 & 0.1631 \\
Random & 0.0726 & 0.0422 & 0.0227 & 0.0162 & 0.0126 & 0.4746 & 0.4103 & 0.3650 & 0.2249 & 0.1328 \\
Stratified & 0.0450 & 0.0373 & 0.0225 & 0.0155 & 0.0085 & 0.5203 & 0.4276 & 0.2863 & 0.1885 & 0.1239 \\
\bottomrule
\end{tabular*}
\end{table}
\begin{table}[!htbp]
\centering
\caption{BBH. Errors by item budget. Bold indicates the unrounded minimum in each column.}
\label{tab:primary-bbh}
\small
\setlength{\tabcolsep}{2pt}
\renewcommand{\arraystretch}{1}
\begin{tabular*}{\linewidth}{@{\extracolsep{\fill}}lrrrrrrrrrr@{}}
\toprule
 & \multicolumn{5}{c}{Profile MAE} & \multicolumn{5}{c}{Profile RMSE} \\
\cmidrule(lr){2-6}\cmidrule(lr){7-11}
Method & 25 & 50 & 100 & 200 & 500 & 25 & 50 & 100 & 200 & 500 \\
\midrule
HOP-CAT & \textbf{0.0853} & \textbf{0.0755} & \textbf{0.0660} & \textbf{0.0611} & \textbf{0.0538} & \textbf{0.1116} & \textbf{0.0963} & \textbf{0.0858} & \textbf{0.0792} & \textbf{0.0704} \\
ATLAS & 0.0924 & 0.0893 & 0.0864 & 0.0832 & 0.0750 & 0.1249 & 0.1211 & 0.1183 & 0.1143 & 0.1047 \\
WILD & 0.0868 & 0.0825 & 0.0775 & 0.0736 & 0.0719 & 0.1170 & 0.1096 & 0.1043 & 0.1004 & 0.0980 \\
WILD-Cost & 0.0913 & 0.0819 & 0.0782 & 0.0761 & 0.0745 & 0.1255 & 0.1093 & 0.1045 & 0.1021 & 0.0991 \\
Fluid & 0.0960 & 0.0928 & 0.0926 & 0.0917 & 0.0902 & 0.1281 & 0.1254 & 0.1257 & 0.1243 & 0.1220 \\
Anchor Points & 0.0975 & 0.0890 & 0.0757 & 0.0695 & 0.0579 & 0.1268 & 0.1137 & 0.0945 & 0.0872 & 0.0725 \\
tinyBenchmarks & 0.1370 & 0.1215 & 0.1106 & 0.1016 & 0.0817 & 0.1701 & 0.1511 & 0.1394 & 0.1262 & 0.1015 \\
Random & 0.2595 & 0.2515 & 0.1916 & 0.1373 & 0.0720 & 0.3224 & 0.3170 & 0.2508 & 0.1843 & 0.0954 \\
Stratified & 0.3452 & 0.2454 & 0.1694 & 0.1222 & 0.0709 & 0.4057 & 0.3114 & 0.2148 & 0.1589 & 0.0926 \\
\midrule
 & \multicolumn{5}{c}{Aggregate-score MAE} & \multicolumn{5}{c}{Worst-domain MAE} \\
\cmidrule(lr){2-6}\cmidrule(lr){7-11}
Method & 25 & 50 & 100 & 200 & 500 & 25 & 50 & 100 & 200 & 500 \\
\midrule
HOP-CAT & \textbf{0.0332} & \textbf{0.0218} & \textbf{0.0201} & \textbf{0.0127} & \textbf{0.0143} & \textbf{0.2852} & \textbf{0.2328} & 0.2133 & 0.2130 & 0.1918 \\
ATLAS & 0.0473 & 0.0397 & 0.0347 & 0.0305 & 0.0251 & 0.3357 & 0.3258 & 0.3233 & 0.3155 & 0.3034 \\
WILD & 0.0513 & 0.0423 & 0.0329 & 0.0265 & 0.0215 & 0.3145 & 0.2814 & 0.2691 & 0.2629 & 0.2536 \\
WILD-Cost & 0.0472 & 0.0365 & 0.0305 & 0.0270 & 0.0213 & 0.3566 & 0.2770 & 0.2627 & 0.2597 & 0.2509 \\
Fluid & 0.0424 & 0.0356 & 0.0379 & 0.0356 & 0.0279 & 0.3388 & 0.3328 & 0.3338 & 0.3303 & 0.3221 \\
Anchor Points & 0.0614 & 0.0535 & 0.0405 & 0.0395 & 0.0308 & 0.3179 & 0.2662 & \textbf{0.2013} & \textbf{0.1957} & 0.1608 \\
tinyBenchmarks & 0.0615 & 0.0350 & 0.0260 & 0.0266 & 0.0152 & 0.3946 & 0.3452 & 0.3355 & 0.3049 & 0.2488 \\
Random & 0.0962 & 0.0510 & 0.0419 & 0.0323 & 0.0161 & 0.5071 & 0.5170 & 0.4507 & 0.3928 & 0.1710 \\
Stratified & 0.0697 & 0.0386 & 0.0462 & 0.0254 & 0.0150 & 0.5973 & 0.4973 & 0.3833 & 0.3022 & \textbf{0.1575} \\
\bottomrule
\end{tabular*}
\end{table}
\begin{table}[!htbp]
\centering
\caption{MMLU-Pro. Errors by item budget. Bold indicates the unrounded minimum in each column.}
\label{tab:primary-mmlu-pro}
\small
\setlength{\tabcolsep}{2pt}
\renewcommand{\arraystretch}{1}
\begin{tabular*}{\linewidth}{@{\extracolsep{\fill}}lrrrrrrrrrr@{}}
\toprule
 & \multicolumn{5}{c}{Profile MAE} & \multicolumn{5}{c}{Profile RMSE} \\
\cmidrule(lr){2-6}\cmidrule(lr){7-11}
Method & 25 & 50 & 100 & 200 & 500 & 25 & 50 & 100 & 200 & 500 \\
\midrule
HOP-CAT & \textbf{0.0399} & 0.0369 & 0.0348 & 0.0323 & \textbf{0.0246} & \textbf{0.0471} & 0.0439 & 0.0416 & 0.0379 & \textbf{0.0296} \\
ATLAS & 0.0402 & 0.0381 & 0.0350 & 0.0336 & 0.0312 & 0.0474 & 0.0451 & 0.0415 & 0.0400 & 0.0370 \\
WILD & 0.0453 & 0.0400 & 0.0305 & 0.0298 & 0.0272 & 0.0530 & 0.0478 & 0.0366 & 0.0357 & 0.0326 \\
WILD-Cost & 0.0418 & \textbf{0.0305} & \textbf{0.0286} & \textbf{0.0289} & 0.0260 & 0.0488 & \textbf{0.0374} & \textbf{0.0347} & \textbf{0.0347} & 0.0318 \\
Fluid & 0.0450 & 0.0361 & 0.0329 & 0.0316 & 0.0323 & 0.0529 & 0.0440 & 0.0408 & 0.0388 & 0.0392 \\
Anchor Points & 0.0565 & 0.0521 & 0.0499 & 0.0475 & 0.0425 & 0.0637 & 0.0591 & 0.0563 & 0.0537 & 0.0488 \\
tinyBenchmarks & 0.0816 & 0.0508 & 0.0468 & 0.0433 & 0.0302 & 0.0925 & 0.0606 & 0.0553 & 0.0511 & 0.0373 \\
Random & 0.2711 & 0.2103 & 0.1449 & 0.1063 & 0.0626 & 0.3311 & 0.2708 & 0.1829 & 0.1370 & 0.0795 \\
Stratified & 0.3199 & 0.2082 & 0.1456 & 0.1033 & 0.0626 & 0.3674 & 0.2537 & 0.1771 & 0.1289 & 0.0768 \\
\midrule
 & \multicolumn{5}{c}{Aggregate-score MAE} & \multicolumn{5}{c}{Worst-domain MAE} \\
\cmidrule(lr){2-6}\cmidrule(lr){7-11}
Method & 25 & 50 & 100 & 200 & 500 & 25 & 50 & 100 & 200 & 500 \\
\midrule
HOP-CAT & \textbf{0.0260} & 0.0245 & 0.0258 & 0.0239 & 0.0178 & 0.0877 & 0.0809 & 0.0813 & 0.0736 & \textbf{0.0566} \\
ATLAS & 0.0287 & 0.0250 & 0.0197 & 0.0204 & 0.0180 & \textbf{0.0876} & 0.0850 & 0.0781 & 0.0776 & 0.0704 \\
WILD & 0.0386 & 0.0348 & 0.0245 & 0.0221 & 0.0176 & 0.0988 & 0.0899 & 0.0689 & 0.0672 & 0.0621 \\
WILD-Cost & 0.0398 & 0.0252 & 0.0213 & 0.0205 & 0.0170 & 0.0919 & \textbf{0.0735} & \textbf{0.0662} & \textbf{0.0655} & 0.0619 \\
Fluid & 0.0338 & \textbf{0.0207} & \textbf{0.0177} & \textbf{0.0144} & 0.0139 & 0.0981 & 0.0895 & 0.0847 & 0.0799 & 0.0771 \\
Anchor Points & 0.0516 & 0.0451 & 0.0434 & 0.0416 & 0.0367 & 0.1029 & 0.0965 & 0.0958 & 0.0928 & 0.0861 \\
tinyBenchmarks & 0.0814 & 0.0419 & 0.0397 & 0.0242 & \textbf{0.0110} & 0.1623 & 0.1210 & 0.1064 & 0.0992 & 0.0790 \\
Random & 0.0741 & 0.0599 & 0.0445 & 0.0293 & 0.0130 & 0.5241 & 0.4650 & 0.3046 & 0.2383 & 0.1223 \\
Stratified & 0.0932 & 0.0501 & 0.0367 & 0.0247 & 0.0162 & 0.5207 & 0.4147 & 0.2724 & 0.2158 & 0.1196 \\
\bottomrule
\end{tabular*}
\end{table}

\paragraph{Calibration sensitivity for WILD.}
Table~\ref{tab:iterations} compares the original 1,000-iteration L-BFGS-B
cap, which all six primary WILD fits reached, with longer fits that stopped
on a relative objective criterion. A further 500-iteration diagnostic
continuation gave projected composite gradient infinity norms of
1.02--30.62, above the $10^{-5}$ threshold, so the comparison measures
sensitivity to the iteration budget and does not establish stationarity or
invariance to further optimization. With longer fits, macro Profile RMSE rises at $B=25$ by 0.0044 for WILD and by 0.0092 for
WILD-Cost and changes by less than 0.0007 at $B\ge100$.

\begin{table}[!htbp]
\centering
\caption{Macro Profile RMSE of WILD and WILD-Cost with the original 1,000-iteration L-BFGS-B cap (Capped) and with longer fits stopped by a relative objective criterion (Extended).}
\label{tab:iterations}
\small
\setlength{\tabcolsep}{2pt}
\renewcommand{\arraystretch}{1}
\begin{tabular*}{\linewidth}{@{\extracolsep{\fill}}llrrrrr@{}}
\toprule
Method & Fit & 25 & 50 & 100 & 200 & 500 \\
\midrule
WILD & Capped & 0.07298 & 0.06521 & 0.05985 & 0.05699 & 0.05404 \\
WILD & Extended & 0.07735 & 0.06454 & 0.05974 & 0.05636 & 0.05415 \\
WILD-Cost & Capped & 0.07383 & 0.06461 & 0.05942 & 0.05721 & 0.05393 \\
WILD-Cost & Extended & 0.08306 & 0.06763 & 0.05986 & 0.05713 & 0.05391 \\
\bottomrule
\end{tabular*}
\end{table}

\paragraph{Uncertainty in the primary comparison.}
To quantify uncertainty in the primary comparison, we use the paired
resampling procedure in Section~\ref{app:intervals}. Table~\ref{tab:mainpaired}
reports both profile metrics for every baseline and budget as paired macro
differences (baseline minus HOP-CAT). Positive values favor HOP-CAT. At $B=25$, the individual
Profile MAE intervals for WILD and Fluid include zero.
\begin{table}[!htbp]
\centering
\caption{Primary split. Differences and individual 95\% intervals in percentage points (baseline minus HOP-CAT).}
\label{tab:mainpaired}
\small
\setlength{\tabcolsep}{2pt}
\renewcommand{\arraystretch}{1.12}
\begin{tabular*}{\linewidth}{@{\extracolsep{\fill}}lccccc@{}}
\toprule
Baseline & 25 & 50 & 100 & 200 & 500 \\
\midrule
\multicolumn{6}{@{}l}{\textit{Profile MAE}} \\
ATLAS & $0.636$ & $0.719$ & $0.829$ & $0.970$ & $0.714$ \\
 & $[0.074, 1.242]$ & $[0.231, 1.258]$ & $[0.387, 1.269]$ & $[0.648, 1.296]$ & $[0.482, 0.952]$ \\
WILD & $0.468$ & $0.494$ & $0.627$ & $1.017$ & $1.542$ \\
 & $[-0.062, 0.988]$ & $[0.176, 0.818]$ & $[0.327, 0.942]$ & $[0.703, 1.324]$ & $[1.166, 1.904]$ \\
WILD-Cost & $0.540$ & $0.473$ & $0.588$ & $1.036$ & $1.558$ \\
 & $[0.018, 1.124]$ & $[0.146, 0.832]$ & $[0.280, 0.919]$ & $[0.745, 1.329]$ & $[1.185, 1.903]$ \\
Fluid & $0.498$ & $0.653$ & $1.052$ & $1.515$ & $2.203$ \\
 & $[-0.006, 1.009]$ & $[0.238, 1.100]$ & $[0.659, 1.470]$ & $[1.150, 1.885]$ & $[1.785, 2.627]$ \\
Anchor Points & $1.532$ & $1.777$ & $1.873$ & $1.843$ & $1.339$ \\
 & $[0.670, 2.489]$ & $[0.968, 2.653]$ & $[1.037, 2.812]$ & $[1.085, 2.677]$ & $[0.876, 1.850]$ \\
tinyBenchmarks & $4.704$ & $3.595$ & $2.636$ & $2.306$ & $1.156$ \\
 & $[4.072, 5.299]$ & $[3.012, 4.136]$ & $[2.155, 3.155]$ & $[1.873, 2.704]$ & $[0.823, 1.469]$ \\
Random & $15.990$ & $12.350$ & $8.627$ & $5.548$ & $2.138$ \\
 & $[14.362, 17.276]$ & $[11.461, 13.150]$ & $[7.724, 9.441]$ & $[4.880, 6.122]$ & $[1.661, 2.559]$ \\
Stratified & $19.455$ & $13.069$ & $7.647$ & $4.832$ & $2.045$ \\
 & $[18.018, 20.742]$ & $[12.119, 13.893]$ & $[6.788, 8.408]$ & $[4.175, 5.412]$ & $[1.603, 2.462]$ \\
\midrule
\multicolumn{6}{@{}l}{\textit{Profile RMSE}} \\
ATLAS & $0.772$ & $0.939$ & $1.185$ & $1.457$ & $1.046$ \\
 & $[0.102, 1.498]$ & $[0.351, 1.623]$ & $[0.635, 1.775]$ & $[1.006, 1.966]$ & $[0.692, 1.421]$ \\
WILD & $0.635$ & $0.695$ & $0.897$ & $1.451$ & $2.077$ \\
 & $[0.043, 1.208]$ & $[0.290, 1.100]$ & $[0.496, 1.300]$ & $[1.027, 1.878]$ & $[1.605, 2.528]$ \\
WILD-Cost & $0.719$ & $0.636$ & $0.854$ & $1.473$ & $2.065$ \\
 & $[0.065, 1.481]$ & $[0.208, 1.090]$ & $[0.449, 1.296]$ & $[1.070, 1.871]$ & $[1.604, 2.510]$ \\
Fluid & $0.701$ & $0.996$ & $1.502$ & $2.114$ & $2.868$ \\
 & $[0.073, 1.328]$ & $[0.482, 1.589]$ & $[0.999, 2.043]$ & $[1.654, 2.599]$ & $[2.390, 3.353]$ \\
Anchor Points & $1.601$ & $1.872$ & $1.906$ & $2.036$ & $1.501$ \\
 & $[0.712, 2.555]$ & $[1.071, 2.752]$ & $[1.020, 2.837]$ & $[1.207, 2.895]$ & $[1.027, 2.045]$ \\
tinyBenchmarks & $5.436$ & $4.178$ & $3.225$ & $2.854$ & $1.482$ \\
 & $[4.712, 6.110]$ & $[3.523, 4.806]$ & $[2.630, 3.856]$ & $[2.334, 3.368]$ & $[1.059, 1.888]$ \\
Random & $20.040$ & $16.304$ & $11.840$ & $7.782$ & $2.960$ \\
 & $[18.398, 21.454]$ & $[15.235, 17.275]$ & $[10.774, 12.770]$ & $[6.825, 8.587]$ & $[2.370, 3.470]$ \\
Stratified & $23.863$ & $16.857$ & $9.856$ & $6.376$ & $2.679$ \\
 & $[22.465, 25.099]$ & $[15.676, 17.871]$ & $[8.827, 10.750]$ & $[5.557, 7.075]$ & $[2.148, 3.171]$ \\
\bottomrule
\end{tabular*}
\end{table}

\paragraph{Budget-averaged Profile RMSE.}
\label{app:budget-rmse}
To complement the budget-averaged Profile MAE in Figure~\ref{fig:Main},
Table~\ref{tab:profile-rmse-all-budgets} reports budget-averaged Profile RMSE
for the seven methods displayed there. HOP-CAT has the lowest Profile RMSE on
Finance, ChemBench, BBEH, and BBH, whereas Fluid leads on MATH and WILD-Cost
on MMLU-Pro. Including random and stratified sampling leaves the
best-performing method on each benchmark unchanged.
\begin{table}[!htbp]
\centering
\caption{
Profile RMSE averaged over the five item budgets
$B\in\{25,50,100,200,500\}$ and 15 target models. Domains are weighted equally within each model, and budgets are weighted equally. Bold marks the lowest value in each column. Lower is better.
}
\label{tab:profile-rmse-all-budgets}
\small
\begin{tabular*}{\linewidth}{@{\extracolsep{\fill}}lcccccc@{}}
\toprule
Method & Finance & ChemBench & MATH & BBEH & BBH & MMLU-Pro \\
\midrule
HOP-CAT & \textbf{0.046} & \textbf{0.038} & 0.041 & \textbf{0.048} & \textbf{0.089} & 0.040 \\
ATLAS & 0.063 & 0.045 & 0.046 & 0.053 & 0.117 & 0.042 \\
WILD & 0.064 & 0.051 & 0.051 & 0.057 & 0.106 & 0.041 \\
WILD-Cost & 0.069 & 0.051 & 0.050 & 0.056 & 0.108 & \textbf{0.037} \\
Fluid & 0.086 & 0.050 & \textbf{0.038} & 0.058 & 0.125 & 0.043 \\
Anchor Points & 0.061 & 0.070 & 0.065 & 0.057 & 0.099 & 0.056 \\
tinyBenchmarks & 0.096 & 0.059 & 0.078 & 0.077 & 0.138 & 0.059 \\
\bottomrule
\end{tabular*}
\end{table}

\subsection{The BBH Example in the Main Comparison}
\label{app:bbh-example}
In Figure~\ref{fig:Main}, which weights the five budgets equally,
tinyBenchmarks has a lower aggregate-score MAE on BBH than Anchor Points
(0.033 vs.\ 0.045) but a higher Profile MAE (0.110 vs.\ 0.078), whereas HOP-CAT has the
lowest errors on both metrics (0.020 and 0.068). The per-budget results in
Table~\ref{tab:primary-bbh} illustrate the difference between the three metrics. At
$B=100$, HOP-CAT's aggregate-score MAE is 0.0201 and its Profile MAE is
0.0660, yet its worst-domain MAE is 0.2133. Across all five budgets, its
worst-domain MAE averages 0.2272 and stays above 0.19.

\begingroup
\setlength{\intextsep}{5pt}
\subsection{Domain Coverage}
\label{app:coverage-results}
For every benchmark and budget, Table~\ref{tab:coverage} averages the count
$Z_m$ from Section~\ref{app:hopcat-coverage} over seeds and target models.
HOP-CAT tests every domain by construction. Proportional stratified
sampling also tested every domain in these experiments, although this
depends on domain sizes and rounding.
At $B=100$ on BBEH, WILD, WILD-Cost, ATLAS, and Fluid leave an average of
8.4, 13.1, 10.5, and 8.7 of the 23 domains untested, respectively
(Figure~\ref{fig:BBEH}).
\begin{table}[!htbp]
\centering
\caption{Mean number of untested domains by benchmark and item budget.}
\label{tab:coverage}
\footnotesize
\setlength{\tabcolsep}{2pt}
\renewcommand{\arraystretch}{1}
\begin{tabular*}{\linewidth}{@{\extracolsep{\fill}}lrrrrrrrrrr@{}}
\toprule
 & \multicolumn{5}{c}{Finance} & \multicolumn{5}{c}{ChemBench} \\
\cmidrule(lr){2-6}\cmidrule(lr){7-11}
Method & 25 & 50 & 100 & 200 & 500 & 25 & 50 & 100 & 200 & 500 \\
\midrule
HOP-CAT & 0.00 & 0.00 & 0.00 & 0.00 & 0.00 & 0.00 & 0.00 & 0.00 & 0.00 & 0.00 \\
ATLAS & 1.69 & 1.36 & 0.44 & 0.00 & 0.00 & 0.76 & 0.31 & 0.00 & 0.00 & 0.00 \\
WILD & 0.07 & 0.00 & 0.00 & 0.00 & 0.00 & 1.33 & 0.33 & 0.07 & 0.00 & 0.00 \\
WILD-Cost & 2.20 & 1.67 & 0.73 & 0.00 & 0.00 & 1.13 & 0.33 & 0.07 & 0.00 & 0.00 \\
Fluid & 1.60 & 1.33 & 0.47 & 0.00 & 0.00 & 1.07 & 0.13 & 0.00 & 0.00 & 0.00 \\
Anchor Points & 0.00 & 0.00 & 0.00 & 0.00 & 0.00 & 0.33 & 0.00 & 0.00 & 0.00 & 0.00 \\
tinyBenchmarks & 0.00 & 0.00 & 0.00 & 0.00 & 0.00 & 2.00 & 0.00 & 0.00 & 0.00 & 0.00 \\
Random & 0.33 & 0.00 & 0.00 & 0.00 & 0.00 & 1.00 & 0.67 & 0.00 & 0.00 & 0.00 \\
Stratified & 0.00 & 0.00 & 0.00 & 0.00 & 0.00 & 0.00 & 0.00 & 0.00 & 0.00 & 0.00 \\
\midrule
 & \multicolumn{5}{c}{MATH} & \multicolumn{5}{c}{BBEH} \\
\cmidrule(lr){2-6}\cmidrule(lr){7-11}
Method & 25 & 50 & 100 & 200 & 500 & 25 & 50 & 100 & 200 & 500 \\
\midrule
HOP-CAT & 0.00 & 0.00 & 0.00 & 0.00 & 0.00 & 0.00 & 0.00 & 0.00 & 0.00 & 0.00 \\
ATLAS & 0.91 & 0.11 & 0.00 & 0.00 & 0.00 & 15.31 & 13.07 & 10.47 & 6.73 & 3.73 \\
WILD & 0.33 & 0.07 & 0.00 & 0.00 & 0.00 & 13.93 & 11.07 & 8.40 & 6.07 & 3.40 \\
WILD-Cost & 0.80 & 0.13 & 0.00 & 0.00 & 0.00 & 16.67 & 14.40 & 13.07 & 10.40 & 5.33 \\
Fluid & 0.53 & 0.13 & 0.00 & 0.00 & 0.00 & 14.20 & 12.00 & 8.67 & 6.67 & 3.07 \\
Anchor Points & 0.00 & 0.00 & 0.00 & 0.00 & 0.00 & 8.00 & 4.67 & 0.67 & 0.00 & 0.33 \\
tinyBenchmarks & 0.00 & 0.00 & 0.00 & 0.00 & 0.00 & 8.00 & 8.00 & 4.00 & 0.00 & 0.00 \\
Random & 0.00 & 0.00 & 0.00 & 0.00 & 0.00 & 8.33 & 4.00 & 0.00 & 0.00 & 0.00 \\
Stratified & 0.00 & 0.00 & 0.00 & 0.00 & 0.00 & 0.00 & 0.00 & 0.00 & 0.00 & 0.00 \\
\midrule
 & \multicolumn{5}{c}{BBH} & \multicolumn{5}{c}{MMLU-Pro} \\
\cmidrule(lr){2-6}\cmidrule(lr){7-11}
Method & 25 & 50 & 100 & 200 & 500 & 25 & 50 & 100 & 200 & 500 \\
\midrule
HOP-CAT & 0.00 & 0.00 & 0.00 & 0.00 & 0.00 & 0.00 & 0.00 & 0.00 & 0.00 & 0.00 \\
ATLAS & 17.36 & 14.84 & 10.82 & 7.09 & 3.22 & 2.96 & 1.29 & 0.53 & 0.09 & 0.00 \\
WILD & 13.73 & 11.20 & 8.93 & 6.13 & 1.60 & 3.87 & 1.47 & 0.60 & 0.00 & 0.00 \\
WILD-Cost & 16.73 & 13.73 & 11.00 & 7.07 & 3.00 & 4.47 & 1.93 & 0.60 & 0.07 & 0.00 \\
Fluid & 17.60 & 14.53 & 11.53 & 8.13 & 3.47 & 4.33 & 1.87 & 0.73 & 0.00 & 0.00 \\
Anchor Points & 8.33 & 3.33 & 3.00 & 2.00 & 0.00 & 1.67 & 1.00 & 0.33 & 0.00 & 0.00 \\
tinyBenchmarks & 8.00 & 0.00 & 0.00 & 0.00 & 0.00 & 3.00 & 0.00 & 1.00 & 0.00 & 0.00 \\
Random & 8.33 & 3.33 & 0.67 & 0.33 & 0.00 & 2.67 & 1.33 & 0.33 & 0.00 & 0.00 \\
Stratified & 0.00 & 0.00 & 0.00 & 0.00 & 0.00 & 0.00 & 0.00 & 0.00 & 0.00 & 0.00 \\
\bottomrule
\end{tabular*}
\end{table}

\endgroup

\subsection{Minimum Coverage per Domain}
\label{app:floor}
We rerun HOP-CAT with a common minimum of $c_k=c$ items per domain
to examine how requiring direct observations affects profile estimation.
Setting $c=0$ removes the constraint. On BBH, the 25 domains require
at least $25c$ items. We therefore compare $c\in\{0,1\}$ across the two
smaller budgets ($B=25,50$) and $c\in\{0,\ldots,4\}$ across the three
larger budgets ($B=100,200,500$). The Untested column in
Table~\ref{tab:floor} averages $Z_m$ over target models, benchmarks,
and budgets within each group.

\begin{table}[!htbp]
\centering
\caption{Coverage floors. The first error columns use observed-plus-imputed scoring. The final two give the plug-in comparison on the same items.}
\label{tab:floor}
\small
\setlength{\tabcolsep}{2pt}
\renewcommand{\arraystretch}{1}
\begin{tabular*}{\linewidth}{@{\extracolsep{\fill}}lrrrrrrr@{}}
\toprule
Budgets & $c_k$ & Cells & Untested & MAE & RMSE & Plug-in MAE & Plug-in RMSE \\
\midrule
25, 50 & 0 & 12 & 2.500 & 0.04947 & 0.06184 & 0.04922 & 0.06141 \\
 & 1 & 12 & 0.000 & 0.04987 & 0.06245 & 0.04959 & 0.06200 \\
\midrule
100, 200, 500 & 0 & 18 & 0.485 & 0.03357 & 0.04216 & 0.03419 & 0.04301 \\
 & 1 & 18 & 0.000 & 0.03359 & 0.04221 & 0.03421 & 0.04305 \\
 & 2 & 18 & 0.000 & 0.03372 & 0.04237 & 0.03432 & 0.04320 \\
 & 3 & 18 & 0.000 & 0.03374 & 0.04232 & 0.03434 & 0.04315 \\
 & 4 & 18 & 0.000 & 0.03373 & 0.04249 & 0.03434 & 0.04332 \\
\bottomrule
\end{tabular*}
\end{table}

Across the two smaller budgets, requiring one item per domain reduced
the mean number of untested domains from 2.50 to zero. With
observed-plus-imputed scoring, macro Profile MAE increased from 0.04947
to 0.04987. Across the three larger budgets, the mean number of untested
domains fell from 0.485 to zero and macro Profile MAE increased from
0.03357 to 0.03359. Over all five values of $c$ at these larger budgets,
macro Profile MAE ranged from 0.03357 to 0.03374 with observed-plus-imputed
scoring and from 0.03419 to 0.03434 with plug-in scoring. We did not
test these differences for significance or equivalence.

\subsection{Repeated Random Splits and Family Holdouts}
\label{app:splits}
To assess robustness to the choice of reference and target models, we rerun
the comparison on repeated random splits and family holdouts, refitting the
methods for each split and reusing its model assignments across all six
benchmarks. The five random splits of 50 reference and 15 target models,
the first of which reuses the primary assignment with all methods refitted,
give 75 target appearances from 53 distinct models. For the family holdouts, we
group the 65 models into 17 named families and place each family entirely in
the reference set or entirely in the target set within a split. Four of these
splits use 50/15, whereas the split holding out all 17 Qwen models uses
48/17. In total, 14 families contribute 77 target appearances from 52
models. Because these groups describe model names, they cannot establish
independent training histories.

Target sets can overlap across splits, and we weight model--split
appearances equally within a benchmark, including all 17 in the larger
holdout. In the paired bootstrap, all appearances of the same model
receive the same resampling weight (Section~\ref{app:intervals}).

With the original baseline scoring rules retained
(Tables~\ref{tab:repeated}--\ref{tab:familypaired}), HOP-CAT attains the
lowest Profile MAE and Profile RMSE in 22 and 23 of 30 cells, respectively,
on the repeated splits and in 23 and 23 cells on the family holdouts. For each design, all 80 individual 95\% intervals
(eight baselines, five budgets, and two metrics) favor HOP-CAT.
These comparisons average errors across the six benchmarks. Individual
benchmarks can favor other methods.

\begin{table}[!htbp]
\centering
\caption{Repeated random splits. Profile MAE/RMSE. Bold indicates the unrounded minimum of each metric within a row.}
\label{tab:repeated}
\footnotesize
\setlength{\tabcolsep}{1pt}
\renewcommand{\arraystretch}{1.4}
\begin{tabular*}{\linewidth}{@{\extracolsep{\fill}}rrrrrrrrrr@{}}
\toprule
$B$ & HOP-CAT & ATLAS & WILD & WILD-Cost & Fluid & \shortstack{Anchor\\Points} & \shortstack{tiny-\\Benchmarks} & Random & Stratified \\
\midrule
\multicolumn{10}{@{}l}{\textit{Finance}} \\
25 & \textbf{0.0631}/\textbf{0.0758} & 0.0757/0.0910 & 0.0728/0.0885 & 0.0814/0.0967 & 0.0794/0.0945 & 0.0757/0.0896 & 0.1202/0.1407 & 0.1804/0.2162 & 0.1694/0.2013 \\
50 & \textbf{0.0537}/\textbf{0.0640} & 0.0703/0.0844 & 0.0649/0.0788 & 0.0673/0.0799 & 0.0780/0.0932 & 0.0699/0.0821 & 0.0942/0.1115 & 0.1264/0.1537 & 0.1166/0.1401 \\
100 & \textbf{0.0433}/\textbf{0.0517} & 0.0619/0.0750 & 0.0627/0.0743 & 0.0634/0.0745 & 0.0765/0.0905 & 0.0597/0.0705 & 0.0734/0.0879 & 0.0826/0.1021 & 0.0777/0.0949 \\
200 & \textbf{0.0303}/\textbf{0.0369} & 0.0468/0.0588 & 0.0590/0.0697 & 0.0608/0.0716 & 0.0738/0.0871 & 0.0495/0.0585 & 0.0553/0.0689 & 0.0530/0.0665 & 0.0543/0.0669 \\
500 & \textbf{0.0111}/\textbf{0.0136} & 0.0124/0.0157 & 0.0572/0.0676 & 0.0571/0.0676 & 0.0710/0.0836 & 0.0131/0.0171 & 0.0161/0.0197 & 0.0165/0.0207 & 0.0154/0.0189 \\
\midrule
\multicolumn{10}{@{}l}{\textit{ChemBench}} \\
25 & \textbf{0.0460}/\textbf{0.0547} & 0.0505/0.0591 & 0.0570/0.0659 & 0.0561/0.0655 & 0.0470/0.0560 & 0.0732/0.0829 & 0.0653/0.0759 & 0.2182/0.2708 & 0.2754/0.3282 \\
50 & \textbf{0.0398}/\textbf{0.0478} & 0.0436/0.0518 & 0.0468/0.0557 & 0.0469/0.0559 & 0.0422/0.0506 & 0.0642/0.0738 & 0.0560/0.0670 & 0.1586/0.1993 & 0.1908/0.2440 \\
100 & \textbf{0.0329}/\textbf{0.0395} & 0.0370/0.0452 & 0.0411/0.0503 & 0.0407/0.0499 & 0.0378/0.0465 & 0.0600/0.0690 & 0.0453/0.0553 & 0.1442/0.1987 & 0.1184/0.1547 \\
200 & \textbf{0.0253}/\textbf{0.0309} & 0.0317/0.0394 & 0.0373/0.0462 & 0.0377/0.0471 & 0.0365/0.0445 & 0.0532/0.0623 & 0.0377/0.0461 & 0.0984/0.1424 & 0.0790/0.1028 \\
500 & \textbf{0.0168}/\textbf{0.0204} & 0.0238/0.0292 & 0.0342/0.0430 & 0.0342/0.0428 & 0.0352/0.0431 & 0.0424/0.0502 & 0.0267/0.0331 & 0.0490/0.0655 & 0.0449/0.0590 \\
\midrule
\multicolumn{10}{@{}l}{\textit{MATH}} \\
25 & 0.0497/0.0571 & 0.0529/0.0597 & 0.0558/0.0632 & 0.0614/0.0686 & \textbf{0.0436}/\textbf{0.0507} & 0.0694/0.0759 & 0.0902/0.1061 & 0.1946/0.2353 & 0.1991/0.2381 \\
50 & 0.0423/0.0496 & 0.0435/0.0502 & 0.0464/0.0532 & 0.0491/0.0556 & \textbf{0.0376}/\textbf{0.0442} & 0.0623/0.0679 & 0.0735/0.0866 & 0.1387/0.1756 & 0.1452/0.1781 \\
100 & 0.0367/0.0429 & 0.0388/0.0451 & 0.0390/0.0449 & 0.0416/0.0477 & \textbf{0.0352}/\textbf{0.0416} & 0.0560/0.0619 & 0.0591/0.0693 & 0.0945/0.1147 & 0.0953/0.1162 \\
200 & \textbf{0.0316}/\textbf{0.0364} & 0.0346/0.0408 & 0.0353/0.0413 & 0.0370/0.0428 & 0.0332/0.0394 & 0.0490/0.0546 & 0.0426/0.0511 & 0.0690/0.0838 & 0.0683/0.0836 \\
500 & \textbf{0.0255}/\textbf{0.0295} & 0.0289/0.0340 & 0.0306/0.0364 & 0.0319/0.0375 & 0.0305/0.0365 & 0.0429/0.0481 & 0.0305/0.0368 & 0.0426/0.0532 & 0.0430/0.0539 \\
\midrule
\multicolumn{10}{@{}l}{\textit{BBEH}} \\
25 & 0.0376/0.0559 & 0.0355/0.0525 & \textbf{0.0339}/\textbf{0.0510} & 0.0374/0.0556 & 0.0371/0.0552 & 0.0418/0.0610 & 0.0697/0.0952 & 0.1581/0.2340 & 0.1616/0.2622 \\
50 & 0.0328/\textbf{0.0478} & 0.0340/0.0502 & \textbf{0.0324}/0.0489 & 0.0351/0.0521 & 0.0358/0.0532 & 0.0385/0.0564 & 0.0608/0.0851 & 0.1248/0.1944 & 0.1361/0.2080 \\
100 & \textbf{0.0291}/\textbf{0.0420} & 0.0326/0.0479 & 0.0318/0.0478 & 0.0333/0.0498 & 0.0352/0.0522 & 0.0366/0.0535 & 0.0540/0.0773 & 0.1040/0.1607 & 0.0957/0.1434 \\
200 & \textbf{0.0259}/\textbf{0.0370} & 0.0302/0.0442 & 0.0314/0.0473 & 0.0324/0.0485 & 0.0342/0.0507 & 0.0337/0.0494 & 0.0489/0.0691 & 0.0697/0.1022 & 0.0663/0.0965 \\
500 & \textbf{0.0212}/\textbf{0.0306} & 0.0253/0.0366 & 0.0309/0.0466 & 0.0309/0.0464 & 0.0338/0.0496 & 0.0292/0.0425 & 0.0423/0.0605 & 0.0428/0.0631 & 0.0400/0.0571 \\
\midrule
\multicolumn{10}{@{}l}{\textit{BBH}} \\
25 & \textbf{0.0865}/\textbf{0.1156} & 0.0965/0.1305 & 0.0911/0.1240 & 0.1079/0.1426 & 0.1000/0.1334 & 0.0969/0.1281 & 0.1462/0.1792 & 0.2635/0.3268 & 0.3498/0.4104 \\
50 & \textbf{0.0756}/\textbf{0.0994} & 0.0940/0.1275 & 0.0857/0.1165 & 0.0984/0.1289 & 0.0987/0.1322 & 0.0874/0.1128 & 0.1287/0.1593 & 0.2446/0.3124 & 0.2407/0.3062 \\
100 & \textbf{0.0674}/\textbf{0.0885} & 0.0915/0.1244 & 0.0819/0.1115 & 0.0913/0.1192 & 0.0983/0.1318 & 0.0787/0.1005 & 0.1179/0.1455 & 0.1945/0.2544 & 0.1711/0.2173 \\
200 & \textbf{0.0592}/\textbf{0.0793} & 0.0882/0.1206 & 0.0806/0.1096 & 0.0881/0.1152 & 0.0975/0.1310 & 0.0704/0.0898 & 0.1053/0.1309 & 0.1325/0.1791 & 0.1225/0.1590 \\
500 & \textbf{0.0506}/\textbf{0.0687} & 0.0799/0.1112 & 0.0796/0.1078 & 0.0841/0.1108 & 0.0956/0.1283 & 0.0600/0.0766 & 0.0857/0.1094 & 0.0732/0.0959 & 0.0719/0.0935 \\
\midrule
\multicolumn{10}{@{}l}{\textit{MMLU-Pro}} \\
25 & \textbf{0.0432}/\textbf{0.0504} & 0.0515/0.0585 & 0.0533/0.0606 & 0.0500/0.0569 & 0.0447/0.0522 & 0.0637/0.0711 & 0.0693/0.0821 & 0.2728/0.3367 & 0.3137/0.3617 \\
50 & 0.0384/0.0455 & 0.0441/0.0508 & 0.0398/0.0465 & 0.0387/\textbf{0.0448} & \textbf{0.0371}/0.0449 & 0.0593/0.0662 & 0.0556/0.0654 & 0.2134/0.2671 & 0.2013/0.2456 \\
100 & 0.0356/0.0422 & 0.0396/0.0462 & 0.0345/0.0405 & \textbf{0.0332}/\textbf{0.0393} & 0.0351/0.0430 & 0.0536/0.0602 & 0.0476/0.0560 & 0.1466/0.1855 & 0.1441/0.1796 \\
200 & 0.0323/0.0384 & 0.0377/0.0444 & 0.0312/0.0368 & \textbf{0.0299}/\textbf{0.0358} & 0.0344/0.0420 & 0.0511/0.0571 & 0.0405/0.0483 & 0.1064/0.1363 & 0.1026/0.1280 \\
500 & \textbf{0.0264}/\textbf{0.0314} & 0.0326/0.0389 & 0.0283/0.0337 & 0.0273/0.0327 & 0.0333/0.0406 & 0.0457/0.0515 & 0.0327/0.0396 & 0.0623/0.0791 & 0.0632/0.0788 \\
\bottomrule
\end{tabular*}
\end{table}

\begin{table}[!htbp]
\centering
\caption{Repeated random splits. Differences and individual 95\% intervals in percentage points (baseline minus HOP-CAT).}
\label{tab:repeatedpaired}
\small
\setlength{\tabcolsep}{2pt}
\renewcommand{\arraystretch}{1.27}
\begin{tabular*}{\linewidth}{@{\extracolsep{\fill}}lccccc@{}}
\toprule
Baseline & 25 & 50 & 100 & 200 & 500 \\
\midrule
\multicolumn{6}{@{}l}{\textit{Profile MAE}} \\
ATLAS & $0.612$ & $0.781$ & $0.942$ & $1.075$ & $0.853$ \\
 & $[0.297, 0.940]$ & $[0.503, 1.070]$ & $[0.679, 1.209]$ & $[0.884, 1.286]$ & $[0.732, 0.976]$ \\
WILD & $0.630$ & $0.556$ & $0.764$ & $1.166$ & $1.821$ \\
 & $[0.362, 0.910]$ & $[0.324, 0.787]$ & $[0.522, 1.007]$ & $[0.961, 1.392]$ & $[1.613, 2.043]$ \\
WILD-Cost & $1.137$ & $0.881$ & $0.975$ & $1.352$ & $1.897$ \\
 & $[0.745, 1.572]$ & $[0.552, 1.228]$ & $[0.654, 1.315]$ & $[1.080, 1.650]$ & $[1.654, 2.146]$ \\
Fluid & $0.430$ & $0.778$ & $1.217$ & $1.749$ & $2.463$ \\
 & $[0.182, 0.672]$ & $[0.516, 1.045]$ & $[0.936, 1.516]$ & $[1.486, 2.039]$ & $[2.205, 2.731]$ \\
Anchor Points & $1.577$ & $1.651$ & $1.658$ & $1.704$ & $1.363$ \\
 & $[1.120, 2.086]$ & $[1.168, 2.169]$ & $[1.169, 2.191]$ & $[1.288, 2.136]$ & $[1.103, 1.648]$ \\
tinyBenchmarks & $3.914$ & $3.102$ & $2.541$ & $2.092$ & $1.373$ \\
 & $[3.565, 4.274]$ & $[2.746, 3.438]$ & $[2.287, 2.806]$ & $[1.841, 2.370]$ & $[1.154, 1.609]$ \\
Random & $16.028$ & $12.064$ & $8.691$ & $5.405$ & $2.247$ \\
 & $[15.216, 16.734]$ & $[11.532, 12.524]$ & $[8.277, 9.087]$ & $[5.085, 5.682]$ & $[2.031, 2.452]$ \\
Stratified & $19.051$ & $12.470$ & $7.620$ & $4.804$ & $2.115$ \\
 & $[18.149, 19.877]$ & $[11.898, 12.986]$ & $[7.219, 8.015]$ & $[4.547, 5.046]$ & $[1.878, 2.357]$ \\
\midrule
\multicolumn{6}{@{}l}{\textit{Profile RMSE}} \\
ATLAS & $0.698$ & $1.011$ & $1.280$ & $1.489$ & $1.192$ \\
 & $[0.337, 1.076]$ & $[0.677, 1.342]$ & $[0.985, 1.595]$ & $[1.274, 1.730]$ & $[0.997, 1.389]$ \\
WILD & $0.729$ & $0.759$ & $1.038$ & $1.533$ & $2.349$ \\
 & $[0.412, 1.061]$ & $[0.474, 1.037]$ & $[0.739, 1.330]$ & $[1.271, 1.812]$ & $[2.071, 2.640]$ \\
WILD-Cost & $1.275$ & $1.050$ & $1.225$ & $1.702$ & $2.394$ \\
 & $[0.869, 1.721]$ & $[0.694, 1.420]$ & $[0.882, 1.590]$ & $[1.395, 2.026]$ & $[2.092, 2.704]$ \\
Fluid & $0.544$ & $1.071$ & $1.645$ & $2.265$ & $3.125$ \\
 & $[0.246, 0.839]$ & $[0.761, 1.399]$ & $[1.322, 1.975]$ & $[1.975, 2.586]$ & $[2.818, 3.431]$ \\
Anchor Points & $1.653$ & $1.750$ & $1.812$ & $1.878$ & $1.531$ \\
 & $[1.190, 2.162]$ & $[1.259, 2.278]$ & $[1.322, 2.344]$ & $[1.453, 2.342]$ & $[1.265, 1.823]$ \\
tinyBenchmarks & $4.497$ & $3.678$ & $3.072$ & $2.593$ & $1.749$ \\
 & $[4.076, 4.930]$ & $[3.260, 4.087]$ & $[2.751, 3.404]$ & $[2.268, 2.942]$ & $[1.451, 2.058]$ \\
Random & $20.174$ & $15.806$ & $11.819$ & $7.524$ & $3.055$ \\
 & $[19.281, 20.980]$ & $[15.177, 16.367]$ & $[11.287, 12.298]$ & $[7.055, 7.932]$ & $[2.786, 3.314]$ \\
Stratified & $23.208$ & $16.131$ & $9.987$ & $6.298$ & $2.785$ \\
 & $[22.213, 24.109]$ & $[15.454, 16.733]$ & $[9.487, 10.466]$ & $[5.969, 6.597]$ & $[2.500, 3.059]$ \\
\bottomrule
\end{tabular*}
\end{table}

\begin{table}[!htbp]
\centering
\caption{Family holdouts. Profile MAE/RMSE. Bold indicates the unrounded minimum of each metric within a row.}
\label{tab:family}
\footnotesize
\setlength{\tabcolsep}{1pt}
\renewcommand{\arraystretch}{1.4}
\begin{tabular*}{\linewidth}{@{\extracolsep{\fill}}rrrrrrrrrr@{}}
\toprule
$B$ & HOP-CAT & ATLAS & WILD & WILD-Cost & Fluid & \shortstack{Anchor\\Points} & \shortstack{tiny-\\Benchmarks} & Random & Stratified \\
\midrule
\multicolumn{10}{@{}l}{\textit{Finance}} \\
25 & \textbf{0.0636}/\textbf{0.0774} & 0.0812/0.0969 & 0.0809/0.0979 & 0.0846/0.0999 & 0.0848/0.1022 & 0.0812/0.0958 & 0.1129/0.1314 & 0.1758/0.2135 & 0.1622/0.1940 \\
50 & \textbf{0.0526}/\textbf{0.0625} & 0.0753/0.0910 & 0.0710/0.0846 & 0.0702/0.0839 & 0.0821/0.0998 & 0.0721/0.0851 & 0.0943/0.1118 & 0.1217/0.1496 & 0.1174/0.1409 \\
100 & \textbf{0.0447}/\textbf{0.0535} & 0.0657/0.0809 & 0.0658/0.0779 & 0.0641/0.0771 & 0.0799/0.0972 & 0.0629/0.0735 & 0.0795/0.0941 & 0.0813/0.1011 & 0.0785/0.0958 \\
200 & \textbf{0.0309}/\textbf{0.0378} & 0.0494/0.0633 & 0.0617/0.0726 & 0.0612/0.0728 & 0.0782/0.0943 & 0.0496/0.0589 & 0.0580/0.0696 & 0.0518/0.0647 & 0.0531/0.0652 \\
500 & \textbf{0.0109}/\textbf{0.0141} & 0.0138/0.0177 & 0.0586/0.0691 & 0.0586/0.0691 & 0.0770/0.0907 & 0.0128/0.0165 & 0.0162/0.0204 & 0.0160/0.0199 & 0.0156/0.0191 \\
\midrule
\multicolumn{10}{@{}l}{\textit{ChemBench}} \\
25 & \textbf{0.0432}/\textbf{0.0521} & 0.0474/0.0565 & 0.0528/0.0619 & 0.0551/0.0648 & 0.0457/0.0543 & 0.0724/0.0814 & 0.0670/0.0765 & 0.2135/0.2653 & 0.2639/0.3169 \\
50 & \textbf{0.0369}/\textbf{0.0446} & 0.0400/0.0484 & 0.0429/0.0519 & 0.0462/0.0552 & 0.0391/0.0479 & 0.0649/0.0745 & 0.0597/0.0692 & 0.1574/0.1980 & 0.1870/0.2403 \\
100 & \textbf{0.0322}/\textbf{0.0390} & 0.0360/0.0442 & 0.0390/0.0482 & 0.0392/0.0481 & 0.0364/0.0450 & 0.0581/0.0676 & 0.0453/0.0543 & 0.1445/0.1980 & 0.1192/0.1553 \\
200 & \textbf{0.0258}/\textbf{0.0313} & 0.0313/0.0388 & 0.0357/0.0447 & 0.0362/0.0449 & 0.0352/0.0438 & 0.0517/0.0607 & 0.0359/0.0443 & 0.0960/0.1393 & 0.0784/0.1027 \\
500 & \textbf{0.0173}/\textbf{0.0210} & 0.0234/0.0293 & 0.0335/0.0422 & 0.0335/0.0419 & 0.0346/0.0425 & 0.0426/0.0508 & 0.0264/0.0318 & 0.0472/0.0630 & 0.0435/0.0566 \\
\midrule
\multicolumn{10}{@{}l}{\textit{MATH}} \\
25 & 0.0527/0.0603 & 0.0559/0.0622 & 0.0575/0.0640 & 0.0658/0.0725 & \textbf{0.0517}/\textbf{0.0585} & 0.0708/0.0769 & 0.0862/0.1005 & 0.1909/0.2319 & 0.1967/0.2348 \\
50 & 0.0434/0.0506 & 0.0471/0.0531 & 0.0448/0.0509 & 0.0521/0.0585 & \textbf{0.0390}/\textbf{0.0453} & 0.0668/0.0725 & 0.0718/0.0843 & 0.1361/0.1709 & 0.1452/0.1771 \\
100 & 0.0377/0.0440 & 0.0397/0.0453 & 0.0365/0.0426 & 0.0390/0.0452 & \textbf{0.0320}/\textbf{0.0379} & 0.0589/0.0641 & 0.0604/0.0698 & 0.0913/0.1113 & 0.0924/0.1123 \\
200 & 0.0320/0.0375 & 0.0345/0.0398 & 0.0316/0.0372 & 0.0329/0.0387 & \textbf{0.0283}/\textbf{0.0338} & 0.0536/0.0583 & 0.0412/0.0479 & 0.0676/0.0824 & 0.0675/0.0828 \\
500 & 0.0259/0.0305 & 0.0272/0.0315 & 0.0270/0.0321 & 0.0275/0.0328 & \textbf{0.0245}/\textbf{0.0301} & 0.0457/0.0501 & 0.0277/0.0332 & 0.0416/0.0519 & 0.0420/0.0528 \\
\midrule
\multicolumn{10}{@{}l}{\textit{BBEH}} \\
25 & 0.0388/0.0578 & \textbf{0.0351}/\textbf{0.0518} & 0.0358/0.0541 & 0.0361/0.0541 & 0.0375/0.0560 & 0.0398/0.0593 & 0.0615/0.0853 & 0.1484/0.2235 & 0.1522/0.2524 \\
50 & \textbf{0.0325}/\textbf{0.0473} & 0.0336/0.0497 & 0.0334/0.0502 & 0.0334/0.0499 & 0.0357/0.0532 & 0.0383/0.0566 & 0.0549/0.0771 & 0.1211/0.1921 & 0.1247/0.1944 \\
100 & \textbf{0.0294}/\textbf{0.0423} & 0.0317/0.0464 & 0.0318/0.0479 & 0.0319/0.0478 & 0.0346/0.0514 & 0.0373/0.0550 & 0.0517/0.0727 & 0.1003/0.1575 & 0.0889/0.1346 \\
200 & \textbf{0.0258}/\textbf{0.0370} & 0.0293/0.0426 & 0.0309/0.0464 & 0.0306/0.0458 & 0.0342/0.0505 & 0.0341/0.0500 & 0.0425/0.0610 & 0.0666/0.0981 & 0.0638/0.0936 \\
500 & \textbf{0.0217}/\textbf{0.0312} & 0.0247/0.0359 & 0.0303/0.0453 & 0.0301/0.0447 & 0.0338/0.0495 & 0.0289/0.0419 & 0.0368/0.0525 & 0.0403/0.0604 & 0.0389/0.0562 \\
\midrule
\multicolumn{10}{@{}l}{\textit{BBH}} \\
25 & \textbf{0.0896}/\textbf{0.1191} & 0.1014/0.1364 & 0.0971/0.1316 & 0.1028/0.1340 & 0.1038/0.1378 & 0.1012/0.1343 & 0.1390/0.1725 & 0.2609/0.3248 & 0.3488/0.4081 \\
50 & \textbf{0.0776}/\textbf{0.1018} & 0.0987/0.1334 & 0.0900/0.1216 & 0.0950/0.1245 & 0.1026/0.1366 & 0.0896/0.1161 & 0.1258/0.1568 & 0.2422/0.3105 & 0.2409/0.3057 \\
100 & \textbf{0.0688}/\textbf{0.0911} & 0.0954/0.1297 & 0.0857/0.1157 & 0.0905/0.1196 & 0.1011/0.1354 & 0.0814/0.1047 & 0.1160/0.1446 & 0.1952/0.2549 & 0.1717/0.2191 \\
200 & \textbf{0.0608}/\textbf{0.0818} & 0.0916/0.1250 & 0.0840/0.1130 & 0.0860/0.1148 & 0.0998/0.1339 & 0.0745/0.0951 & 0.1038/0.1311 & 0.1312/0.1766 & 0.1245/0.1629 \\
500 & \textbf{0.0521}/\textbf{0.0710} & 0.0826/0.1148 & 0.0822/0.1106 & 0.0836/0.1120 & 0.0974/0.1304 & 0.0623/0.0794 & 0.0876/0.1110 & 0.0731/0.0957 & 0.0713/0.0928 \\
\midrule
\multicolumn{10}{@{}l}{\textit{MMLU-Pro}} \\
25 & 0.0474/0.0559 & 0.0509/0.0580 & 0.0589/0.0667 & 0.0556/0.0622 & \textbf{0.0464}/\textbf{0.0542} & 0.0698/0.0765 & 0.0741/0.0851 & 0.2738/0.3363 & 0.3127/0.3610 \\
50 & \textbf{0.0395}/\textbf{0.0472} & 0.0441/0.0513 & 0.0459/0.0526 & 0.0459/0.0521 & 0.0400/0.0473 & 0.0616/0.0683 & 0.0567/0.0664 & 0.2152/0.2701 & 0.2060/0.2494 \\
100 & \textbf{0.0346}/\textbf{0.0414} & 0.0399/0.0470 & 0.0371/0.0435 & 0.0376/0.0438 & 0.0361/0.0434 & 0.0565/0.0627 & 0.0485/0.0573 & 0.1439/0.1814 & 0.1458/0.1822 \\
200 & \textbf{0.0311}/\textbf{0.0375} & 0.0363/0.0433 & 0.0326/0.0386 & 0.0323/0.0385 & 0.0344/0.0417 & 0.0520/0.0581 & 0.0399/0.0481 & 0.1080/0.1383 & 0.1024/0.1278 \\
500 & \textbf{0.0260}/\textbf{0.0315} & 0.0320/0.0386 & 0.0287/0.0343 & 0.0288/0.0346 & 0.0321/0.0396 & 0.0495/0.0553 & 0.0349/0.0425 & 0.0619/0.0786 & 0.0629/0.0788 \\
\bottomrule
\end{tabular*}
\end{table}

\begin{table}[!htbp]
\centering
\caption{Family holdouts. Differences and individual 95\% intervals in percentage points (baseline minus HOP-CAT).}
\label{tab:familypaired}
\small
\setlength{\tabcolsep}{2pt}
\renewcommand{\arraystretch}{1.27}
\begin{tabular*}{\linewidth}{@{\extracolsep{\fill}}lccccc@{}}
\toprule
Baseline & 25 & 50 & 100 & 200 & 500 \\
\midrule
\multicolumn{6}{@{}l}{\textit{Profile MAE}} \\
ATLAS & $0.610$ & $0.940$ & $1.017$ & $1.104$ & $0.831$ \\
 & $[0.297, 0.929]$ & $[0.626, 1.246]$ & $[0.761, 1.287]$ & $[0.887, 1.342]$ & $[0.684, 0.993]$ \\
WILD & $0.795$ & $0.759$ & $0.810$ & $1.169$ & $1.774$ \\
 & $[0.525, 1.073]$ & $[0.500, 1.013]$ & $[0.595, 1.034]$ & $[0.934, 1.409]$ & $[1.531, 2.030]$ \\
WILD-Cost & $1.076$ & $1.005$ & $0.916$ & $1.214$ & $1.805$ \\
 & $[0.763, 1.393]$ & $[0.725, 1.285]$ & $[0.700, 1.146]$ & $[0.980, 1.456]$ & $[1.564, 2.075]$ \\
Fluid & $0.578$ & $0.935$ & $1.212$ & $1.731$ & $2.427$ \\
 & $[0.319, 0.818]$ & $[0.667, 1.203]$ & $[0.942, 1.492]$ & $[1.449, 2.029]$ & $[2.145, 2.736]$ \\
Anchor Points & $1.666$ & $1.846$ & $1.796$ & $1.821$ & $1.465$ \\
 & $[1.236, 2.105]$ & $[1.423, 2.276]$ & $[1.412, 2.187]$ & $[1.465, 2.174]$ & $[1.195, 1.740]$ \\
tinyBenchmarks & $3.423$ & $3.010$ & $2.569$ & $1.916$ & $1.266$ \\
 & $[3.067, 3.781]$ & $[2.729, 3.308]$ & $[2.297, 2.875]$ & $[1.708, 2.118]$ & $[1.104, 1.429]$ \\
Random & $15.465$ & $11.854$ & $8.484$ & $5.248$ & $2.104$ \\
 & $[14.470, 16.377]$ & $[11.309, 12.415]$ & $[7.978, 8.991]$ & $[4.907, 5.586]$ & $[1.884, 2.325]$ \\
Stratified & $18.354$ & $12.313$ & $7.486$ & $4.723$ & $2.009$ \\
 & $[17.336, 19.332]$ & $[11.695, 12.913]$ & $[7.039, 7.921]$ & $[4.393, 5.047]$ & $[1.804, 2.208]$ \\
\midrule
\multicolumn{6}{@{}l}{\textit{Profile RMSE}} \\
ATLAS & $0.654$ & $1.215$ & $1.372$ & $1.500$ & $1.144$ \\
 & $[0.278, 1.032]$ & $[0.822, 1.617]$ & $[1.010, 1.758]$ & $[1.172, 1.860]$ & $[0.904, 1.408]$ \\
WILD & $0.892$ & $0.962$ & $1.076$ & $1.494$ & $2.239$ \\
 & $[0.557, 1.240]$ & $[0.629, 1.290]$ & $[0.806, 1.360]$ & $[1.188, 1.811]$ & $[1.920, 2.582]$ \\
WILD-Cost & $1.082$ & $1.170$ & $1.172$ & $1.544$ & $2.266$ \\
 & $[0.740, 1.442]$ & $[0.853, 1.493]$ & $[0.901, 1.464]$ & $[1.237, 1.860]$ & $[1.953, 2.597]$ \\
Fluid & $0.672$ & $1.269$ & $1.650$ & $2.254$ & $3.060$ \\
 & $[0.355, 0.985]$ & $[0.904, 1.626]$ & $[1.301, 2.004]$ & $[1.895, 2.643]$ & $[2.701, 3.445]$ \\
Anchor Points & $1.693$ & $1.986$ & $1.938$ & $1.974$ & $1.581$ \\
 & $[1.271, 2.132]$ & $[1.558, 2.422]$ & $[1.558, 2.329]$ & $[1.615, 2.336]$ & $[1.315, 1.854]$ \\
tinyBenchmarks & $3.812$ & $3.527$ & $3.024$ & $2.319$ & $1.537$ \\
 & $[3.399, 4.227]$ & $[3.176, 3.887]$ & $[2.710, 3.371]$ & $[2.056, 2.581]$ & $[1.334, 1.750]$ \\
Random & $19.543$ & $15.621$ & $11.547$ & $7.275$ & $2.838$ \\
 & $[18.511, 20.505]$ & $[14.965, 16.255]$ & $[10.893, 12.174]$ & $[6.799, 7.753]$ & $[2.552, 3.123]$ \\
Stratified & $22.407$ & $15.899$ & $9.801$ & $6.202$ & $2.617$ \\
 & $[21.342, 23.503]$ & $[15.166, 16.628]$ & $[9.237, 10.350]$ & $[5.815, 6.596]$ & $[2.348, 2.883]$ \\
\bottomrule
\end{tabular*}
\end{table}

\subsection{Effect of Replacing Predictions on Administered Items}
\label{app:score-change}
We compare the two scoring procedures on the same HOP-CAT runs from
the primary split, holding calibration, item selection, and posterior
updates fixed. Table~\ref{tab:scoring} reports the difference in macro
error between the observed-plus-imputed estimator
(Equation~\eqref{eq:app-observed}) and the plug-in estimator
$\mu_k(\widehat x_{m,B})$. Positive differences indicate higher error
with observed-plus-imputed scoring.

Using observed responses slightly increases both Profile MAE and Profile
RMSE at $B=25,50,100$ and lowers both at $B=200,500$. At $B\le100$,
the intervals for the difference in Profile MAE include zero. For Profile
RMSE, the intervals lie above zero at $B=25,50$ and include zero at
$B=100$. At $B=200,500$, the intervals for both differences lie below
zero. For each metric, HOP-CAT achieves the lowest error among the nine
methods in 21 of 30 benchmark--budget combinations with plug-in scoring
and 22 with observed-plus-imputed scoring.

\begingroup
\setlength{\intextsep}{5pt}
\begin{table}[!htbp]
\centering
\caption{Macro Profile MAE and RMSE on identical adaptive paths. $\Delta$ is observed-plus-imputed minus plug-in.}
\label{tab:scoring}
\small
\setlength{\tabcolsep}{2pt}
\renewcommand{\arraystretch}{1}
\begin{tabular*}{\linewidth}{@{\extracolsep{\fill}}lrrrrc@{}}
\toprule
Metric & $B$ & Plug-in & Observed + imputed & $\Delta$ & 95\% interval for $\Delta$ \\
\midrule
MAE & 25 & 0.05306 & 0.05333 & $+0.000274$ & $[-0.0000004, 0.0005696]$ \\
 & 50 & 0.04612 & 0.04641 & $+0.000289$ & $[-0.0000468, 0.0006288]$ \\
 & 100 & 0.04006 & 0.04041 & $+0.000344$ & $[-0.0000335, 0.0007524]$ \\
 & 200 & 0.03441 & 0.03408 & $-0.000327$ & $[-0.0006576, -0.0000212]$ \\
 & 500 & 0.02815 & 0.02630 & $-0.001853$ & $[-0.0024503, -0.0012271]$ \\
\midrule
RMSE & 25 & 0.06619 & 0.06663 & $+0.000440$ & $[0.0001813, 0.0006876]$ \\
 & 50 & 0.05781 & 0.05826 & $+0.000451$ & $[0.0001070, 0.0007778]$ \\
 & 100 & 0.05053 & 0.05088 & $+0.000346$ & $[-0.0000712, 0.0007780]$ \\
 & 200 & 0.04309 & 0.04248 & $-0.000617$ & $[-0.0009879, -0.0002628]$ \\
 & 500 & 0.03552 & 0.03328 & $-0.002238$ & $[-0.0029925, -0.0014228]$ \\
\bottomrule
\end{tabular*}
\end{table}

\endgroup

\subsection{Observed-Plus-Imputed Scores for WILD, WILD-Cost, and Fluid}
\label{app:rescore}
Because WILD, WILD-Cost, and Fluid score administered items by their
predicted probabilities rather than the observed responses, we examine how
much of HOP-CAT's advantage over them remains when all four methods use
observed-plus-imputed scoring (Equation~\eqref{eq:app-observed}). For
these three baselines, the saved runs from the primary split lack the
item-selection histories required for rescoring. We therefore use the five
repeated random splits and the five family holdouts in
Section~\ref{app:splits}.

Keeping each fit and
item selection fixed, we add the correction
$N_k^{-1}\sum_{i\in D_k\cap\mathcal S_{m,B}}(Y_{m,i}-p_{B,i})$ to each
method's saved domain prediction, where
$p_{B,i}$ is the method's predicted probability for the item at its final
fitted ability. We read the final ability and selected items from all 41,040
saved runs. Because the corresponding split-specific item parameters
reproduce the original domain means to within $3\times10^{-15}$,
Table~\ref{tab:rescored} uses these quantities directly.

Rescoring narrowed the gap at larger budgets. For example, on the
repeated random splits at $B=500$, the difference in macro Profile RMSE
between WILD and HOP-CAT fell from 2.349 to 0.876 percentage points
(Tables~\ref{tab:repeatedpaired} and~\ref{tab:rescored}). All 60
individual intervals for the rescored baseline minus HOP-CAT differences
lie above zero. After rescoring the three baselines, HOP-CAT has the
lowest Profile MAE and Profile RMSE in 21 of 30 benchmark--budget
combinations for each metric on the random splits. On the family
holdouts, the corresponding counts are 23 and 22.

\begin{table}[!htbp]
\centering
\caption{Rescoring from saved states. Macro error differences and individual 95\% intervals in percentage points (rescored baseline minus HOP-CAT).}
\label{tab:rescored}
\footnotesize
\setlength{\tabcolsep}{2pt}
\renewcommand{\arraystretch}{1}
\begin{tabular*}{\linewidth}{@{\extracolsep{\fill}}lccccc@{}}
\toprule
Baseline & 25 & 50 & 100 & 200 & 500 \\
\midrule
\multicolumn{6}{@{}l}{\textit{Repeated random splits, Profile MAE}} \\
WILD & 0.594 & 0.452 & 0.540 & 0.677 & 0.609 \\
 & $[0.325, 0.872]$ & $[0.224, 0.679]$ & $[0.317, 0.763]$ & $[0.501, 0.858]$ & $[0.477, 0.735]$ \\
WILD-Cost & 1.108 & 0.793 & 0.778 & 0.890 & 0.689 \\
 & $[0.722, 1.536]$ & $[0.471, 1.134]$ & $[0.475, 1.098]$ & $[0.658, 1.134]$ & $[0.530, 0.844]$ \\
Fluid & 0.358 & 0.615 & 0.873 & 1.056 & 0.872 \\
 & $[0.116, 0.592]$ & $[0.361, 0.869]$ & $[0.618, 1.148]$ & $[0.840, 1.288]$ & $[0.708, 1.037]$ \\
\midrule
\multicolumn{6}{@{}l}{\textit{Repeated random splits, Profile RMSE}} \\
WILD & 0.680 & 0.627 & 0.757 & 0.943 & 0.876 \\
 & $[0.373, 0.999]$ & $[0.347, 0.908]$ & $[0.480, 1.034]$ & $[0.718, 1.168]$ & $[0.691, 1.059]$ \\
WILD-Cost & 1.241 & 0.942 & 0.997 & 1.184 & 0.955 \\
 & $[0.837, 1.684]$ & $[0.595, 1.299]$ & $[0.650, 1.355]$ & $[0.920, 1.468]$ & $[0.752, 1.151]$ \\
Fluid & 0.458 & 0.890 & 1.269 & 1.509 & 1.238 \\
 & $[0.166, 0.743]$ & $[0.578, 1.197]$ & $[0.975, 1.570]$ & $[1.270, 1.773]$ & $[1.024, 1.452]$ \\
\midrule
\multicolumn{6}{@{}l}{\textit{Family holdouts, Profile MAE}} \\
WILD & 0.757 & 0.648 & 0.577 & 0.673 & 0.563 \\
 & $[0.484, 1.032]$ & $[0.399, 0.899]$ & $[0.371, 0.785]$ & $[0.484, 0.864]$ & $[0.419, 0.714]$ \\
WILD-Cost & 1.053 & 0.929 & 0.732 & 0.768 & 0.594 \\
 & $[0.749, 1.375]$ & $[0.664, 1.201]$ & $[0.529, 0.943]$ & $[0.579, 0.966]$ & $[0.444, 0.755]$ \\
Fluid & 0.492 & 0.757 & 0.857 & 1.038 & 0.785 \\
 & $[0.250, 0.732]$ & $[0.493, 1.010]$ & $[0.615, 1.107]$ & $[0.819, 1.267]$ & $[0.634, 0.944]$ \\
\midrule
\multicolumn{6}{@{}l}{\textit{Family holdouts, Profile RMSE}} \\
WILD & 0.844 & 0.832 & 0.798 & 0.895 & 0.763 \\
 & $[0.503, 1.186]$ & $[0.514, 1.149]$ & $[0.533, 1.065]$ & $[0.646, 1.159]$ & $[0.554, 0.986]$ \\
WILD-Cost & 1.051 & 1.078 & 0.951 & 1.038 & 0.810 \\
 & $[0.712, 1.406]$ & $[0.768, 1.394]$ & $[0.689, 1.230]$ & $[0.775, 1.314]$ & $[0.584, 1.043]$ \\
Fluid & 0.584 & 1.081 & 1.256 & 1.494 & 1.134 \\
 & $[0.266, 0.894]$ & $[0.737, 1.427]$ & $[0.932, 1.597]$ & $[1.184, 1.818]$ & $[0.919, 1.359]$ \\
\bottomrule
\end{tabular*}
\end{table}

\paragraph{Reconstruction check.}
For a numerical check only, we reconstruct the final ability estimates
by least squares from the saved domain means. The per-run maximum absolute domain residual is below
$2.18\times10^{-8}$ for Fluid, whereas across the 27,360 WILD and WILD-Cost
runs its median is about 0.00033 and it exceeds 0.002 in 1,560 runs.
Although the two procedures differ by up to 0.01463 in a single corrected
domain score, they differ by less than 0.000014 in every macro contrast and
give the same counts of minima.

\subsection{Stratification with a Matched Estimator}
\label{app:allocation}
To isolate the contribution of item selection, we compare HOP-CAT's
adaptive rule with proportional and equal-allocation stratified sampling.
All three designs use the same HOP-CAT calibration, joint MAP estimation,
and observed-plus-imputed scoring procedure. Proportional allocation follows Section~\ref{app:baselines},
whereas equal allocation starts with $\lfloor B/K\rfloor$ items per domain and
assigns the remainder to randomly chosen distinct domains. Both stratified
designs cap allocations at domain sizes and redistribute the excess slots to
the domains with the largest remaining shortfalls. We draw items without
replacement within each domain and average the errors over seeds 0, 1,
and 2.

\begin{table}[!htbp]
\centering
\caption{Matched allocation. Intervals are for the absolute-scale difference in mean error (stratified design minus HOP-CAT).}
\label{tab:allocation}
\footnotesize
\setlength{\tabcolsep}{2pt}
\renewcommand{\arraystretch}{1.22}
\begin{tabular*}{\linewidth}{@{\extracolsep{\fill}}lrrrrcrrc@{}}
\toprule
 &  &  & \multicolumn{3}{c}{Proportional} & \multicolumn{3}{c}{Equal} \\
\cmidrule(lr){4-6}\cmidrule(lr){7-9}
Metric & $B$ & HOP-CAT & Error & Excess (\%) & 95\% interval & Error & Excess (\%) & 95\% interval \\
\midrule
MAE & 25 & 0.05333 & 0.06790 & 27.3 & $[0.01197, 0.01700]$ & 0.06905 & 29.5 & $[0.00997, 0.02127]$ \\
 & 50 & 0.04641 & 0.05743 & 23.8 & $[0.00812, 0.01396]$ & 0.05615 & 21.0 & $[0.00664, 0.01265]$ \\
 & 100 & 0.04041 & 0.04957 & 22.7 & $[0.00590, 0.01212]$ & 0.04767 & 18.0 & $[0.00511, 0.00929]$ \\
 & 200 & 0.03408 & 0.04049 & 18.8 & $[0.00295, 0.00953]$ & 0.04059 & 19.1 & $[0.00425, 0.00857]$ \\
 & 500 & 0.02630 & 0.02923 & 11.2 & $[0.00008, 0.00556]$ & 0.02627 & -0.1 & $[-0.00241, 0.00196]$ \\
\midrule
RMSE & 25 & 0.06663 & 0.08404 & 26.1 & $[0.01460, 0.01972]$ & 0.08459 & 27.0 & $[0.01141, 0.02452]$ \\
 & 50 & 0.05826 & 0.07173 & 23.1 & $[0.00992, 0.01710]$ & 0.07058 & 21.1 & $[0.00904, 0.01542]$ \\
 & 100 & 0.05088 & 0.06215 & 22.2 & $[0.00733, 0.01509]$ & 0.06027 & 18.5 & $[0.00717, 0.01136]$ \\
 & 200 & 0.04248 & 0.05111 & 20.3 & $[0.00451, 0.01222]$ & 0.05102 & 20.1 & $[0.00569, 0.01105]$ \\
 & 500 & 0.03328 & 0.03714 & 11.6 & $[0.00033, 0.00715]$ & 0.03398 & 2.1 & $[-0.00227, 0.00312]$ \\
\bottomrule
\end{tabular*}
\end{table}

Table~\ref{tab:allocation} reports the excess error of each stratified
design, defined as
$100(L_{\mathrm{strat}}-L_{\mathrm{HOP}})/L_{\mathrm{HOP}}$ for macro error $L$.
The paired intervals refer to the difference $L_{\mathrm{strat}}-L_{\mathrm{HOP}}$
in accuracy units. In increasing budget order, proportional allocation increases Profile MAE by
27.3\%, 23.8\%, 22.7\%, 18.8\%, and 11.2\% and Profile RMSE by
26.1\%, 23.1\%, 22.2\%, 20.3\%, and 11.6\%. For proportional allocation, all ten paired intervals exclude zero. For equal allocation at $B=500$, the
estimated excess is $-0.1$\% for MAE and 2.1\% for RMSE, with both intervals
including zero.

\subsection{Number of Reference Models}
\label{app:reference-size}
We vary the number of reference models used to calibrate HOP-CAT while
keeping the 15 target models and all baseline calibrations fixed.
For each reference set size below 50, we draw five subsets without
replacement from the original 50 reference models, refit HOP-CAT on
each subset, and average the errors over draws (Table~\ref{tab:size}).
The 50-model column reports a separate refit on the full reference set.
Its errors differ from the primary results by less than 0.0003.
For each metric and budget, we identify the best baseline by its mean
error across the six benchmarks.

\begin{table}[!htbp]
\centering
\caption{Macro Profile MAE and RMSE of HOP-CAT by number of reference models; reduced numbers average five random subsets. The 50-model column refits the calibration inside the sensitivity runs and differs from the primary result by less than 0.0003. The last three columns give the lowest-error baseline at each budget, its error, and Stratified, all on the primary split with 50 reference models; Stratified uses no reference models.}
\label{tab:size}
\footnotesize
\setlength{\tabcolsep}{2pt}
\renewcommand{\arraystretch}{1}
\begin{tabular*}{\linewidth}{@{\extracolsep{\fill}}lrrrrrrlrr@{}}
\toprule
Metric & $B$ & 10 & 20 & 30 & 40 & 50 & Best baseline & Error & Stratified \\
\midrule
MAE & 25 & 0.06944 & 0.06125 & 0.05853 & 0.05608 & 0.05354 & WILD & 0.05801 & 0.24788 \\
 & 50 & 0.06173 & 0.05394 & 0.05060 & 0.04827 & 0.04639 & WILD-Cost & 0.05113 & 0.17710 \\
 & 100 & 0.05625 & 0.04751 & 0.04410 & 0.04145 & 0.04040 & WILD-Cost & 0.04629 & 0.11687 \\
 & 200 & 0.05106 & 0.04104 & 0.03704 & 0.03479 & 0.03405 & ATLAS & 0.04378 & 0.08240 \\
 & 500 & 0.04013 & 0.03154 & 0.02825 & 0.02641 & 0.02625 & ATLAS & 0.03344 & 0.04675 \\
\midrule
RMSE & 25 & 0.08517 & 0.07656 & 0.07367 & 0.07026 & 0.06679 & WILD & 0.07298 & 0.30526 \\
 & 50 & 0.07599 & 0.06698 & 0.06343 & 0.06005 & 0.05821 & WILD-Cost & 0.06461 & 0.22683 \\
 & 100 & 0.06939 & 0.05916 & 0.05529 & 0.05178 & 0.05094 & WILD-Cost & 0.05942 & 0.14944 \\
 & 200 & 0.06294 & 0.05134 & 0.04669 & 0.04341 & 0.04248 & WILD & 0.05699 & 0.10623 \\
 & 500 & 0.05020 & 0.03984 & 0.03603 & 0.03341 & 0.03319 & ATLAS & 0.04373 & 0.06007 \\
\bottomrule
\end{tabular*}
\end{table}

With 20 reference models, HOP-CAT's macro RMSE is already slightly below that
of the best baseline at $B=100$ (0.05916 vs.\ 0.05942) and clearly below it at
$B=200,500$, but it remains higher at $B=25,50$. Its macro MAE is lower only
at $B=200,500$. These results depend on the reference models and budget
and do not identify a generally sufficient number of reference models. With
ten reference models, both errors exceed those of the best baseline at every
budget, although the paired advantage over stratified sampling remains
positive through $B=200$ (Table~\ref{tab:sizeci}). At $B=500$, both
intervals include zero.

\begin{table}[!htbp]
\centering
\caption{Individual 95\% intervals for stratified sampling minus HOP-CAT with ten reference models.}
\label{tab:sizeci}
\footnotesize
\setlength{\tabcolsep}{2pt}
\renewcommand{\arraystretch}{1}
\begin{tabular*}{\linewidth}{@{\extracolsep{\fill}}lccccc@{}}
\toprule
Metric & 25 & 50 & 100 & 200 & 500 \\
MAE & $[0.1593, 0.1963]$ & $[0.1009, 0.1286]$ & $[0.0472, 0.0733]$ & $[0.0205, 0.0414]$ & $[-0.0028, 0.0153]$ \\
RMSE & $[0.2005, 0.2383]$ & $[0.1332, 0.1664]$ & $[0.0640, 0.0954]$ & $[0.0305, 0.0553]$ & $[-0.0010, 0.0200]$ \\
\bottomrule
\end{tabular*}
\end{table}

\subsection{Calibration Uncertainty and Interval Coverage}
\label{app:bootstrap-calibration}
\paragraph{Sensitivity to reference-model resampling.}
We resample reference models to assess sensitivity to calibration.
The paired comparisons in Section~\ref{app:intervals} resample target
models to quantify uncertainty in differences between methods.
Here we draw 100 bootstrap samples of 50 reference models with replacement,
refitting the calibration for each draw and using the same 15 target models. The adaptive
design repeats item selection under each refitted calibration, whereas the
fixed design reuses the original target-specific selections and re-estimates
each target model under the new calibration. Table~\ref{tab:calibration}
compares each draw's macro Profile RMSE with the lowest original baseline
mean at that budget, holding the baseline fixed.

\begin{table}[!htbp]
\centering
\caption{Reference bootstrap. Means and central percentiles summarize macro Profile RMSE. Wins count draws, out of 100, whose macro Profile RMSE is below the Baseline column, the lowest original baseline error at that budget. Coverage refers to plug-in intervals.}
\label{tab:calibration}
\footnotesize
\setlength{\tabcolsep}{2pt}
\renewcommand{\arraystretch}{1.18}
\begin{tabular*}{\linewidth}{@{\extracolsep{\fill}}lrrcrrrrrr@{}}
\toprule
 &  & \multicolumn{3}{c}{Observed + imputed} & \multicolumn{2}{c}{Plug-in} & \multicolumn{2}{c}{Coverage (\%)} &  \\
\cmidrule(lr){3-5}\cmidrule(lr){6-7}\cmidrule(lr){8-9}
Design & $B$ & Mean & Central 95\% & Wins & Mean & Wins & Laplace & Augmented & Baseline \\
\midrule
Adaptive & 25 & 0.07228 & $[0.0671, 0.0771]$ & 62 & 0.07194 & 65 & 95.4 & 98.1 & 0.07298 \\
 & 50 & 0.06305 & $[0.0591, 0.0676]$ & 76 & 0.06275 & 83 & 93.9 & 96.8 & 0.06461 \\
 & 100 & 0.05491 & $[0.0515, 0.0593]$ & 98 & 0.05484 & 98 & 91.1 & 95.9 & 0.05942 \\
 & 200 & 0.04725 & $[0.0445, 0.0514]$ & 100 & 0.04782 & 100 & 87.6 & 93.8 & 0.05699 \\
 & 500 & 0.03652 & $[0.0339, 0.0410]$ & 100 & 0.03986 & 96 & 85.6 & 92.4 & 0.04373 \\
\midrule
Fixed & 25 & 0.06789 & $[0.0658, 0.0701]$ & 100 & 0.06752 & 100 & 95.4 & 96.0 & 0.07298 \\
 & 50 & 0.05924 & $[0.0578, 0.0613]$ & 100 & 0.05890 & 100 & 93.9 & 95.1 & 0.06461 \\
 & 100 & 0.05199 & $[0.0506, 0.0536]$ & 100 & 0.05189 & 100 & 91.1 & 92.4 & 0.05942 \\
 & 200 & 0.04352 & $[0.0421, 0.0448]$ & 100 & 0.04465 & 100 & 87.6 & 89.7 & 0.05699 \\
 & 500 & 0.03373 & $[0.0325, 0.0350]$ & 100 & 0.03744 & 100 & 85.6 & 88.4 & 0.04373 \\
\bottomrule
\end{tabular*}
\end{table}

In the adaptive design, observed-plus-imputed scoring gives lower RMSE than
the best baseline's original error (Baseline column) in 62, 76, 98, 100, and
100 of the 100 draws, compared with 65, 83, 98, 100, and 96 for plug-in
scoring. Fixing the items gives 100 favorable draws at every budget for both
scores. These counts measure sensitivity to reference resampling and
do not quantify the probability of outperforming a recalibrated baseline on
new target models.

\paragraph{Empirical coverage of plug-in intervals.}
The Laplace approximation quantifies uncertainty in the model-implied
domain accuracy conditional on the calibrated parameters. We examine how
often intervals centered on the plug-in estimate contain the realized
full-benchmark domain accuracy $A_{m,k}$. This analysis does not assess
intervals for the observed-plus-imputed estimator.

Using the gradient in
Equation~\eqref{eq:app-jacobian} and the covariance in
Equation~\eqref{eq:app-laplace} at $t=B$, we define
\[
  s_{\mathrm{post},k}^2 =
       J_{B,k}\Sigma_{x,B}J_{B,k}^{\top},\qquad
  s_{\mathrm{aug},k}^2=s_{\mathrm{post},k}^2+
       \mathrm{Var}_{r=1,\ldots,100}\{\widehat A^{\mathrm{plug},(r)}_{m,k}\}.
\]
The second term is the sample variance across calibration draws under the
indicated design. We then check whether the realized domain accuracy
falls within $1.96$ standard deviations of the original plug-in estimate,
using $15\times83=1{,}245$ model--domain observations at each budget. The
augmented variance is a sensitivity calculation rather than a full posterior
decomposition.

The empirical coverage of the
nominal 95\% interval falls from 95.4\% at $B=25$ to 85.6\% at $B=500$, and
adding the calibration variance of the adaptive design raises the latter to
92.4\%. The cause of this shortfall remains open.

\subsection{Sensitivity to Domain Labels}
\label{app:labels}
To assess sensitivity to the declared domain partition, we vary the
partition, recalibrate HOP-CAT, and use the modified labels for both item
selection and evaluation. Random reassignment moves 10\% or 25\% of items,
rounded to the nearest item, to a uniformly drawn different domain. Merging
randomly pairs domains and leaves any unpaired domain intact, whereas
splitting randomly divides every domain into two groups whose sizes differ by
at most one. We average errors over three realizations per perturbation, with random
and stratified sampling each using three seeds within a realization, whereas
the unmodified partition has one realization. Table~\ref{tab:labels} reports
the macro errors. HOP-CAT's Original rows use the refitted calibration of the
50-model column of Table~\ref{tab:size}, so they differ slightly from the
primary results.

After splitting domains at $B=25$, only Finance, ChemBench, and MATH
can satisfy the one-item minimum per domain. The Split row at $B=25$
therefore averages over these three benchmarks. All other rows use all six benchmarks.

\begin{table}[!htbp]
\centering
\caption{Macro Profile MAE/RMSE under each disjoint domain partition. HOP-CAT's Original rows use the refitted calibration of the 50-model column of Table~\ref{tab:size}.}
\label{tab:labels}
\small
\setlength{\tabcolsep}{2pt}
\renewcommand{\arraystretch}{1.22}
\begin{tabular*}{\linewidth}{@{\extracolsep{\fill}}lrrccc@{}}
\toprule
Labels & $B$ & Benchmarks & HOP-CAT & Stratified & Random \\
\midrule
Original & 25 & 6 & 0.05354/0.06679 & 0.24788/0.30526 & 0.21323/0.26703 \\
 & 50 & 6 & 0.04639/0.05821 & 0.17710/0.22683 & 0.16990/0.22130 \\
 & 100 & 6 & 0.04040/0.05094 & 0.11687/0.14944 & 0.12667/0.16928 \\
 & 200 & 6 & 0.03405/0.04248 & 0.08240/0.10623 & 0.08956/0.12030 \\
 & 500 & 6 & 0.02625/0.03319 & 0.04675/0.06007 & 0.04768/0.06288 \\
\midrule
Reassign 10\% & 25 & 6 & 0.05067/0.06263 & 0.24762/0.30150 & 0.21535/0.26914 \\
 & 50 & 6 & 0.04474/0.05523 & 0.17593/0.22050 & 0.17639/0.22636 \\
 & 100 & 6 & 0.03932/0.04891 & 0.11723/0.14789 & 0.12382/0.16068 \\
 & 200 & 6 & 0.03299/0.04129 & 0.08097/0.10190 & 0.08733/0.11378 \\
 & 500 & 6 & 0.02581/0.03258 & 0.04787/0.06094 & 0.04774/0.06160 \\
\midrule
Reassign 25\% & 25 & 6 & 0.04938/0.06013 & 0.25459/0.30630 & 0.22246/0.27861 \\
 & 50 & 6 & 0.04220/0.05158 & 0.17621/0.21741 & 0.17454/0.22234 \\
 & 100 & 6 & 0.03619/0.04430 & 0.11949/0.14876 & 0.12664/0.16121 \\
 & 200 & 6 & 0.03074/0.03810 & 0.08051/0.10044 & 0.08630/0.10971 \\
 & 500 & 6 & 0.02398/0.02996 & 0.04777/0.05962 & 0.04787/0.06022 \\
\midrule
Merge & 25 & 6 & 0.04395/0.05231 & 0.17255/0.21054 & 0.18414/0.22720 \\
 & 50 & 6 & 0.03755/0.04497 & 0.12354/0.15170 & 0.12806/0.16112 \\
 & 100 & 6 & 0.03258/0.03919 & 0.08608/0.10588 & 0.08559/0.10668 \\
 & 200 & 6 & 0.02837/0.03416 & 0.05774/0.07179 & 0.06265/0.07865 \\
 & 500 & 6 & 0.02142/0.02621 & 0.03327/0.04096 & 0.03414/0.04241 \\
\midrule
Split & 25 & 3 & 0.05970/0.07218 & 0.26756/0.32214 & 0.22789/0.28062 \\
 & 50 & 6 & 0.05480/0.07002 & 0.24805/0.30850 & 0.20517/0.26560 \\
 & 100 & 6 & 0.04730/0.06007 & 0.16973/0.21862 & 0.16830/0.22243 \\
 & 200 & 6 & 0.03966/0.05053 & 0.11494/0.15122 & 0.12316/0.16456 \\
 & 500 & 6 & 0.02999/0.03837 & 0.06493/0.08534 & 0.06908/0.09352 \\
\bottomrule
\end{tabular*}
\end{table}

HOP-CAT has
lower macro errors than both random and stratified sampling in every row.
Because the partition defines the target profile, comparisons across rows can
also reflect changes in what is measured. These perturbations preserve
disjoint membership and do not evaluate overlapping domains.

\begingroup
\setlength{\intextsep}{7pt}
\subsection{Estimation Error for Atypical Domain Scores}
\label{app:atypicality}
We examine whether domain scores are harder to estimate when a target
model performs better or worse in a domain than its overall score would
suggest. For each benchmark and domain, we regress the 50 reference
models' domain accuracies on their item-weighted overall accuracies,
including an intercept. For each target model, we measure deviation as
the absolute difference between its domain accuracy $A_{m,k}$ and the value
predicted by this regression from its full-benchmark overall accuracy.
Table~\ref{tab:deviation} groups the 1,245 target--domain pairs by
deviation. Each pair contributes one row at each of five
budgets, giving 6,225 rows per method.

\begin{table}[!htbp]
\centering
\caption{Mean absolute domain error by retrospective deviation from the reference regression, pooled over budgets.}
\label{tab:deviation}
\footnotesize
\setlength{\tabcolsep}{2pt}
\renewcommand{\arraystretch}{1.18}
\begin{tabular*}{\linewidth}{@{\extracolsep{\fill}}lrrrrrrrrrr@{}}
\toprule
Deviation & Rows & HOP-CAT & ATLAS & WILD & WILD-Cost & Fluid & \shortstack{Anchor\\Points} & tinyBenchmarks & Random & Stratified \\
\midrule
$[0,0.05]$ & 3,905 & 0.0345 & 0.0300 & 0.0327 & 0.0313 & 0.0310 & 0.0439 & 0.0528 & 0.1307 & 0.1328 \\
$(0.05,0.10]$ & 1,335 & 0.0483 & 0.0569 & 0.0545 & 0.0573 & 0.0634 & 0.0635 & 0.0843 & 0.1498 & 0.1621 \\
$(0.10,0.20]$ & 790 & 0.0711 & 0.1055 & 0.1028 & 0.1037 & 0.1172 & 0.0947 & 0.1197 & 0.1664 & 0.1802 \\
$(0.20,\infty)$ & 195 & 0.1034 & 0.2572 & 0.2044 & 0.2073 & 0.2726 & 0.1376 & 0.2197 & 0.1219 & 0.1075 \\
\bottomrule
\end{tabular*}
\end{table}

In the lowest bin, which holds 63\% of rows, ATLAS, WILD, WILD-Cost, and
Fluid have slightly lower mean absolute error than HOP-CAT (0.0300--0.0327
vs.\ 0.0345). From the lowest to the highest bin, HOP-CAT's error triples
(0.0345 to 0.1034), whereas the errors of these four adaptive baselines grow
6.3-fold (WILD) to 8.8-fold (Fluid). In the highest bin, HOP-CAT has the
lowest error, closely followed by stratified sampling (0.1075), which
estimates each domain score from the responses sampled in that domain. However,
the 195 rows in this bin represent just 39 target--domain pairs at five
budgets each. Because the deviation requires the complete responses of each
target model, its association with error is retrospective and does not
establish a causal effect.

\subsection{Ordering Models within a Domain}
\label{app:ordering}
To assess how well the estimated profiles order target models, we compare the $\binom{15}{2}=105$ unordered pairs of target
models in each domain. Let $g=|A_{m,k}-A_{m',k}|$. Excluding true ties, we
count a pair as correct only when the predicted difference has the same sign
as the true difference, so a predicted tie counts as an error. Within a gap
bin, we pool eligible pairs across the domains of a benchmark and then
average agreement over seeds and equally over benchmarks.
Table~\ref{tab:ranking} reports the percentage of correctly ordered pairs.

\begin{table}[!htbp]
\centering
\caption{Correct pair orderings (\%) by absolute domain accuracy gap $g$ and item budget.}
\label{tab:ranking}
\small
\setlength{\tabcolsep}{2pt}
\renewcommand{\arraystretch}{1}
\begin{tabular*}{\linewidth}{@{\extracolsep{\fill}}lrrrrrrrrrr@{}}
\toprule
 & \multicolumn{5}{c}{$0<g<0.02$} & \multicolumn{5}{c}{$0.02\le g<0.05$} \\
\cmidrule(lr){2-6}\cmidrule(lr){7-11}
Method & 25 & 50 & 100 & 200 & 500 & 25 & 50 & 100 & 200 & 500 \\
\midrule
HOP-CAT & 52.7 & 53.7 & 60.8 & 58.9 & 65.7 & 67.6 & 73.3 & 72.2 & 76.2 & 82.6 \\
ATLAS & 56.3 & 58.8 & 59.7 & 60.5 & 63.6 & 68.2 & 70.0 & 72.1 & 73.9 & 80.0 \\
WILD & 50.8 & 53.1 & 55.7 & 57.3 & 58.7 & 67.2 & 69.2 & 70.3 & 71.1 & 72.7 \\
WILD-Cost & 53.3 & 57.8 & 56.2 & 57.5 & 58.4 & 61.0 & 69.7 & 70.6 & 71.1 & 72.4 \\
Fluid & 57.6 & 57.1 & 57.5 & 56.5 & 56.8 & 68.4 & 71.1 & 70.6 & 71.3 & 70.4 \\
Anchor Points & 52.2 & 50.4 & 51.6 & 53.6 & 65.2 & 63.2 & 65.5 & 67.7 & 69.6 & 80.3 \\
tinyBenchmarks & 54.2 & 54.0 & 55.8 & 53.6 & 57.4 & 62.5 & 65.9 & 68.2 & 70.8 & 76.1 \\
Random & 25.6 & 32.7 & 31.9 & 39.1 & 47.7 & 31.7 & 36.2 & 37.9 & 48.9 & 64.2 \\
Stratified & 20.8 & 28.0 & 32.4 & 37.7 & 51.3 & 22.8 & 30.1 & 41.9 & 49.6 & 64.8 \\
\midrule
 & \multicolumn{5}{c}{$0.05\le g<0.10$} & \multicolumn{5}{c}{$g\ge 0.10$} \\
\cmidrule(lr){2-6}\cmidrule(lr){7-11}
Method & 25 & 50 & 100 & 200 & 500 & 25 & 50 & 100 & 200 & 500 \\
\midrule
HOP-CAT & 76.7 & 81.3 & 83.5 & 89.3 & 93.8 & 95.6 & 97.1 & 98.1 & 98.9 & 99.2 \\
ATLAS & 79.6 & 81.0 & 83.3 & 85.8 & 90.4 & 94.5 & 95.3 & 95.7 & 97.1 & 98.7 \\
WILD & 76.1 & 79.7 & 83.2 & 84.8 & 86.5 & 95.5 & 96.6 & 96.9 & 97.4 & 97.8 \\
WILD-Cost & 75.7 & 81.2 & 83.2 & 84.4 & 86.3 & 93.9 & 95.8 & 96.9 & 97.3 & 97.7 \\
Fluid & 76.2 & 79.0 & 80.5 & 81.9 & 81.2 & 94.1 & 94.6 & 95.2 & 95.6 & 96.2 \\
Anchor Points & 74.0 & 76.3 & 79.8 & 82.7 & 89.6 & 93.2 & 94.0 & 96.6 & 97.9 & 99.1 \\
tinyBenchmarks & 71.3 & 72.0 & 78.8 & 80.8 & 87.9 & 90.6 & 93.3 & 96.2 & 97.0 & 98.6 \\
Random & 37.9 & 44.4 & 50.7 & 61.7 & 79.9 & 59.8 & 70.0 & 76.6 & 88.0 & 96.5 \\
Stratified & 26.5 & 39.8 & 52.0 & 63.4 & 80.6 & 51.7 & 66.0 & 79.8 & 89.7 & 97.1 \\
\bottomrule
\end{tabular*}
\end{table}

At $B=100$, HOP-CAT correctly orders 98.1\% of pairs with $g\ge0.10$, 72.2\%
of those with $0.02\le g<0.05$, and 60.8\% of those with $0<g<0.02$. Even at
$B=500$, the best agreement for gaps below 0.02 is 65.7\%. Pairs sharing a
target model are dependent.
\endgroup

\subsection{Reference and Target Response Costs}
\label{app:cost}
The six benchmarks contain 29,255 retained items
across 83 domains, so obtaining the full responses of 50 reference models
requires 1,462,750 model--item responses. With $n$ new target models and one
reusable calibration, a benchmark requires $50|\mathcal I|+nB$ responses, which,
at equal cost per response, is less than the $n|\mathcal I|$ responses for
exhaustive evaluation when $n>50|\mathcal I|/(|\mathcal I|-B)$. If reference
responses are already available, each new target model requires only $B$
responses. Table~\ref{tab:cost} lists benchmark sizes and calibration costs, and
Table~\ref{tab:shares} gives the shares of items and tokens administered by
HOP-CAT.

\begin{table}[!htbp]
\centering
\caption{Benchmark sizes, ranges of domain sizes, and calibration costs. Token counts average over target models for all items of each benchmark and for the 100 items selected by HOP-CAT.}
\label{tab:cost}
\small
\setlength{\tabcolsep}{2pt}
\renewcommand{\arraystretch}{1.18}
\begin{tabular*}{\linewidth}{@{\extracolsep{\fill}}lrrrrrr@{}}
\toprule
Benchmark & Domains & Items & Range & Reference responses & All-item tokens & Selected tokens \\
\midrule
Finance & 6 & 600 & 49--131 & 30,000 & 348,685 & 65,401 \\
ChemBench & 8 & 1,757 & 40--674 & 87,850 & 508,958 & 29,755 \\
MATH & 7 & 5,000 & 474--1,187 & 250,000 & 5,729,864 & 128,005 \\
BBEH & 23 & 4,513 & 120--200 & 225,650 & 8,427,820 & 132,044 \\
BBH & 25 & 5,580 & 95--250 & 279,000 & 3,327,905 & 56,521 \\
MMLU-Pro & 14 & 11,805 & 381--1,349 & 590,250 & 8,662,013 & 71,503 \\
\bottomrule
\end{tabular*}
\end{table}

\begin{table}[!htbp]
\centering
\caption{Shares (\%) of each benchmark's items, and of its input and output tokens, in the items administered by HOP-CAT, by benchmark and item budget.}
\label{tab:shares}
\small
\setlength{\tabcolsep}{2pt}
\renewcommand{\arraystretch}{1.2}
\begin{tabular*}{\linewidth}{@{\extracolsep{\fill}}lrrrrrrrrrr@{}}
\toprule
 & \multicolumn{5}{c}{Items} & \multicolumn{5}{c}{Input and output tokens} \\
\cmidrule(lr){2-6}\cmidrule(lr){7-11}
Benchmark & 25 & 50 & 100 & 200 & 500 & 25 & 50 & 100 & 200 & 500 \\
\midrule
Finance & 4.17 & 8.33 & 16.67 & 33.33 & 83.33 & 4.70 & 9.37 & 18.76 & 35.64 & 83.42 \\
ChemBench & 1.42 & 2.85 & 5.69 & 11.38 & 28.46 & 1.47 & 2.85 & 5.79 & 11.66 & 28.86 \\
MATH & 0.50 & 1.00 & 2.00 & 4.00 & 10.00 & 0.54 & 1.05 & 2.18 & 4.38 & 10.47 \\
BBEH & 0.55 & 1.11 & 2.22 & 4.43 & 11.08 & 0.47 & 0.81 & 1.57 & 3.10 & 8.21 \\
BBH & 0.45 & 0.90 & 1.79 & 3.58 & 8.96 & 0.43 & 0.87 & 1.70 & 3.53 & 8.99 \\
MMLU-Pro & 0.21 & 0.42 & 0.85 & 1.69 & 4.24 & 0.22 & 0.42 & 0.83 & 1.62 & 4.07 \\
\bottomrule
\end{tabular*}
\end{table}

To compute the token shares, we divide, for each target model, the input plus
output token count on the administered items by the corresponding full-bank
count and then average the 15 ratios, with duplicate records for a model and
item contributing their mean token count. These token counts are unweighted,
exclude calibration compute, and assume no price. At $B=100$, the share of
tokens ranges from 0.83\% on MMLU-Pro to 18.76\% on Finance.

\section{Controlled Simulations}
\label{app:simulation}

\subsection{Simulation Design}
\label{app:sim-score}

We first compare eight efficient evaluation methods across 36 conditions.
We then compare profile estimators on identical items and responses,
and item-selection rules under a common estimator. A final experiment
examines the components of HOP-CAT's selection rule.
Table~\ref{tab:simulation-design} gives the design of each experiment.

\paragraph{Data generation.}
In each of 50 Monte Carlo replications, we generate 1,000 items in
$K=10$ domains of 100 items each. We independently draw
$\log a_i\sim\mathcal N(0,0.4^2)$ and $d_i\sim\mathcal N(0,1)$ for
each item and set $\lambda_k=|L_k|+0.5$ with
$L_k\sim\mathcal N(1,0.2^2)$ for each domain.
For each model $m$, we draw independent standard normal variables
$\theta_{G,m}$ and $z_{m,1},\ldots,z_{m,K}$. We generate domain abilities
under three assumptions about how much variation is shared across domains,
\[
  \theta_{m,k}=
  \begin{cases}
    \lambda_k\theta_{G,m} & \text{unidimensional},\\
    \lambda_k\theta_{G,m}+0.3z_{m,k} & \text{higher-order},\\
    z_{m,k} & \text{independent}.
  \end{cases}
\]
The general factor accounts for all variation in domain abilities under
the unidimensional process and none under the independent process.
Under the higher-order process, its share of the variance in domain $k$
is $\lambda_k^2/(\lambda_k^2+0.3^2)$, about 96\% on average.
For a given set of loadings, the marginal variances of domain abilities
are $\lambda_k^2$, $\lambda_k^2+0.3^2$, and $1$, respectively.
Differences in performance across processes may therefore reflect both
the dependence among domains and the variance of domain abilities across models.

We generate responses as
\[
  Y_{m,i}=\mathbf 1\{U_{m,i}<\sigma(a_i\theta_{m,k(i)}+d_i)\},
  \qquad U_{m,i}\sim\mathrm{Uniform}(0,1),
\]
with independent draws of $U_{m,i}$. We seed the random draws using
the base seed 20260725 and the replication index. Within a replication,
we reuse the item parameters, the draws of $L_k$, the underlying standard
normal variables, and the response uniforms across processes. The
responses can differ across processes because the domain abilities differ.
All methods within a condition use the same response matrix.

Each replication includes 100 reference models and 15 separate target
models. We take the first $N_{\mathrm{ref}}$ reference models to form
nested calibration sets. Methods that require calibration use only the
reference responses and have no access to the generating parameters.
We omit WILD-Cost because synthetic items have no token counts from
which to compute its cost weights (Section~\ref{app:baselines}).

\begin{table}[!htbp]
\centering
\caption{Factor grids of the controlled simulations. Each row crosses all
three data-generating processes with the listed numbers of reference models
and item budgets, and the run counts include every method, replication, and
target model.}
\label{tab:simulation-design}
\small
\begin{tabular*}{\linewidth}{@{\extracolsep{\fill}}llrrrr@{}}
\toprule
Experiment & $N_{\mathrm{ref}}$ & $B$ & Conditions & Methods & Runs\\
\midrule
Complete pipelines (E1) & 20, 50, 100 & 20, 50, 100, 200 & 36 & 8 & 216,000\\
Estimation (E3) & 20, 50, 100 & 20, 100 & 18 & 4 & 54,000\\
Selection (E2) & 50 & 20, 50, 100, 200 & 12 & 8 & 72,000\\
Components (A1) & 50 & 10, 20, 50 & 9 & 5 & 33,750\\
\bottomrule
\end{tabular*}
\end{table}

\paragraph{Estimand and scoring.}
The estimand in every experiment is the realized accuracy of each target
model on all 100 items in each domain. Throughout the simulations,
HOP-CAT reports the full-bank prediction (plug-in estimate)
\[
  \widehat A^{\mathrm{plug}}_{m,k}
    = \mu_k(\widehat x_{m,B})
    = \frac{1}{N_k}\sum_{i\in D_k} p_i(\widehat x_{m,B}).
\]
This estimate uses fitted probabilities even for administered items.
All three MAP estimators in Table~\ref{tab:E3} follow this convention.
In the complete pipelines, each baseline retains its own
scoring rule. Section~\ref{app:score-change} compares plug-in and
observed-plus-imputed scoring on real benchmarks.

\paragraph{Aggregation and uncertainty.}
We compute Profile MAE and Profile RMSE for each target model as in
Section~\ref{app:primary}. We average over the 15 target models within
each replication and then over the 50 replications. Each of the 501
method--condition means thus summarizes 750 runs. Boldface and
counts of minima refer to unrounded point estimates.

For the estimator comparison (Table~\ref{tab:E3}) and the selection-rule
comparison (Table~\ref{tab:E2}), we also summarize individual (unadjusted)
95\% bootstrap intervals for paired differences in Profile RMSE; the saved
paired contrasts cover Profile RMSE only. We resample the 50 replications with replacement, keeping
all 15 target models and the methods being compared together within each
replication. We use the 2.5th and 97.5th percentiles of 2,000 resamples
for each contrast.

\subsection{Complete Pipelines}
\label{app:sim-pipeline}

We compare the eight methods using their respective calibration,
item-selection, and scoring procedures (Table~\ref{tab:E1}). Random
and stratified sampling use sample means and require no calibration.
Their results vary slightly with $N_{\mathrm{ref}}$ because we draw a
new sample of items for each target model and number of reference models,
so the stratified-sampling entries differ slightly from the Domain mean
entries in Table~\ref{tab:E3}, which use one shared sample.

HOP-CAT has the lowest Profile MAE in 32 of 36 conditions and the lowest
Profile RMSE in 31. All exceptions occur under the unidimensional process.
For each row of Table~\ref{tab:complete_pipeline_operating_regimes_latest},
we fix one factor and average each method's Profile MAE equally over
the other two factors. We then compare HOP-CAT with the lowest of the
seven baseline means.

\begin{table}[!htbp]
\centering
\caption{Complete pipelines (E1). Profile MAE/RMSE. Bold indicates the unrounded minimum of each metric within a row.}
\label{tab:E1}
\footnotesize
\setlength{\tabcolsep}{2pt}
\renewcommand{\arraystretch}{1.18}
\begin{tabular*}{\linewidth}{@{\extracolsep{\fill}}rrrrrrrrrr@{}}
\toprule
$N_{\mathrm{ref}}$ & $B$ & HOP-CAT & ATLAS & WILD & Fluid & \shortstack{Anchor\\Points} & tinyBenchmarks & Random & Stratified \\
\midrule
\multicolumn{10}{@{}l}{\textit{Unidimensional}} \\
20 & 20 & \textbf{0.0599}/\textbf{0.0686} & 0.0753/0.0830 & 0.0935/0.1021 & 0.0669/0.0751 & 0.0795/0.0893 & 0.0757/0.0844 & 0.2475/0.2996 & 0.2524/0.2937 \\
20 & 50 & \textbf{0.0482}/\textbf{0.0567} & 0.0570/0.0649 & 0.0735/0.0820 & 0.0488/0.0573 & 0.0676/0.0776 & 0.0590/0.0685 & 0.1655/0.2039 & 0.1529/0.1848 \\
20 & 100 & 0.0437/0.0517 & 0.0480/0.0558 & 0.0638/0.0722 & \textbf{0.0426}/\textbf{0.0509} & 0.0591/0.0693 & 0.0507/0.0604 & 0.1104/0.1350 & 0.1042/0.1269 \\
20 & 200 & \textbf{0.0381}/\textbf{0.0457} & 0.0400/0.0474 & 0.0580/0.0665 & 0.0391/0.0470 & 0.0500/0.0595 & 0.0440/0.0536 & 0.0708/0.0868 & 0.0703/0.0857 \\
50 & 20 & \textbf{0.0506}/\textbf{0.0589} & 0.0565/0.0645 & 0.0695/0.0777 & 0.0600/0.0679 & 0.0704/0.0790 & 0.0707/0.0788 & 0.2499/0.3028 & 0.2555/0.2978 \\
50 & 50 & \textbf{0.0413}/\textbf{0.0494} & 0.0446/0.0525 & 0.0478/0.0559 & 0.0466/0.0545 & 0.0628/0.0714 & 0.0524/0.0611 & 0.1697/0.2090 & 0.1544/0.1861 \\
50 & 100 & \textbf{0.0364}/\textbf{0.0440} & 0.0385/0.0460 & 0.0416/0.0497 & 0.0413/0.0491 & 0.0589/0.0674 & 0.0455/0.0544 & 0.1097/0.1349 & 0.1052/0.1284 \\
50 & 200 & \textbf{0.0321}/\textbf{0.0389} & 0.0336/0.0406 & 0.0380/0.0460 & 0.0383/0.0459 & 0.0530/0.0613 & 0.0405/0.0490 & 0.0716/0.0881 & 0.0697/0.0855 \\
100 & 20 & \textbf{0.0483}/0.0566 & 0.0484/\textbf{0.0564} & 0.0555/0.0635 & 0.0560/0.0639 & 0.0727/0.0810 & 0.0696/0.0780 & 0.2493/0.3011 & 0.2579/0.2997 \\
100 & 50 & 0.0403/0.0482 & \textbf{0.0396}/\textbf{0.0474} & 0.0420/0.0500 & 0.0430/0.0508 & 0.0671/0.0754 & 0.0520/0.0603 & 0.1700/0.2089 & 0.1537/0.1855 \\
100 & 100 & 0.0358/0.0432 & \textbf{0.0357}/\textbf{0.0430} & 0.0370/0.0447 & 0.0389/0.0465 & 0.0639/0.0720 & 0.0447/0.0532 & 0.1084/0.1338 & 0.1052/0.1273 \\
100 & 200 & 0.0312/0.0379 & \textbf{0.0312}/\textbf{0.0379} & 0.0348/0.0423 & 0.0365/0.0439 & 0.0590/0.0667 & 0.0392/0.0478 & 0.0705/0.0866 & 0.0696/0.0849 \\
\midrule
\multicolumn{10}{@{}l}{\textit{Higher-order}} \\
20 & 20 & \textbf{0.0719}/\textbf{0.0850} & 0.0838/0.0963 & 0.0990/0.1132 & 0.0821/0.0949 & 0.0908/0.1048 & 0.0875/0.1009 & 0.2431/0.2939 & 0.2516/0.2937 \\
20 & 50 & \textbf{0.0595}/\textbf{0.0717} & 0.0685/0.0805 & 0.0837/0.0970 & 0.0655/0.0781 & 0.0795/0.0930 & 0.0687/0.0820 & 0.1646/0.2033 & 0.1532/0.1852 \\
20 & 100 & \textbf{0.0514}/\textbf{0.0617} & 0.0594/0.0706 & 0.0764/0.0895 & 0.0599/0.0719 & 0.0694/0.0824 & 0.0628/0.0757 & 0.1090/0.1350 & 0.1044/0.1272 \\
20 & 200 & \textbf{0.0433}/\textbf{0.0523} & 0.0495/0.0594 & 0.0724/0.0853 & 0.0568/0.0685 & 0.0606/0.0721 & 0.0547/0.0669 & 0.0697/0.0857 & 0.0692/0.0846 \\
50 & 20 & \textbf{0.0634}/\textbf{0.0759} & 0.0702/0.0825 & 0.0813/0.0947 & 0.0766/0.0891 & 0.0840/0.0969 & 0.0809/0.0937 & 0.2493/0.3015 & 0.2539/0.2956 \\
50 & 50 & \textbf{0.0521}/\textbf{0.0633} & 0.0583/0.0697 & 0.0630/0.0754 & 0.0633/0.0754 & 0.0758/0.0880 & 0.0658/0.0784 & 0.1692/0.2088 & 0.1535/0.1853 \\
50 & 100 & \textbf{0.0446}/\textbf{0.0543} & 0.0514/0.0618 & 0.0577/0.0697 & 0.0585/0.0701 & 0.0710/0.0828 & 0.0580/0.0701 & 0.1080/0.1326 & 0.1045/0.1274 \\
50 & 200 & \textbf{0.0370}/\textbf{0.0449} & 0.0435/0.0527 & 0.0551/0.0667 & 0.0555/0.0670 & 0.0637/0.0745 & 0.0501/0.0611 & 0.0695/0.0856 & 0.0692/0.0842 \\
100 & 20 & \textbf{0.0605}/\textbf{0.0725} & 0.0633/0.0756 & 0.0677/0.0804 & 0.0717/0.0840 & 0.0843/0.0963 & 0.0797/0.0928 & 0.2489/0.3001 & 0.2546/0.2967 \\
100 & 50 & \textbf{0.0502}/\textbf{0.0612} & 0.0542/0.0654 & 0.0574/0.0697 & 0.0605/0.0723 & 0.0788/0.0906 & 0.0645/0.0774 & 0.1640/0.2027 & 0.1524/0.1835 \\
100 & 100 & \textbf{0.0431}/\textbf{0.0525} & 0.0480/0.0583 & 0.0542/0.0658 & 0.0560/0.0675 & 0.0753/0.0867 & 0.0561/0.0683 & 0.1100/0.1355 & 0.1041/0.1268 \\
100 & 200 & \textbf{0.0357}/\textbf{0.0434} & 0.0409/0.0500 & 0.0520/0.0631 & 0.0539/0.0651 & 0.0691/0.0797 & 0.0503/0.0613 & 0.0699/0.0860 & 0.0681/0.0833 \\
\midrule
\multicolumn{10}{@{}l}{\textit{Independent}} \\
20 & 20 & \textbf{0.1192}/\textbf{0.1458} & 0.1549/0.1847 & 0.1632/0.1963 & 0.1618/0.1914 & 0.1414/0.1693 & 0.1617/0.1925 & 0.2806/0.3319 & 0.2704/0.3178 \\
20 & 50 & \textbf{0.0903}/\textbf{0.1104} & 0.1472/0.1757 & 0.1543/0.1837 & 0.1591/0.1886 & 0.1333/0.1592 & 0.1573/0.1877 & 0.1759/0.2174 & 0.1619/0.1968 \\
20 & 100 & \textbf{0.0715}/\textbf{0.0870} & 0.1369/0.1636 & 0.1540/0.1830 & 0.1572/0.1862 & 0.1226/0.1468 & 0.1506/0.1810 & 0.1148/0.1419 & 0.1113/0.1357 \\
20 & 200 & \textbf{0.0567}/\textbf{0.0688} & 0.1186/0.1424 & 0.1535/0.1822 & 0.1556/0.1843 & 0.1071/0.1284 & 0.1348/0.1637 & 0.0751/0.0925 & 0.0749/0.0913 \\
50 & 20 & \textbf{0.1094}/\textbf{0.1340} & 0.1539/0.1844 & 0.1520/0.1837 & 0.1603/0.1898 & 0.1173/0.1407 & 0.1602/0.1901 & 0.2805/0.3307 & 0.2737/0.3197 \\
50 & 50 & \textbf{0.0820}/\textbf{0.1002} & 0.1445/0.1728 & 0.1439/0.1747 & 0.1586/0.1878 & 0.1079/0.1292 & 0.1521/0.1808 & 0.1786/0.2224 & 0.1645/0.1983 \\
50 & 100 & \textbf{0.0633}/\textbf{0.0771} & 0.1329/0.1594 & 0.1417/0.1718 & 0.1571/0.1859 & 0.1008/0.1209 & 0.1448/0.1732 & 0.1146/0.1427 & 0.1121/0.1365 \\
50 & 200 & \textbf{0.0474}/\textbf{0.0575} & 0.1136/0.1368 & 0.1406/0.1698 & 0.1560/0.1843 & 0.0898/0.1075 & 0.1310/0.1574 & 0.0737/0.0908 & 0.0726/0.0889 \\
100 & 20 & \textbf{0.1042}/\textbf{0.1278} & 0.1527/0.1834 & 0.1449/0.1773 & 0.1595/0.1889 & 0.1082/0.1301 & 0.1597/0.1906 & 0.2824/0.3336 & 0.2693/0.3158 \\
100 & 50 & \textbf{0.0766}/\textbf{0.0939} & 0.1429/0.1715 & 0.1393/0.1723 & 0.1573/0.1867 & 0.0955/0.1148 & 0.1518/0.1804 & 0.1783/0.2212 & 0.1620/0.1972 \\
100 & 100 & \textbf{0.0596}/\textbf{0.0727} & 0.1312/0.1576 & 0.1366/0.1691 & 0.1558/0.1850 & 0.0891/0.1069 & 0.1426/0.1701 & 0.1161/0.1431 & 0.1100/0.1344 \\
100 & 200 & \textbf{0.0447}/\textbf{0.0544} & 0.1112/0.1341 & 0.1348/0.1663 & 0.1543/0.1832 & 0.0803/0.0963 & 0.1273/0.1526 & 0.0746/0.0917 & 0.0724/0.0891 \\
\bottomrule
\end{tabular*}
\end{table}

\subsection{Profile Estimation on Identical Items}
\label{app:sim-estimation}

We compare four estimators on the same items and responses, allowing
the response models and calibration procedures to differ. We cross the
three data-generating processes with three numbers of reference models and two
budgets, giving 18 conditions. For each replication and budget, we draw
one proportionally stratified sample and use it for all target models,
numbers of reference models, and estimators. Each domain contributes two items
at $B=20$ and ten at $B=100$.

\emph{Domain mean} averages the observed responses within each domain.
Its results repeat across numbers of reference models because both the items and
the responses are fixed. \emph{IRT MAP} uses a unidimensional 2PL model
with a standard normal ability prior. We calibrate item difficulties
from inverse normal quantiles of clipped item accuracies and
discriminations from correlations between item responses and total
scores excluding the item. \emph{MIRT MAP} uses WILD's multidimensional
item parameters and empirical prior estimated from the reference models.
\emph{HO joint MAP} uses HOP-CAT's higher-order calibration and jointly
estimates general ability and domain-specific deviations.

\begin{table}[!htbp]
\centering
\caption{Estimators on shared stratified items (E3). Profile MAE/RMSE. Bold indicates the unrounded minimum of each metric within a row.}
\label{tab:E3}
\small
\setlength{\tabcolsep}{2pt}
\renewcommand{\arraystretch}{1.32}
\begin{tabular*}{\linewidth}{@{\extracolsep{\fill}}rrrrrr@{}}
\toprule
$N_{\mathrm{ref}}$ & $B$ & HO joint MAP & MIRT MAP & IRT MAP & Domain mean \\
\midrule
\multicolumn{6}{@{}l}{\textit{Unidimensional}} \\
20 & 20 & \textbf{0.0737}/\textbf{0.0818} & 0.0951/0.1036 & 0.0941/0.1017 & 0.2544/0.2966 \\
20 & 100 & \textbf{0.0457}/\textbf{0.0540} & 0.0668/0.0754 & 0.0549/0.0631 & 0.1052/0.1280 \\
50 & 20 & \textbf{0.0711}/\textbf{0.0791} & 0.0771/0.0855 & 0.0910/0.0987 & 0.2544/0.2966 \\
50 & 100 & \textbf{0.0417}/\textbf{0.0498} & 0.0452/0.0535 & 0.0487/0.0570 & 0.1052/0.1280 \\
100 & 20 & \textbf{0.0702}/\textbf{0.0781} & 0.0727/0.0808 & 0.0904/0.0981 & 0.2544/0.2966 \\
100 & 100 & \textbf{0.0412}/\textbf{0.0492} & 0.0422/0.0503 & 0.0474/0.0557 & 0.1052/0.1280 \\
\midrule
\multicolumn{6}{@{}l}{\textit{Higher-order}} \\
20 & 20 & \textbf{0.0843}/\textbf{0.0976} & 0.1030/0.1175 & 0.1043/0.1167 & 0.2528/0.2951 \\
20 & 100 & \textbf{0.0568}/\textbf{0.0691} & 0.0820/0.0952 & 0.0696/0.0817 & 0.1044/0.1272 \\
50 & 20 & \textbf{0.0809}/\textbf{0.0939} & 0.0914/0.1055 & 0.1009/0.1133 & 0.2528/0.2951 \\
50 & 100 & \textbf{0.0529}/\textbf{0.0644} & 0.0610/0.0731 & 0.0636/0.0755 & 0.1044/0.1272 \\
100 & 20 & \textbf{0.0801}/\textbf{0.0930} & 0.0840/0.0976 & 0.1006/0.1129 & 0.2528/0.2951 \\
100 & 100 & \textbf{0.0523}/\textbf{0.0637} & 0.0578/0.0697 & 0.0623/0.0741 & 0.1044/0.1272 \\
\midrule
\multicolumn{6}{@{}l}{\textit{Independent}} \\
20 & 20 & \textbf{0.1436}/\textbf{0.1753} & 0.1709/0.2055 & 0.1606/0.1886 & 0.2689/0.3155 \\
20 & 100 & \textbf{0.0931}/\textbf{0.1142} & 0.1556/0.1853 & 0.1575/0.1856 & 0.1128/0.1379 \\
50 & 20 & \textbf{0.1396}/\textbf{0.1708} & 0.1662/0.1994 & 0.1606/0.1887 & 0.2689/0.3155 \\
50 & 100 & \textbf{0.0877}/\textbf{0.1079} & 0.1478/0.1760 & 0.1577/0.1858 & 0.1128/0.1379 \\
100 & 20 & \textbf{0.1384}/\textbf{0.1698} & 0.1583/0.1893 & 0.1608/0.1889 & 0.2689/0.3155 \\
100 & 100 & \textbf{0.0864}/\textbf{0.1065} & 0.1442/0.1727 & 0.1577/0.1857 & 0.1128/0.1379 \\
\bottomrule
\end{tabular*}
\end{table}

HO joint MAP has the lowest Profile MAE and Profile RMSE in all 18
conditions (Table~\ref{tab:E3}). All 54 individual intervals for the
difference in Profile RMSE between each alternative and HO joint MAP
lie above zero. These comparisons assess the estimation procedures as
a whole, including their calibration and prior assumptions.

\paragraph{Condition-level and process-level comparisons.}
When we select the best alternative separately in each condition,
the reduction in Profile MAE ranges from 2.4\% to 23.4\%.
For Table~\ref{tab:E3-avg}, we first average each estimator's Profile
MAE over the six combinations of the number of reference models and budget within
each process. MIRT MAP has the lowest mean among the alternatives
under all three processes. Relative to these means, HO joint MAP
reduces Profile MAE by 13.9\%, 15.0\%, and 27.0\%, respectively.
Under the independent process, for example, Domain mean outperforms
MIRT MAP at $B=100$ for all three numbers of reference models, but MIRT MAP
has the lower error when averaged over both budgets.

\begin{table}[!htbp]
\centering
\caption{Estimators on shared stratified items (E3), averaged over the six combinations of the number of reference models and budget within each data-generating process. Profile MAE. The final row gives the percentage reduction of HO joint MAP relative to the best alternative mean.}
\label{tab:E3-avg}
\small
\setlength{\tabcolsep}{2pt}
\renewcommand{\arraystretch}{1.2}
\begin{tabular*}{\linewidth}{@{\extracolsep{\fill}}lrrr@{}}
\toprule
Estimator & Unidimensional & Higher-order & Independent \\
\midrule
HO joint MAP & \textbf{0.0573} & \textbf{0.0679} & \textbf{0.1148} \\
MIRT MAP & 0.0665 & 0.0799 & 0.1572 \\
IRT MAP & 0.0711 & 0.0836 & 0.1591 \\
Domain mean & 0.1798 & 0.1786 & 0.1909 \\
\addlinespace
Reduction (\%) & 13.9 & 15.0 & 27.0 \\
\bottomrule
\end{tabular*}
\end{table}

\paragraph{Calibrated loadings.}
We refit HOP-CAT on all 450 calibration sets (three processes, 50
replications, and three numbers of reference models). For each domain, we
compute the proportion of prior ability variance attributed to the
general factor,
$\widehat\lambda_k^2/(\widehat\lambda_k^2+\widehat\tau_k^2)$.
Averaged over domains, replications, and numbers of reference models, the
estimated proportions are 97.6\%, 94.0\%, and 18.8\% under the
unidimensional, higher-order, and independent processes, respectively.

Even with independent domain abilities, calibration assigns some
variance to the general factor. This proportion falls from 23.6\% to
15.0\% as $N_{\mathrm{ref}}$ increases from 20 to 100. With independent
domains, HOP-CAT therefore relies mainly on domain-specific information.
The mean absolute loadings are 1.01, 1.00, and 0.37 across the three
processes. Because calibration standardizes both the domain accuracies and
the general factor scores, each calibrated loading equals their correlation
multiplied by $M/(M-1)$, so these loadings are not directly comparable with
the generating loadings of approximately 1.5 in the first two processes.
Refitting reproduces the HO joint MAP Profile MAE values in
Table~\ref{tab:E3} to within $10^{-16}$.

\subsection{Item Selection with Common Calibration and Estimation}
\label{app:sim-selection}

We compare eight selection rules across three data-generating processes
and four budgets with $N_{\mathrm{ref}}=50$. All rules use HOP-CAT's
calibration, joint MAP estimation, and plug-in scoring. The method names
in Table~\ref{tab:E2} identify the selection rules adapted to this common
model. Table~\ref{tab:E1} reports the corresponding complete pipelines.

\paragraph{Non-adaptive rules.}
Random sampling draws a separate sample for each target model.
Stratified sampling uses the same items as the estimator comparison
at the two shared budgets and follows the same sampling procedure at
the other budgets. Anchor Points selects medoids based on correlations
between item responses across reference models. For tinyBenchmarks,
we apply weighted $k$-means to item vectors consisting of the common
model's slope vector $a_i b_{k(i)}$ and the scaled intercept
$-d_i/(K+1)$.

\paragraph{Adaptive rules.}
For an available item $i$ in domain $k$, let $q_{t,i}=a_i^2p_{t,i}(1-p_{t,i})$
denote local Fisher information for $\theta_{m,k}$. Fluid maximizes
$q_{t,i}$. ATLAS draws the first item uniformly from items whose
difficulty $-d_i/a_i$ is within 0.5 of the initial domain ability
estimate of zero. If none qualify, it selects the closest finite
difficulty, falling back to maximum information if no difficulty is
finite. Subsequent draws are uniform among the five highest-information
items, including ties at the cutoff. WILD applies its V-optimality
criterion using the current joint MAP estimate, the Laplace covariance
$\Sigma_{x,t}$, and the full-bank matrix $\sum_{j\in\mathcal I}a_j^2b_{k(j)}b_{k(j)}^\top$.
HOP-CAT maximizes the reduction in profile variance under the
minimum-coverage constraint with $c_k=1$ (Section~\ref{app:hopcat-coverage}). The other adaptive rules
have no minimum-coverage constraint.

\begin{table}[!htbp]
\centering
\caption{Selection rules at $N_{\mathrm{ref}}=50$ (E2). Profile MAE/RMSE. Bold indicates the unrounded minimum of each metric within a row.}
\label{tab:E2}
\footnotesize
\setlength{\tabcolsep}{2pt}
\renewcommand{\arraystretch}{1.22}
\begin{tabular*}{\linewidth}{@{\extracolsep{\fill}}rrrrrrrrr@{}}
\toprule
$B$ & HOP-CAT & ATLAS & WILD & Fluid & \shortstack{Anchor\\Points} & tinyBenchmarks & Random & Stratified \\
\midrule
\multicolumn{9}{@{}l}{\textit{Unidimensional}} \\
20 & 0.0506/0.0589 & 0.0499/0.0584 & 0.0502/0.0586 & \textbf{0.0496}/\textbf{0.0582} & 0.0588/0.0672 & 0.0708/0.0788 & 0.0721/0.0800 & 0.0711/0.0791 \\
50 & 0.0413/0.0494 & 0.0410/0.0491 & 0.0415/0.0496 & \textbf{0.0407}/\textbf{0.0488} & 0.0474/0.0558 & 0.0527/0.0611 & 0.0537/0.0619 & 0.0524/0.0606 \\
100 & 0.0364/0.0440 & 0.0365/0.0441 & 0.0366/0.0441 & \textbf{0.0362}/\textbf{0.0437} & 0.0408/0.0488 & 0.0430/0.0510 & 0.0411/0.0493 & 0.0417/0.0498 \\
200 & 0.0321/0.0389 & 0.0321/0.0390 & 0.0325/0.0393 & \textbf{0.0320}/\textbf{0.0389} & 0.0358/0.0432 & 0.0356/0.0432 & 0.0359/0.0432 & 0.0348/0.0420 \\
\midrule
\multicolumn{9}{@{}l}{\textit{Higher-order}} \\
20 & 0.0634/0.0759 & 0.0631/0.0755 & 0.0630/0.0756 & \textbf{0.0627}/\textbf{0.0754} & 0.0703/0.0832 & 0.0844/0.0973 & 0.0830/0.0961 & 0.0809/0.0939 \\
50 & \textbf{0.0521}/\textbf{0.0633} & 0.0531/0.0646 & 0.0527/0.0638 & 0.0530/0.0644 & 0.0575/0.0699 & 0.0644/0.0768 & 0.0630/0.0755 & 0.0640/0.0760 \\
100 & \textbf{0.0446}/\textbf{0.0543} & 0.0455/0.0558 & 0.0452/0.0550 & 0.0455/0.0557 & 0.0517/0.0631 & 0.0533/0.0648 & 0.0543/0.0659 & 0.0529/0.0644 \\
200 & \textbf{0.0370}/\textbf{0.0449} & 0.0375/0.0461 & 0.0376/0.0456 & 0.0375/0.0461 & 0.0456/0.0557 & 0.0448/0.0547 & 0.0446/0.0543 & 0.0435/0.0528 \\
\midrule
\multicolumn{9}{@{}l}{\textit{Independent}} \\
20 & 0.1094/0.1340 & 0.1194/0.1477 & \textbf{0.1093}/\textbf{0.1336} & 0.1173/0.1447 & 0.1146/0.1399 & 0.1383/0.1697 & 0.1448/0.1768 & 0.1396/0.1708 \\
50 & \textbf{0.0820}/\textbf{0.1002} & 0.0931/0.1172 & 0.0824/0.1008 & 0.0928/0.1169 & 0.0924/0.1140 & 0.1077/0.1328 & 0.1170/0.1445 & 0.1137/0.1393 \\
100 & \textbf{0.0633}/\textbf{0.0771} & 0.0737/0.0940 & 0.0637/0.0781 & 0.0736/0.0935 & 0.0773/0.0946 & 0.0853/0.1047 & 0.0893/0.1108 & 0.0877/0.1079 \\
200 & \textbf{0.0474}/\textbf{0.0575} & 0.0533/0.0678 & 0.0485/0.0590 & 0.0533/0.0673 & 0.0591/0.0726 & 0.0646/0.0788 & 0.0634/0.0781 & 0.0625/0.0765 \\
\bottomrule
\end{tabular*}
\end{table}

HOP-CAT's selection rule reduces Profile MAE relative to stratified
sampling in all 12 conditions, with reductions of 7.8\% to 28.9\%.
All 12 paired intervals for Profile RMSE (stratified sampling minus
HOP-CAT) lie above zero. Differences among adaptive rules are smaller:
none of the 36 intervals for Fluid, ATLAS, and WILD minus HOP-CAT lies
below zero, but 17 include zero, including seven of the 12 for WILD.

Let $L_*$ denote the lowest Profile MAE among the seven competing rules
in a condition. Table~\ref{tab:policies} reports the corresponding rule
and HOP-CAT's relative advantage, $100(L_*-L_{\mathrm{HOP}})/L_*$.
This advantage ranges from $-1.9\%$ to $+2.3\%$. HOP-CAT has the
lowest Profile MAE in six conditions, three each under the higher-order
and independent processes. Among the competing rules, Fluid has the
lowest Profile MAE at every budget under the unidimensional process
and WILD at every budget under the independent process.

\begin{table}[!htbp]
\centering
\caption{Selection rules at $N_{\mathrm{ref}}=50$ (E2): lowest-MAE alternative rule $L_*$ and HOP-CAT's relative advantage $100(L_*-L_{\mathrm{HOP}})/L_*$ in Profile MAE. Positive values favor HOP-CAT.}
\label{tab:policies}
\small
\setlength{\tabcolsep}{2pt}
\renewcommand{\arraystretch}{1.15}
\begin{tabular*}{\linewidth}{@{\extracolsep{\fill}}lcccc@{}}
\toprule
Process & $B=20$ & $B=50$ & $B=100$ & $B=200$ \\
\midrule
Unidimensional & Fluid (\(-1.9\%\)) & Fluid (\(-1.3\%\)) & Fluid (\(-0.7\%\)) & Fluid (\(-0.4\%\)) \\
Higher-order & Fluid (\(-1.2\%\)) & WILD (\(+1.2\%\)) & WILD (\(+1.3\%\)) & Fluid (\(+1.2\%\)) \\
Independent & WILD (\(-0.1\%\)) & WILD (\(+0.6\%\)) & WILD (\(+0.7\%\)) & WILD (\(+2.3\%\)) \\
\bottomrule
\end{tabular*}
\end{table}

\paragraph{A comparison across experiments.}
With independent domains, 50 reference models, and $B=100$, HOP-CAT
has a Profile MAE of 0.0633 in both Tables~\ref{tab:E1} and~\ref{tab:E2}.
Replacing adaptive selection with stratified sampling while retaining
the higher-order estimator increases Profile MAE to 0.0877. This is
also the HO joint MAP result in Table~\ref{tab:E3}, where the estimator
uses the same ten responses per domain. These cells come from separate
runs that share the same random draws and use deterministic methods, so
they coincide only when the condition, items, and estimator all match.

\subsection{Components of HOP-CAT Item Selection}
\label{app:sim-components}

We compare the full HOP-CAT rule with four variants at
$N_{\mathrm{ref}}=50$ and $B\in\{10,20,50\}$. All five use the same
higher-order estimator. \emph{Full} uses the profile criterion in
Equation~\eqref{eq:app-utility} with the full Laplace covariance and
the minimum-coverage constraint.

\emph{Latent} scores an item in domain $k$ by its local Fisher information
times the posterior variance of the domain ability,
\[
  U^{\mathrm{latent}}_{t,i}
  = q_{t,i}\,b_k^\top\Sigma_{x,t}b_k.
\]
\emph{Diagonal} sets the off-diagonal entries of $\Sigma_{x,t}$ to zero
only when computing the profile criterion. Posterior inference still
uses the full covariance. Even with a diagonal covariance for $x_m$,
domain abilities can remain correlated through the shared general factor.
Both variants retain the minimum-coverage constraint used by Full.

\emph{Coverage first} gives priority to items from untested domains
by adding $10^6$ to their selection scores while any domain remains
untested and the remaining budget exceeds the number of untested domains.
When the remaining budget equals this number, only items from untested
domains are eligible. Coverage first therefore tests every domain before
returning to any tested domain. \emph{Fixed} uses a proportionally stratified
sample selected before observing the target model's responses.

\begin{table}[!htbp]
\centering
\caption{Selection components at $N_{\mathrm{ref}}=50$ (A1). Profile MAE/RMSE. Bold indicates the unrounded minimum of each metric within a row.}
\label{tab:A1}
\small
\setlength{\tabcolsep}{2pt}
\renewcommand{\arraystretch}{1.25}
\begin{tabular*}{\linewidth}{@{\extracolsep{\fill}}rrrrrr@{}}
\toprule
$B$ & Full & Latent & Diagonal & Coverage first & Fixed \\
\midrule
\multicolumn{6}{@{}l}{\textit{Unidimensional}} \\
10 & 0.0639/0.0721 & \textbf{0.0636}/\textbf{0.0716} & 0.0640/0.0722 & 0.0639/0.0721 & 0.0938/0.1013 \\
20 & \textbf{0.0506}/\textbf{0.0589} & 0.0513/0.0597 & 0.0506/0.0590 & 0.0507/0.0592 & 0.0711/0.0791 \\
50 & 0.0413/0.0494 & 0.0417/0.0498 & \textbf{0.0408}/\textbf{0.0489} & 0.0412/0.0493 & 0.0524/0.0606 \\
\midrule
\multicolumn{6}{@{}l}{\textit{Higher-order}} \\
10 & 0.0772/0.0904 & \textbf{0.0753}/\textbf{0.0884} & 0.0763/0.0897 & 0.0772/0.0904 & 0.1014/0.1142 \\
20 & \textbf{0.0634}/0.0759 & 0.0636/\textbf{0.0759} & 0.0639/0.0766 & 0.0635/0.0759 & 0.0809/0.0939 \\
50 & \textbf{0.0521}/\textbf{0.0633} & 0.0522/0.0633 & 0.0527/0.0638 & 0.0522/0.0633 & 0.0640/0.0760 \\
\midrule
\multicolumn{6}{@{}l}{\textit{Independent}} \\
10 & 0.1286/0.1568 & 0.1286/0.1570 & \textbf{0.1285}/\textbf{0.1568} & 0.1286/0.1568 & 0.1578/0.1920 \\
20 & \textbf{0.1094}/\textbf{0.1340} & 0.1101/0.1347 & 0.1147/0.1416 & 0.1094/0.1340 & 0.1396/0.1708 \\
50 & \textbf{0.0820}/0.1002 & 0.0821/\textbf{0.1001} & 0.0970/0.1213 & 0.0820/0.1002 & 0.1137/0.1393 \\
\bottomrule
\end{tabular*}
\end{table}

Full has lower Profile MAE and Profile RMSE than Fixed in all nine
conditions (Table~\ref{tab:A1}). The effect of diagonalizing the
covariance varies across processes. At $B=50$, Diagonal increases
Profile MAE from 0.0820 to 0.0970 under the independent process but
has the lowest Profile MAE under the unidimensional process.

Full and Coverage first yield similar Profile MAE across the nine
conditions. At $B=K=10$, each adaptive rule must administer exactly
one item per domain. Full and Coverage first then apply the same
profile criterion to the same feasible items at every step, so their
selections and estimates coincide. This budget is unique to the
component comparison.

\end{document}